\documentclass[10pt,twocolumn,letterpaper]{article}

\usepackage[pagenumbers]{cvpr}

\usepackage{xspace}
\usepackage{xcolor}
\usepackage{url}
\usepackage{booktabs}
\usepackage{multicol, multirow}
\usepackage{graphicx}
\usepackage{float}
\usepackage{caption}
\usepackage{tabularx}
\usepackage{flafter}
\usepackage{array}
\usepackage[table]{xcolor}

\newcommand{\methodname}{ScaleTok\xspace}

\definecolor{cvprblue}{rgb}{0.21,0.49,0.74}
\usepackage[pagebackref,breaklinks,colorlinks,allcolors=cvprblue]{hyperref}

\def\confName{CVPR}
\def\confYear{2027}

\title{ScaleTok: How Should Latent Token Budgets Scale for Diffusion Transformers?}

\author{
    Yusuf Dalva$^{1,2}$\footnotemark[1]\, \quad
    Arpit Bansal$^1$ \quad
    Ashwini Pokle$^1$ \quad
    Peyman Milanfar$^1$ \quad
    Mauricio Delbracio$^1$ \\[2mm]
    $^1$Google \quad $^2$Virginia Tech \\[2mm]
    {\href{https://scaletok.github.io/}{scaletok.github.io}}
}

\begin{document}
\maketitle

\begin{abstract}
Training generative vision models natively across multiple resolutions and aspect ratios is costly with standard patch-based tokenizers. The visual token count grows linearly with image area, while the cost of computing self-attention scores in a diffusion transformer (DiT) grows quadratically with token count.
We introduce \textit{\methodname}, a continuous visual tokenizer that decouples latent sequence length from the patch grid. Its Continuous Aspect-Aware Positional Embeddings (CAPE) crop a shared coordinate grid to each aspect ratio before interpolation, enabling us to compare fixed, square-root, and linear allocation while training a single tokenizer per configuration jointly across four ImageNet-1K geometries.
To distinguish the capacity available inside the tokenizer from the visual budget passed to the generator, we vary the number of padded text positions while holding the class name and visual budget fixed. With a ViT-B/16 backbone, these additional positions improve reconstruction FID under fixed and square-root allocation at larger image sizes but worsen it under linear allocation, suggesting a register-like role when the visual budget is constrained.
We show that the visual budget can grow with the square root of image area while retaining both reconstruction fidelity and generation quality. At $512\times512$ with 256 text-token positions, square-root allocation approaches linear reconstruction fidelity with half as many visual tokens and yields comparable generation FID at roughly half the estimated DiT-XL cost per denoising step.
\end{abstract}

\footnotetext[1]{This work was done during an internship at Google.}

\begin{figure*}[!t]
    \centering
    \includegraphics[width=\linewidth]{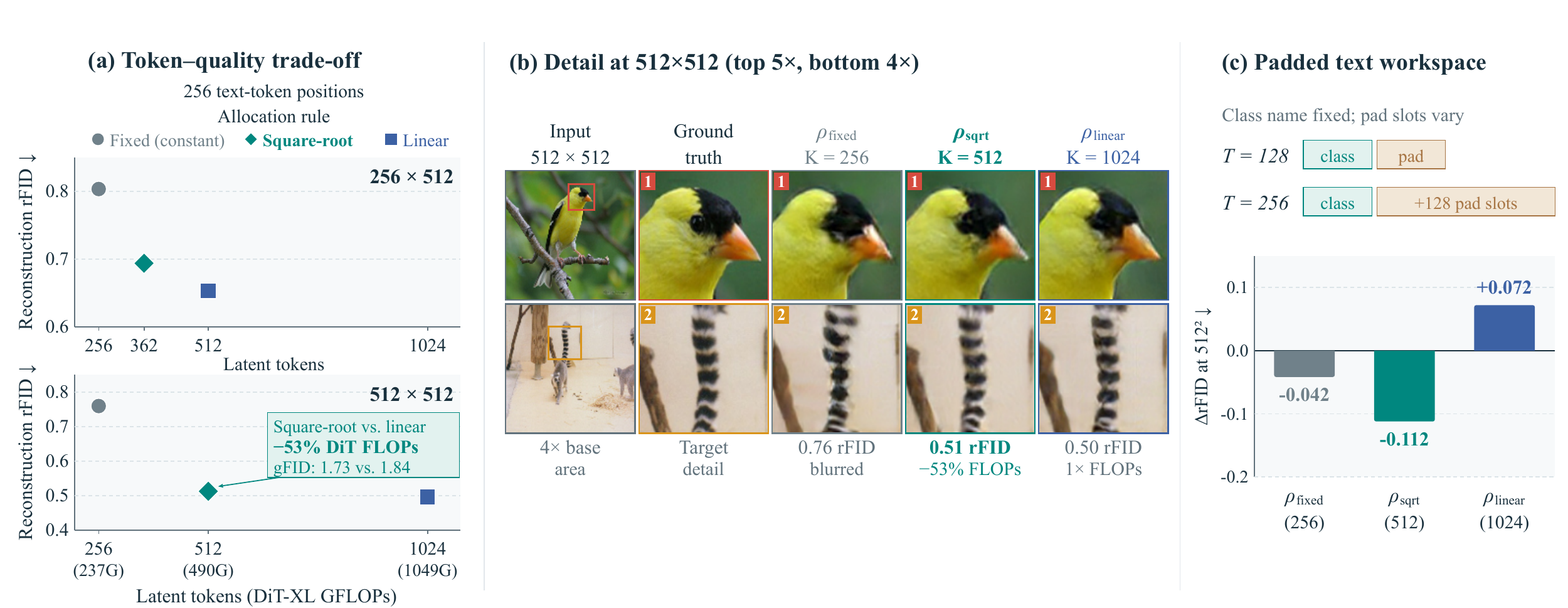}
    \caption{\textbf{How should latent token budgets scale with image resolution?}
Each configuration uses \textbf{a single tokenizer trained jointly across all four geometries}.
(a) The top and bottom plots compare allocation rules at $256\times512$ and $512\times512$, respectively, with 256 text-token positions.
Fixed allocation keeps the visual budget constant, while square-root and linear allocation scale it with image area at different rates.
At $512\times512$, square-root allocation approaches linear reconstruction fidelity with half the visual tokens, reducing estimated DiT-XL FLOPs per denoising step by 53\% while yielding comparable gFID (1.73 vs.\ 1.84).
Parentheses below the lower plot report the corresponding GFLOPs.
(b) Matched crops of the bird's head ($5\times$) and lemur's tail ($4\times$) show that square-root allocation preserves fine detail comparable to linear allocation.
(c) Holding the class name fixed, increasing text-token capacity from 128 to 256 positions through padding improves rFID under fixed and square-root allocation but worsens it under linear allocation.
This interaction is consistent with a register-like role for the additional positions, which do not enter the DiT sequence.}
    \label{fig:motivation}
\end{figure*}

\section{Introduction}

As generative vision models scale, training them natively across multiple resolutions and diverse aspect ratios has become an important design consideration. Whether operating in compressed latent space or pixel space, the computational cost of a transformer depends on the number of tokens it processes.
In diffusion transformers (DiTs)~\citep{dit}, the cost of computing self-attention scores scales quadratically with sequence length, making the visual token budget inherited by the generator an important factor in downstream training and inference cost.

Area-proportional allocation is one endpoint of the design space. At the other, a fixed budget gives every image the same number of visual tokens. Variable-length tokenizers allow intermediate budgets~\citep{flextok,vibetoken}, raising the question of \emph{how quickly the visual token budget should grow with image area to balance reconstruction fidelity against sequence length}.
The visual budget needed for reconstruction may also depend on what the tokenizer can recover from text. TexTok~\citep{textok} uses descriptive captions, which can convey details about an individual image that a class name alone cannot supply. Beyond the information the words convey, the text sequence also provides positions that participate in the tokenizer's computation. \emph{Can these positions aid reconstruction when the visual budget is limited, even if they carry no additional descriptive information?}

In this work, we present a systematic empirical study of the qualitative and quantitative tradeoffs governing multi-resolution visual tokenization. To compare allocation rules across resolutions and aspect ratios, we need to vary latent sequence length independently of the patch grid while preserving coordinate scale as the aspect ratio changes. To this end, we develop \emph{\methodname}, a unified continuous visual autoencoder in which a set of learned latent tokens attends to the 2D patch grid to form a compact 1D representation. An allocation rule determines how the number of latent tokens passed to the generator grows with image area.

By projecting patches onto a shared master coordinate system and varying latent sequence length within a single ViT backbone, \methodname allows us to compare token allocation rules across resolutions and aspect ratios, with a single tokenizer trained jointly across geometries for each configuration.
To support these variable-length sequences across diverse spatial dimensions, we introduce Continuous Aspect-Aware Positional Embeddings (CAPE).
CAPE provides a shared coordinate system by cropping the master grid to each aspect ratio before resizing it to the patch grid, avoiding unequal stretching along the two axes.
By allowing the visual token budget to grow more slowly than image area, \methodname can preserve reconstruction fidelity with a shorter sequence, enabling more efficient downstream DiT training.
Using this framework, we evaluate three capacity allocation policies (fixed, square-root, and linear in image area). Holding the class name fixed, we ask whether additional padded text-token positions can provide register-like capacity for reconstruction when the visual budget is limited.

Our analysis yields two primary empirical insights. First, we find that the visual token budget can grow sub-linearly with image area, with square-root allocation approaching the reconstruction quality of linear scaling at $512\times512$ using half as many visual tokens. The same rule yields similar reconstruction fidelity across wide and tall inputs.
Second, by varying the padded text sequence length while holding the text content fixed, we find that additional text-token positions can improve reconstruction without increasing the visual budget. This benefit depends on the visual capacity already available. At larger image sizes, the added positions lower reconstruction FID under fixed and square-root allocation but raise it under linear allocation, consistent with a register-like role for these positions~\citep{registers} when visual capacity is constrained. We summarize our main contributions below.

\begin{itemize}
    \item We introduce \emph{\methodname}, a unified visual tokenizer for images of varying resolutions and aspect ratios. An explicit allocation rule controls how the length of its 1D latent representation scales with image area. To support these geometries within a single model, we propose \emph{Continuous Aspect-Aware Positional Embeddings (CAPE)}, which crop a shared coordinate grid to each aspect ratio before resizing it, avoiding unequal stretching of the two axes.

    \item We present a controlled analysis of how latent capacity should scale with image area across different backbone widths. Square-root allocation approaches the reconstruction fidelity of linear allocation with a shorter sequence, reducing downstream DiT compute while retaining comparable generation quality.

    \item We show that additional text-token positions can improve reconstruction without lengthening the visual sequence passed to the generator. By holding the text content fixed, we isolate the contribution of these positions and show how their benefit depends on the available visual capacity.
\end{itemize}

\section{Related Work}
\label{sec:related_work}
\paragraph{Token Budgets in Visual Tokenization.}
Latent generative models operate in a compressed space produced by an autoencoder~\citep{vqgan,ldm}, whose 2D grid sets the sequence length and quadratic attention cost of diffusion transformers~\citep{dit,sd3}.
Recent tokenizers replace this grid with compact or variable-length sequences~\citep{titok,onedpiece,flextok,mergevq}, pursue stronger spatial compression~\citep{dcae,layton}, or allocate tokens by content complexity~\citep{elastictok,alit,cat,karl,elasticlatent}. ChannelTok~\citep{channeltok} enables flexible-length image tokenization by retaining prefixes of latent channels ordered by semantic importance.
Token merging combines existing tokens to shorten sequences within the downstream denoiser~\citep{tomesd,toma} or tokenizer~\citep{mergevq,lee2026variablelength}.
The design space of visual representations spans two extremes: implicit neural fields~\citep{nerf,siren,liif,functa} fix representational capacity independently of output resolution, while grid tokenizers scale it linearly with image area.
\methodname directly learns a compact latent representation under an allocation rule based on image area, allowing us to study how latent length should scale to preserve reconstruction and generation quality.

\paragraph{Semantic Conditioning and Auxiliary Tokens.}
TexTok~\citep{textok} uses descriptive captions to offload global semantics from a compressed visual representation, but remains tied to fixed square grids. Multimodal super-resolution also combines text with spatial cues, such as depth and segmentation, to improve reconstruction fidelity~\citep{powercontext}. Register tokens~\citep{registers, jiang2025registers} separately show that auxiliary positions can provide transformers with computational workspace. We connect these ideas by studying how text-token capacity affects multi-resolution compression, including when the added tokens carry no denser supervision.

\paragraph{Resolution-Agnostic Transformers and Tokenizer Analyses.}
NaViT~\citep{navit}, FlexiViT~\citep{flexivit}, and FiT~\citep{fit} adapt transformers to variable image geometries, while Native-Resolution Image Synthesis extends this setting to diffusion generation~\citep{nit}. ViTok~\citep{vitok} studies how tokenizer scaling affects reconstruction and generation.
ARTA~\citep{arta} allocates finer tokens near predicted class boundaries for semantic segmentation, while BudgetPix~\citep{budgetpix} allocates tokens according to local image complexity for pixel-space diffusion. 
Spectral Image Tokenizer~\citep{spectraltok} studies progressive reconstruction and generation by adding discrete codes from coarse to fine wavelet scales, while VibeToken~\citep{vibetoken} asks whether a short discrete sequence can support autoregressive generation at higher resolutions without increasing the token budget. With \methodname, we study how the continuous latent budget should scale with image area for reconstruction and diffusion generation.
We propose Continuous Aspect-Aware Positional Embeddings (CAPE), which crop a shared grid to each aspect ratio before resizing, avoiding unequal stretching along the two axes.
CAPE enables us to train tokenizers jointly across geometries under different allocation rules.

\section{Method}
\label{sec:method}
\methodname maps images of varying resolutions and aspect ratios into compact 1D latent sequences (Figure~\ref{fig:framework}). An explicit \emph{allocation rule} sets latent sequence length from image area, allowing us to compare fixed, square-root, and linear allocation within a shared architecture and coordinate system. Our central hypothesis is that square-root allocation can retain the benefit of additional tokens without transferring the full growth in image area to the generator.

\subsection{Preliminaries and Problem Setup}
\label{sec:prelim}

\paragraph{Latent Generative Modeling.}
A tokenizer maps an image $\mathbf{x} \in \mathbb{R}^{H_{\text{pix}} \times W_{\text{pix}} \times 3}$ to the input sequence $\mathbf{Z} \in \mathbb{R}^{K \times d_z}$ of a diffusion transformer (DiT). Non-overlapping $p \times p$ patches form a grid $H=H_{\text{pix}}/p$, $W=W_{\text{pix}}/p$, with $P=HW$ patch tokens. For fixed-stride grid tokenizers, the generator's sequence length grows linearly with image area ($K\propto P$).

\paragraph{Computational Cost of the Budget.}
The generator projects each $d_z$-dimensional latent token to width $D$, giving each transformer block a cost of $\mathcal{O}(KD^2 + K^2D)$. Projections and MLPs scale linearly with $K$, while the attention term scales quadratically. Their balance depends on $K/D$, with linear terms dominating at small ratios and attention at large ratios. Doubling both height and width dimensions quadruples grid-based $K$ at fixed $D$, so slowing token-budget growth reduces both terms and delays the attention-dominated regime across layers and sampling steps.

\paragraph{Token Allocation Rules.}
Let $K_{\text{base}}$ denote the budget at a base grid with $P_{\text{base}}$ patches and let $a=P/P_{\text{base}}$. An allocation rule $\rho$ maps this area ratio to
\begin{multline}
    K_\rho = \max\!\big(K_{\text{base}},\; \mathrm{round}\!\left(K_{\text{base}} \cdot \rho(a)\right)\big), \\
    \rho_{\text{fixed}}(a) = 1, \quad
    \rho_{\text{sqrt}}(a) = \sqrt{a}, \quad
    \rho_{\text{linear}}(a) = a.
    \label{eq:alloc_rule}
\end{multline}
The fixed rule yields a resolution-independent code analogous to an implicit field~\citep{siren, liif}; the linear rule preserves token density; and the square-root rule grows sub-linearly with area. At four times the base area they allocate $K_{\text{base}}$, $2K_{\text{base}}$, and $4K_{\text{base}}$ tokens, respectively (see Figure~\ref{fig:motivation}(a)). The square-root rule is therefore the decisive intermediate case: it tests whether maintaining reconstruction fidelity requires the latent budget to grow in direct proportion to image area, or whether slower growth is sufficient.

\paragraph{Research Questions.}
We ask whether $\rho_{\text{sqrt}}$ can match linear allocation as area grows, which sources of capacity make that compression possible, and what cost remains for the generator (\textbf{RQ1}); and how one coordinate system can preserve orientation and resolution consistency as $(H,W)$ changes (\textbf{RQ2}). Figure~\ref{fig:motivation}(c) previews the key interaction behind RQ1: the useful latent budget changes with the computational capacity available around the bottleneck.

\subsection{Allocation, Conditioning, and Capacity}
\label{sec:study}

Every configuration uses a single model trained jointly across all resolutions and aspect ratios, with neither resolution-specific weights nor resolution-specific positional embeddings. Within this shared setting, we compare fixed, square-root, and linear allocation to test whether reconstruction quality requires latent capacity to grow in direct proportion to image area, or whether slower growth is sufficient.

We then separate latent capacity from two other sources of representational capacity: text-token capacity and backbone width. In our class-conditional setup, the encoder and decoder receive embeddings of the image's class name from a frozen T5-XL~\citep{t5}. Varying the padded sequence length while keeping the class name unchanged isolates the contribution of the additional positions. This lets us examine whether these positions provide register-like capacity~\citep{registers} when the visual budget is constrained, and how their benefit changes as latent capacity increases. To distinguish text-token capacity from descriptive content, we also evaluate \methodname{}-Caption, which replaces class names with dense image captions under linear allocation while keeping the visual and text-token budgets, backbone, and training setup fixed. Finally, we compare two versions of \methodname{}, a ViT-B/16 model (Base) and a narrower model (Micro), to test whether allocation trends persist across backbone widths.

\begin{figure*}[t]
    \centering
    \includegraphics[width=\linewidth]{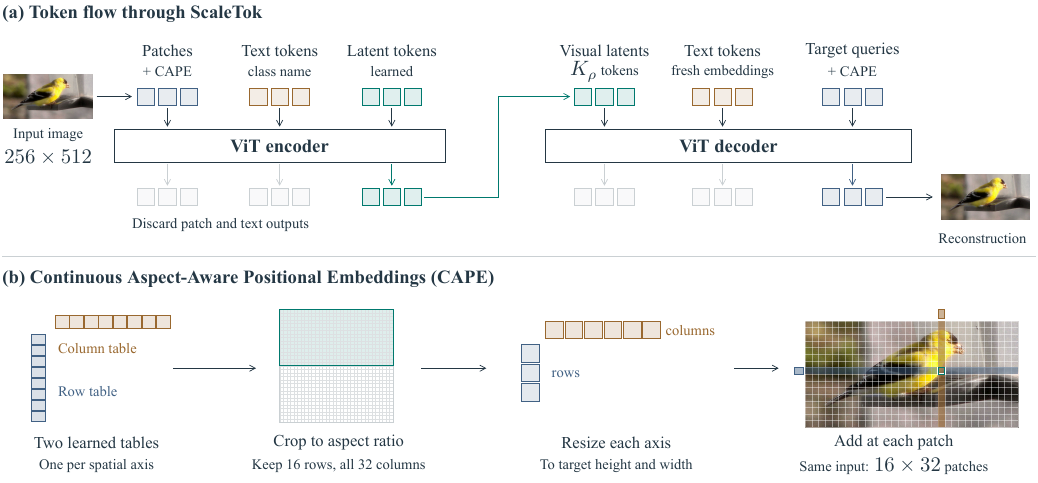}
    \captionof{figure}{\textbf{A single tokenizer for variable geometries and token budgets.} (a) Image patches, text tokens, and $K_\rho$ learnable latent tokens interact through joint attention in the ViT encoder. Only the resulting latent sequence crosses the visual bottleneck; the decoder receives fresh text tokens and spatial queries for the requested output geometry. (b) CAPE first crops a factorized master coordinate grid to match the aspect ratio, then resizes it with bilinear interpolation. This crop-first construction changes spatial coverage without stretching either coordinate axis, allowing the same encoder and decoder to serve every evaluated geometry.}
    \label{fig:framework}
\end{figure*}

\subsection{The \methodname Architecture}
\label{sec:architecture}

\paragraph{Native-Geometry Encoding.}
\methodname follows the image from its native geometry into a variable-length bottleneck and back to a requested target geometry (Figure~\ref{fig:framework}). 
The encoder extracts $p\times p$ patches without resizing the image, then concatenates the resulting $P$ patch tokens with $T$ text tokens and $K_\rho$ learnable latent tokens. 
Full self-attention mixes all three groups, but only the latent tokens are projected to $\mathbf{Z}\in\mathbb{R}^{K_\rho\times d_z}$. The patch and encoder-side text tokens are discarded, ensuring that $\rho$ alone determines the sequence crossing the visual bottleneck.

\paragraph{Continuous Aspect-Aware Positional Embeddings.}
Supporting native geometries requires these streams to share a coordinate system without deforming it as the aspect ratio changes. Directly interpolating a square positional table onto a non-square grid stretches its axes unequally. Continuous Aspect-Aware Positional Embeddings (CAPE) instead crop before interpolation (Figure~\ref{fig:framework}b). Factorized tables $PE_y,PE_x\in\mathbb{R}^{G\times D}$ represent a master grid of $G^2$ coordinates. For grid $(H,W)$, the longer axis retains all $G$ entries and the shorter is cropped proportionally:
\begin{equation}
    H_{\text{crop}} = \mathrm{rnd}\!\Big(G \cdot \tfrac{H}{\max(H, W)}\Big),
    W_{\text{crop}} = \mathrm{rnd}\!\Big(G \cdot \tfrac{W}{\max(H, W)}\Big)
    \label{eq:cape_crop}
\end{equation}
Each cropped table is resized along its own axis by 1D bilinear interpolation, and patch $(i,j)$ receives the broadcast sum
\begin{multline}
    PE(i, j) = \mathrm{Resize}_{1\text{D}}\big(PE_y[{:}H_{\text{crop}}],\, H\big)(i) \\ \;+\; \mathrm{Resize}_{1\text{D}}\big(PE_x[{:}W_{\text{crop}}],\, W\big)(j).
    \label{eq:cape_broadcast}
\end{multline}
\paragraph{Geometry-Conditioned Decoding.}
The crop-first ordering preserves one coordinate density across aspect ratios and grounds both encoder patches and decoder queries in the same system. For decoding, the target queries combine a learnable base embedding with CAPE coordinates for $(H_{\text{tgt}},W_{\text{tgt}})$, while a fresh set of text tokens is supplied by the frozen text encoder. The query and latent streams interact through dual-stream blocks with joint attention and 2D rotary embeddings. The decoded queries are then projected back to patches, rearranged into the target image, and refined by a lightweight convolution. Treating target geometry as an argument allows one decoder to reconstruct every supported shape, while the shared coordinate density predicts comparable behavior when height and width are exchanged.

\paragraph{Multi-Resolution Training.}
The same geometric flexibility must also hold in the training signal. \methodname is trained as a continuous autoencoder with pixel, perceptual, and adversarial supervision. For a reconstruction $\hat{\mathbf{x}}$ of input $\mathbf{x}$, the objective is
\begin{equation}
    \mathcal{L} = \big\lVert \mathbf{x} - \hat{\mathbf{x}} \big\rVert_1
    + \lambda_{\text{perc}}\, \mathcal{L}_{\text{LPIPS}}\big(\mathbf{x}, \hat{\mathbf{x}}\big)
    + \lambda_{\text{adv}}\, \mathcal{L}_{\text{adv}}\big(\hat{\mathbf{x}}\big).
    \label{eq:objective}
\end{equation}
A fully convolutional PatchGAN supplies $\mathcal{L}_{\text{adv}}$. Its spatial score map scales with the input, allowing one discriminator to supervise every geometry. Adversarial supervision favors perceptual realism, while the reconstruction terms favor agreement with the specific input; overemphasizing either can improve one objective at the expense of the other. This tension changes with resolution, aspect ratio, and compression strength, so a fixed adversarial weight would impose a different effective balance across configurations. We instead adapt the weight from the gradient norms of the pixel reconstruction and adversarial objectives at the final decoder layer $G_\ell$:
\begin{equation}
    \lambda_{\text{adv}} = \mathrm{clip}\!\left(
    \frac{\lVert \nabla_{G_{\ell}} \mathcal{L}_1 \rVert_2}
         {\lVert \nabla_{G_{\ell}} \mathcal{L}_{\text{adv}} \rVert_2 + \epsilon},\; 0,\; \tau \right) \cdot w_{\text{adv}},
    \label{eq:adaptive_weight}
\end{equation}
The ceiling $\tau$ prevents adversarial gradients from dominating. Batches alternate across geometries under $\rho$; warmup, EMA, and optimization details appear in Appendix~\ref{sec:appendix_implementation}.

\paragraph{Downstream Generator.}
The tokenizer encodes spatial geometry through CAPE's factorized, NaViT-style positional embeddings. After tokenizer training, standardized $\mathbf{Z}$ becomes the one-dimensional input sequence of the Stage-2 DiT-XL, which uses sinusoidal positional embeddings. Timestep and semantic embeddings modulate its blocks through AdaLN-Zero. Given $\mathbf{z}_t=\alpha_t\mathbf{z}_0+\sigma_t\boldsymbol{\epsilon}$, the generator is trained with $v$-prediction where $v_t = \alpha_t \boldsymbol{\epsilon} - \sigma_t \mathbf{z}_0$, under a scaled-linear schedule with zero terminal SNR. With $K_\rho<D$, linear terms dominate current DiT compute, while larger resolutions shift the balance toward quadratic attention costs, increasing the benefit of square-root allocation. Sampling details appear in the appendix.

\section{Experiments}
\label{sec:experiments}

We evaluate \methodname on ImageNet-1K~\cite{deng2009imagenet, russakovsky2015imagenet} across multiple resolutions and aspect ratios to answer our two core research questions. (\textbf{RQ1}) How do visual latent length $K_\rho$, auxiliary text-token capacity $T$, and backbone width jointly affect reconstruction fidelity, and how does the resulting latent length affect downstream DiT generation quality and cost? (\textbf{RQ2}) How consistent is reconstruction across resolutions and aspect ratios for a single tokenizer with CAPE, particularly when height and width are exchanged?

\begin{figure*}[!t]
\centering
\includegraphics[width=\linewidth]{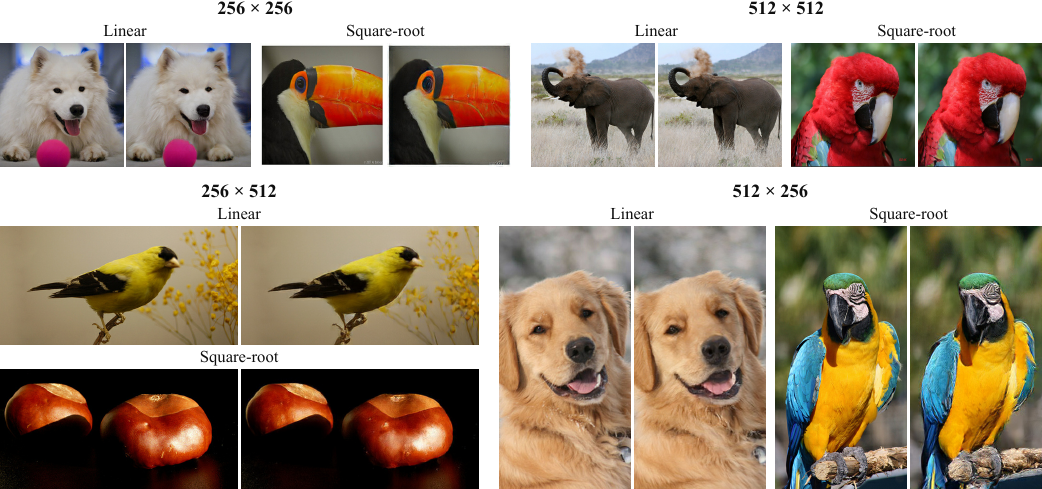}
\caption{\textbf{\methodname reconstructions across image geometries.}
For each allocation rule, a single tokenizer is trained jointly across all four geometries.
Both rules preserve fine detail across image shapes, with square-root allocation using fewer visual tokens above the base resolution. The top row shows square geometries while bottom row shows rectangular geometries. Each pair shows the input (left) and its reconstruction (right).}
\label{fig:qualitative}
\end{figure*}

\subsection{Experimental Setup}
\label{sec:exp_setup}

\paragraph{Benchmark.}
For each model configuration, we train a \emph{single unified tokenizer} \emph{jointly across all four ImageNet-1K geometries} and evaluate it on each geometry.
Relative to the $256\times256$ base resolution ($a=1$), the $256\times512$ and $512\times256$ views have twice the image area ($a=2$), and the $512\times512$ view has four times the image area ($a=4$). We form rectangular views by center cropping to the target aspect ratio without stretching the image, preserving object proportions. All tokenizers use $16\times16$ patches and the same base budget of $K_{\text{base}}=256$ visual tokens at $a=1$. Fixed allocation retains this 256-token budget across all four geometries (\cref{eq:alloc_rule}). Square-root allocation uses 362 tokens for either rectangular view and 512 at $512\times512$, while linear allocation uses 512 and 1024 tokens, respectively.

\paragraph{Model configurations and evaluation.}
We compare two versions of the \methodname tokenizer, a ViT-B/16 model (Base) and a narrower model (Micro), to test whether reconstruction gains from increasing the visual token budget hold across backbone widths. The Base encoder and decoder each have 12 layers, a hidden width of 768, and 12 attention heads whereas Micro uses a hidden width of 192. At long sequence lengths, shortening the sequence saves a larger fraction of \emph{total tokenizer FLOPs} in Micro since attention accounts for a larger share of its compute. We train and evaluate both Base and Micro under all three allocation rules at $T=256$ and repeat these experiments for Base at $T=128$ to isolate the effect of text-token capacity. Both capacities encode the same ImageNet class name, so increasing $T$ adds padded positions while keeping the text content fixed. We evaluate reconstruction with rFID, rIS, SSIM, PSNR, and LPIPS. Tables~\ref{tab:results_square} and~\ref{tab:results_rect} report results for square and rectangular geometries, respectively. To evaluate generation, we train a separate DiT-XL on the visual latents produced by each Base tokenizer at $T=256$. Table~\ref{tab:generation} compares reconstruction and generation FID and Inception Score with prior tokenizers at $256\times256$ and $512\times512$. The published TexTok~\citep{textok} results use a separate tokenizer for each resolution, whereas each \methodname{} configuration, including \methodname{}-Caption, uses a single tokenizer trained jointly across all four geometries. Additional training and evaluation details and the full reconstruction metrics for this comparison are provided in the appendix.

\subsection{Qualitative Results}
\label{sec:exp_qualitative}

For each rule shown in Figure~\ref{fig:qualitative}, a single tokenizer trained jointly across all four geometries preserves object proportions in square, wide, and tall crops.
In the wide crop, linear allocation preserves the outline of the goldfinch's tail and the markings on its folded wing. Under square-root allocation, the facial markings around the macaw's eye remain visible in both the square and tall examples, even where the markings narrow to fine lines beside the beak. In both examples, square-root allocation preserves these features with fewer visual tokens than linear allocation would use at the same geometry. The appendix provides additional reconstructions for all three rules, including examples in which a fixed budget preserves the overall object shape but yields smoother textures as image area increases.

\subsection{Latent Budget Scaling}
\label{sec:exp_budget}

\begin{table*}[!t]
\centering
\small
\ifdefined\XeTeXversion\fontfamily{lmr}\selectfont\fi
\setlength{\tabcolsep}{2pt}

\caption{\textbf{Reconstruction as image area and latent capacity increase.} All rules use 256 latents at $256\times256$; $K$ denotes the budget at $512\times512$. For Base with $T=256$, square-root allocation approaches linear reconstruction fidelity with half the visual tokens. The narrower Micro backbone follows the same ordering at $512\times512$, with a larger gap between the two rules. PSNR is in dB. Bold denotes the best value within each model and text-token capacity at each resolution.}
\label{tab:results_square}
\begin{tabular*}{\textwidth}{@{\extracolsep{\fill}}cclr*{10}{c}@{}}
\toprule
& & & & \multicolumn{5}{c}{$256\times256$} & \multicolumn{5}{c}{$512\times512$} \\
\cmidrule(lr){5-9}\cmidrule(l){10-14}
\textbf{Model} & \textbf{\textit{T}} & \textbf{Rule} & \textbf{\textit{K}} & \textbf{rFID}$\downarrow$ & \textbf{rIS}$\uparrow$ & \textbf{SSIM}$\uparrow$ & \textbf{PSNR}$\uparrow$ & \textbf{LPIPS}$\downarrow$ & \textbf{rFID}$\downarrow$ & \textbf{rIS}$\uparrow$ & \textbf{SSIM}$\uparrow$ & \textbf{PSNR}$\uparrow$ & \textbf{LPIPS}$\downarrow$ \\
\midrule
\multirow{3}{*}{\shortstack{Base}} & \multirow{3}{*}{128} & $\rho_{\text{fixed}}$ & 256 & 1.0898 & 161.53 & 0.5693 & 22.57 & 0.1465 & 0.8012 & 183.98 & 0.5973 & 22.36 & 0.2185 \\
 &  & $\rho_{\text{sqrt}}$ & 512 & 1.3017 & 158.22 & 0.5788 & 23.01 & 0.1480 & 0.6244 & 194.52 & 0.6315 & 24.20 & 0.1758 \\
 &  & $\rho_{\text{linear}}$ & 1024 & \textbf{0.9862} & \textbf{165.64} & \textbf{0.5942} & \textbf{23.46} & \textbf{0.1332} & \textbf{0.4243} & \textbf{201.13} & \textbf{0.6726} & \textbf{26.09} & \textbf{0.1360} \\
\addlinespace[2pt]
\hline
\addlinespace[2pt]
\multirow{3}{*}{\shortstack{Base}} & \multirow{3}{*}{256} & $\rho_{\text{fixed}}$ & 256 & 1.0177 & 163.52 & 0.5764 & 22.81 & 0.1403 & 0.7595 & 189.15 & 0.6030 & 22.79 & 0.2098 \\
 &  & $\rho_{\text{sqrt}}$ & 512 & 1.0859 & 164.34 & \textbf{0.6026} & \textbf{23.76} & \textbf{0.1284} & 0.5123 & 197.26 & 0.6485 & 25.08 & 0.1545 \\
 &  & $\rho_{\text{linear}}$ & 1024 & \textbf{1.0150} & \textbf{164.56} & 0.5874 & 23.23 & 0.1348 & \textbf{0.4963} & \textbf{197.90} & \textbf{0.6542} & \textbf{25.20} & \textbf{0.1510} \\
\addlinespace[2pt]
\hline
\addlinespace[2pt]
\multirow{3}{*}{Micro} & \multirow{3}{*}{256} & $\rho_{\text{fixed}}$ & 256 & 2.9980 & 126.72 & 0.5043 & 20.35 & 0.2120 & 1.5485 & 164.26 & 0.5620 & 20.61 & 0.2657 \\
 &  & $\rho_{\text{sqrt}}$ & 512 & \textbf{2.7159} & 132.51 & \textbf{0.5562} & \textbf{22.04} & \textbf{0.1749} & 0.8977 & 181.49 & 0.6238 & 23.49 & 0.1836 \\
 &  & $\rho_{\text{linear}}$ & 1024 & 2.7766 & \textbf{132.93} & 0.5441 & 21.64 & 0.1837 & \textbf{0.8202} & \textbf{187.08} & \textbf{0.6406} & \textbf{24.15} & \textbf{0.1696} \\
\bottomrule
\end{tabular*}
\end{table*}

\begin{table*}[h]
\centering
\small
\ifdefined\XeTeXversion\fontfamily{lmr}\selectfont\fi
\setlength{\tabcolsep}{2pt}

\caption{\textbf{Reconstruction across wide and tall image geometries.} Exchanging height and width preserves image area and the latent budget under each rule. The jointly trained tokenizer yields closely paired reconstruction scores across orientations at both text-token capacities and both backbone sizes. PSNR is in dB. Bold denotes the best value within each model and text-token capacity for each orientation.}
\label{tab:results_rect}
\begin{tabular*}{\textwidth}{@{\extracolsep{\fill}}cclr*{10}{c}@{}}
\toprule
& & & & \multicolumn{5}{c}{$256\times512$ (wide)} & \multicolumn{5}{c}{$512\times256$ (tall)} \\
\cmidrule(lr){5-9}\cmidrule(l){10-14}
\textbf{Model} & \textbf{\textit{T}} & \textbf{Rule} & \textbf{\textit{K}} & \textbf{rFID}$\downarrow$ & \textbf{rIS}$\uparrow$ & \textbf{SSIM}$\uparrow$ & \textbf{PSNR}$\uparrow$ & \textbf{LPIPS}$\downarrow$ & \textbf{rFID}$\downarrow$ & \textbf{rIS}$\uparrow$ & \textbf{SSIM}$\uparrow$ & \textbf{PSNR}$\uparrow$ & \textbf{LPIPS}$\downarrow$ \\
\midrule
\multirow{3}{*}{Base} & \multirow{3}{*}{128} & $\rho_{\text{fixed}}$ & 256 & 0.8158 & 99.49 & 0.6192 & 23.80 & 0.1694 & 0.8054 & 102.77 & 0.6228 & 23.92 & 0.1680 \\
 &  & $\rho_{\text{sqrt}}$ & 362 & 0.8414 & 101.17 & 0.6436 & 25.14 & 0.1488 & 0.7947 & 104.84 & 0.6473 & 25.18 & 0.1469 \\
 &  & $\rho_{\text{linear}}$ & 512 & \textbf{0.5926} & \textbf{105.46} & \textbf{0.6758} & \textbf{26.48} & \textbf{0.1218} & \textbf{0.5928} & \textbf{108.59} & \textbf{0.6748} & \textbf{26.32} & \textbf{0.1230} \\
\addlinespace[2pt]
\hline
\addlinespace[2pt]
\multirow{3}{*}{Base} & \multirow{3}{*}{256} & $\rho_{\text{fixed}}$ & 256 & 0.8034 & 100.99 & 0.6259 & 24.20 & 0.1611 & 0.7854 & 104.36 & 0.6285 & 24.24 & 0.1608 \\
 &  & $\rho_{\text{sqrt}}$ & 362 & 0.6939 & \textbf{104.04} & 0.6614 & \textbf{25.97} & 0.1305 & 0.6760 & \textbf{107.28} & 0.6635 & \textbf{25.93} & 0.1299 \\
 &  & $\rho_{\text{linear}}$ & 512 & \textbf{0.6530} & 103.15 & \textbf{0.6618} & 25.80 & \textbf{0.1301} & \textbf{0.6211} & 106.63 & \textbf{0.6652} & 25.86 & \textbf{0.1296} \\
\addlinespace[2pt]
\hline
\addlinespace[2pt]
\multirow{3}{*}{Micro} & \multirow{3}{*}{256} & $\rho_{\text{fixed}}$ & 256 & 1.5252 & 88.95 & 0.5727 & 21.71 & 0.2208 & 1.5105 & 92.30 & 0.5787 & 21.91 & 0.2169 \\
 &  & $\rho_{\text{sqrt}}$ & 362 & 1.1602 & 93.83 & 0.6301 & 24.14 & 0.1642 & 1.1368 & 97.33 & 0.6317 & 24.12 & 0.1646 \\
 &  & $\rho_{\text{linear}}$ & 512 & \textbf{1.1051} & \textbf{95.69} & \textbf{0.6364} & \textbf{24.38} & \textbf{0.1599} & \textbf{1.0851} & \textbf{98.19} & \textbf{0.6382} & \textbf{24.36} & \textbf{0.1607} \\
\bottomrule
\end{tabular*}
\end{table*}

\begin{table*}[!t]
\centering
\small
\ifdefined\XeTeXversion\fontfamily{lmr}\selectfont\fi
\setlength{\tabcolsep}{2.7pt}
\setlength{\aboverulesep}{1pt}
\setlength{\belowrulesep}{1pt}
\renewcommand{\arraystretch}{0.97}
\caption{\textbf{Reconstruction and class-conditional generation on ImageNet-1K at two resolutions.}
Each \methodname{} configuration uses \textbf{a single tokenizer trained jointly across all four geometries} with the Base backbone and $T=256$.
\methodname{}-Caption replaces class names with dense image captions under linear allocation, keeping the backbone, text-token capacity, and training setup unchanged.
SDVAE and \methodname{} are evaluated in our setup. Generation uses DiT-XL except for TiTok.
Bold marks the best reported value per metric at each resolution. Dashes indicate unreported values. Full reconstruction metrics and $512\times512$ generation results for fixed allocation are provided in the appendix.}
\label{tab:generation}
\resizebox{\linewidth}{!}{%
\begin{tabular}{@{}lrr*{2}{rcccc}@{}}
\toprule
 & \multicolumn{2}{c}{Parameters (M)} & \multicolumn{5}{c}{$256\times256$} & \multicolumn{5}{c}{$512\times512$} \\
\cmidrule(lr){2-3}\cmidrule(lr){4-8}\cmidrule(l){9-13}
Method & Generator & Tokenizer & $K$ & rFID$\downarrow$ & rIS$\uparrow$ & gFID$\downarrow$ & gIS$\uparrow$ & $K$ & rFID$\downarrow$ & rIS$\uparrow$ & gFID$\downarrow$ & gIS$\uparrow$ \\
\midrule
\hspace{0.6em}TiTok (Large)$^{\dagger}$~\citep{titok} & 177 & 644 & 32 & 2.2100 & 195.50 & 2.770 & 199.80 & 64 & 1.7700 & -- & 2.740 & 221.10 \\
\hspace{0.6em}TiTok (Base)$^{\dagger}$~\citep{titok} & 177 & 202 & 64 & 1.7000 & 195.20 & 2.480 & 214.70 & 128 & 1.5200 & -- & 2.130 & 261.20 \\
\hspace{0.6em}SDVAE~\citep{ldm} & 675 & 84 & 256 & \textbf{0.6426} & 182.33 & 2.589 & 227.11 & 1024 & \textbf{0.2255} & 210.45 & 3.791 & 236.66 \\
\hspace{0.6em}TexTok-256$^{\dagger}$~\citep{textok} & 675 & 176 & 256 & 0.6900 & 192.60 & \textbf{1.460} & \textbf{303.10} & 256 & 0.7300 & 192.00 & \textbf{1.620} & \textbf{313.80} \\
\midrule
\rowcolor{black!6}
\multicolumn{13}{l}{\emph{Ours}} \\
\rowcolor{black!6}
\hspace{0.6em}\textbf{\methodname} ($\rho_{\text{sqrt}}$) & 675 & 176 & 256 & 1.0859 & 164.34 & 2.724 & 254.30 & 512 & 0.5123 & 197.26 & 1.733 & 269.07 \\
\rowcolor{black!6}
\hspace{0.6em}\textbf{\methodname} ($\rho_{\text{linear}}$) & 675 & 176 & 256 & 1.0150 & 164.56 & 2.330 & 265.11 & 1024 & 0.4963 & 197.90 & 1.843 & 270.21 \\
\rowcolor{black!6}
\hspace{0.6em}\textbf{\methodname{}-Caption} ($\rho_{\text{linear}}$) & 675 & 176 & 256 & 1.5945 & \textbf{216.01} & 3.726 & 226.94 & 1024 & 2.9391 & \textbf{229.66} & 4.520 & 223.41 \\
\bottomrule
\end{tabular}}
\par\vspace{2pt}
\parbox{\linewidth}{\footnotesize
$^{\dagger}$TiTok and TexTok reconstruction and generation scores are taken from their respective papers.}
\end{table*}

\begin{figure*}[!t]
\centering
\includegraphics[width=\linewidth]{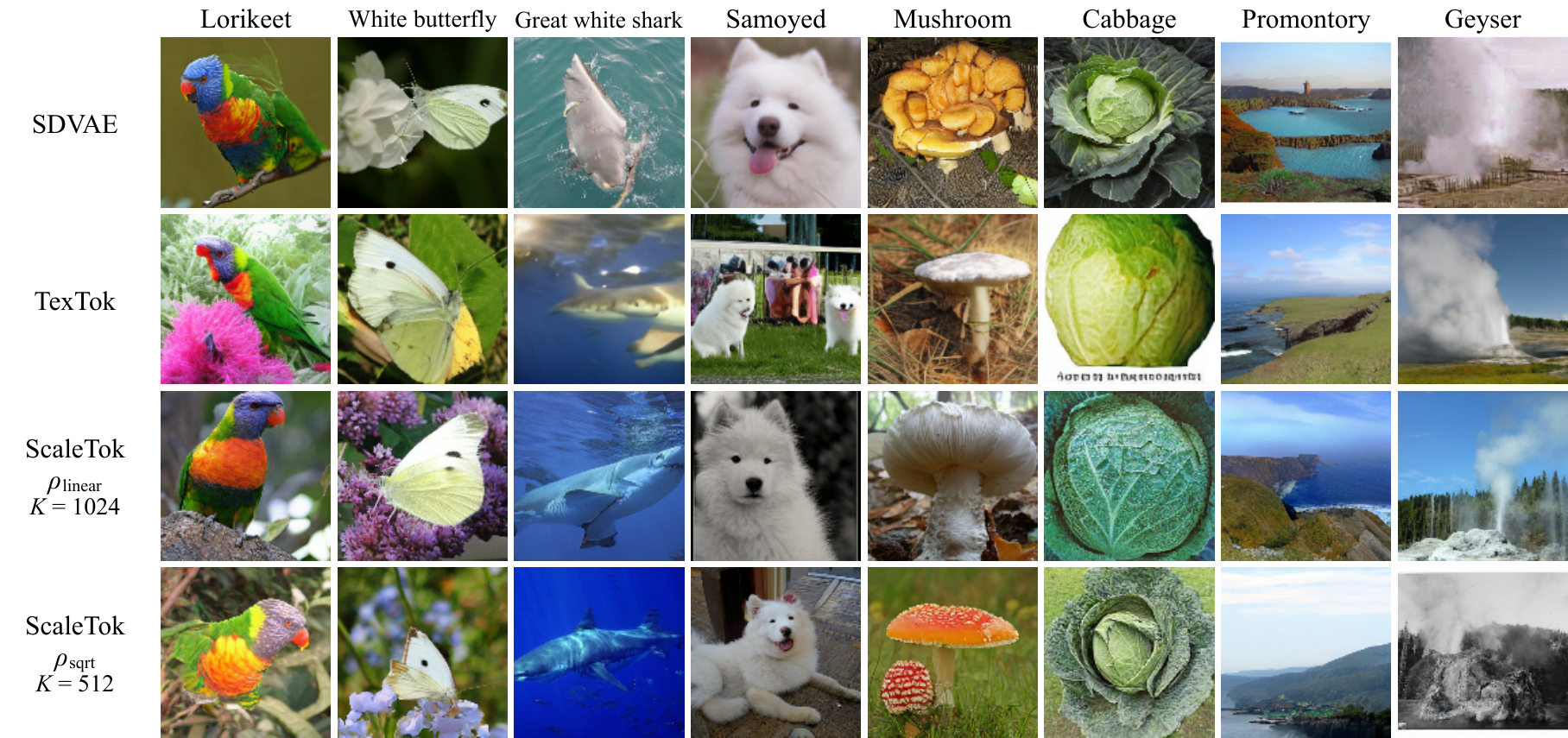}
\caption{\textbf{Class-conditional generation samples with DiT-XL on ImageNet-1K.}
At $512\times512$, DiT-XL achieves comparable gFID with square-root allocation (1.733 at 512 latent tokens) and linear allocation (1.843 at 1024 latent tokens). Each column compares the same class across different tokenizers.}
\label{fig:generation_samples}
\end{figure*}

\paragraph{Allocation and Conditioning Capacity.}
For Base at $T=128$ and $512\times512$, linear allocation gives the lowest rFID, while square-root allocation improves over fixed allocation with half as many visual tokens as linear (Table~\ref{tab:results_square}). Increasing $T$ from 128 to 256 narrows the gap: rFID improves under square-root allocation and worsens under linear allocation.
The same pattern holds for both rectangular geometries (see Table~\ref{tab:results_rect}). Because both text lengths encode the same class name, this interaction is consistent with a register-like role for the added positions: they can improve reconstruction at a constrained visual budget without lengthening $\mathbf{Z}$.

We further examine whether richer text content improves the representation at fixed capacity.
\methodname{}-Caption replaces class names with dense captions under linear allocation, keeping the Base backbone, $T=256$, visual budgets, and joint training across geometries unchanged.
At both square resolutions, dense captions increase rIS but worsen rFID, gFID, and gIS relative to class-name conditioning (Table~\ref{tab:generation}). Richer descriptions therefore do not consistently improve performance in this setting, complementing the finding that additional text-token positions can benefit reconstruction without adding descriptive information.

\paragraph{Backbone Capacity.}

The narrower Micro backbone also benefits substantially from square-root allocation. At $512\times512$ and $T=256$, square-root allocation captures nearly 90\% of the rFID improvement from fixed to linear allocation while using half as many visual tokens as linear (Table~\ref{tab:results_square}). The same pattern holds for wide and tall inputs: moving from fixed to square-root allocation yields a larger rFID gain than moving from square-root to linear (Table~\ref{tab:results_rect}).

\paragraph{Reconstruction across geometries.}
\label{sec:exp_geometry}
For each configuration, a single tokenizer trained jointly with CAPE reconstructs both square resolutions and both rectangular orientations (Tables~\ref{tab:results_square} and~\ref{tab:results_rect}). To assess orientation consistency (\textbf{RQ2}), we compare wide and tall crops at the same image area and visual token budget.
Across all nine configurations, SSIM differs by at most 0.006 between orientations. Figure~\ref{fig:qualitative} shows that linear allocation preserves the goldfinch's wing markings in the wide crop, while square-root allocation retains the fine markings around the macaws' eyes in both square and tall crops. We provide additional reconstructions for all three rules in the appendix, including fixed-budget examples with smoother textures at larger image sizes.

\subsection{Downstream Generator Cost}
\label{sec:exp_downstream}
At current budgets $K_\rho<D$, so halving the sequence approximately halves total DiT-XL compute while reducing its attention term quadratically. At $512\times512$, square-root allocation achieves this reduction relative to linear allocation while approaching its reconstruction fidelity and yielding a slightly lower gFID at the same guidance scale (Table~\ref{tab:generation}). At $512\times512$, fixed allocation further shortens the sequence and gives the lowest gFID and highest gIS among the three \methodname{} variants, despite its weaker reconstruction fidelity. Figure~\ref{fig:generation_samples} compares samples from the same ImageNet classes across tokenizers. We provide additional generation results and the full FLOP breakdown in the supplementary material.

Model size and sampling-step count also affect generation quality under a fixed inference budget~\citep{ldmscaling}, while Easy Consistency Tuning enables few-step sampling by fine-tuning pretrained diffusion models~\citep{consistencyeasy}. \methodname addresses a complementary source of cost by reducing the visual sequence processed at each denoising step.

\section{Discussion and Conclusion}

We presented \methodname, a unified tokenizer that represents varying image geometries with an explicitly controlled latent budget. By varying allocation rule, text-token capacity, and backbone width within one architecture, we show that useful latent length is not determined by image area alone. Fixed allocation increasingly sacrifices local detail, while linear allocation grows latent length in proportion to image area and increases downstream cost. Square-root allocation approaches linear reconstruction fidelity with a shorter sequence when tokenizer capacity is sufficient. Additional text-token positions improve constrained representations without changing text content, but can degrade performance at larger visual budgets. Register-like text capacity and backbone width therefore make latent length alone an incomplete measure of tokenizer capacity.

With CAPE, each jointly trained tokenizer yields similar reconstruction fidelity across wide and tall geometries. Under a common DiT-XL backbone, the shorter square-root representation also supports comparable generation quality at lower estimated cost per denoising step. These savings accumulate across generator layers and sampling steps, with greater relative savings as attention becomes dominant. Our evidence is limited to ImageNet geometries included during tokenizer training and does not establish generalization to unseen shapes or domains. Within this scope, \methodname shows that visual tokenization can scale with spatial extent without making latent length proportional to image area.

\section*{LLM Usage Statement}
We used Gemini to assist with revising the manuscript's structure, wording, and grammar; conducting literature searches and refining related-work discussions; and discussing the presentation and interpretation of experimental results. We also used Gemini to format tables and compose figures and captions from experimental results, published comparison data, and existing image samples.

For the research code, Gemini assisted with identifying and fixing bugs in implementations written by the authors. The authors take responsibility for the implementation, experimental results, and final manuscript, including the accuracy of references and the interpretation of results.

\section*{Acknowledgements}
We thank Christian (Chenyang) Qi for reviewing our manuscript and providing constructive feedback that improved its clarity and presentation.

{
    \small
    \bibliographystyle{ieeenat_fullname}
    \bibliography{main}
}

\newpage

\clearpage
\appendix

\section{Implementation Details}
\label{sec:appendix_implementation}
\label{sec:appendix_table}

We describe the tokenizer architecture and training procedure, followed by DiT-XL training and the sampling and evaluation protocol. Table~\ref{tab:appendix_hyperparams} summarizes the model and optimization settings.

\begin{table*}[!t]
\centering
\small
\setlength{\tabcolsep}{3pt}
\renewcommand{\arraystretch}{1.03}
\caption{\textbf{Model and optimization settings.} The tokenizer column describes the Base configuration. Each tokenizer is trained jointly across all four image geometries. The text-token and backbone variants are described in Section~\ref{sec:appendix_tokenizer}; tokenizer losses and generator sampling settings are given in Sections~\ref{sec:appendix_patchgan} and~\ref{sec:supp_sampling_evaluation}, respectively.}
\label{tab:appendix_hyperparams}
\begin{tabular}{@{}p{0.29\linewidth}p{0.345\linewidth}p{0.325\linewidth}@{}}
\toprule
Setting & \methodname{} tokenizer (Base) & DiT-XL generator \\
\midrule
\multicolumn{3}{l}{\textit{Architecture and inputs}} \\
Backbone & ViT-B encoder and decoder & 28 blocks, width 1152, 16 heads \\
Input & $256\times256$, $256\times512$, $512\times256$, $512\times512$ images & Standardized continuous latents \\
Patch size & $16\times16$ pixels & $1\times1$ latent tokens \\
Latent dimension, $d_z$ & 8 & 8 \\
Visual token budget & $K_{\mathrm{base}}=256$ at $256\times256$ & 256--1024 tokens \\
Positional embeddings & CAPE, $32\times32$ master grid & Sinusoidal \\
\midrule
\multicolumn{3}{l}{\textit{Optimization}} \\
Optimizer & Adam & AdamW \\
Optimizer $(\beta_1,\beta_2)$ & $(0.0,0.99)$ & $(0.9,0.99)$ \\
Learning rate & $10^{-4}$ (autoencoder and discriminator) & $5\times10^{-4}$ \\
Learning-rate schedule & Cosine decay, 1-epoch warmup & Cosine decay, 1-epoch warmup \\
Weight decay & 0 & 0.01 \\
Global batch size & 256 & 1024 (32 per chip) \\
Training duration & 270 epochs ($\approx1.35\times10^6$ steps) & 350 epochs (437,850 steps) \\
Precision & \texttt{bfloat16} & \texttt{float32} \\
EMA decay & Step-dependent, approaching 0.999 & Constant 0.999 \\
Hardware & TPU v5e & TPU v5e \\
\bottomrule
\end{tabular}
\end{table*}

\subsection{Tokenizer Architecture and Conditioning}
\label{sec:appendix_tokenizer}

\paragraph{Backbone configurations.}
We compare a ViT-B/16 tokenizer (Base) and a narrower tokenizer (Micro). Base uses a ViT-B/16 encoder and decoder, each with 12 transformer blocks, hidden width 768, 12 attention heads, and an MLP expansion ratio of four (intermediate width 3072). The attention head dimension is 64. The blocks use pre-LayerNorm with $\epsilon=10^{-6}$, and stochastic depth and dropout are both zero. Micro follows the same architecture as Base, with hidden width 192.

Each configuration uses a single tokenizer trained jointly on all four geometries. We train and evaluate both backbones under fixed, square-root, and linear allocation with $T=256$, and additionally train and evaluate Base with $T=128$ to isolate the effect of text-token capacity.

\paragraph{Continuous latent representation.}
The encoder processes non-overlapping $16\times16$ image patches and projects its visual latent tokens to $d_z=8$ channels. All three allocation rules use $K_{\mathrm{base}}=256$ tokens at $256\times256$; the allocation rule determines $K_\rho$ at larger image areas. These tokens form the one-dimensional continuous sequence $\mathbf{Z}\in\mathbb{R}^{K_\rho\times d_z}$. The Base decoder projects its output queries to RGB patches through a linear head of size $768\rightarrow16^2\cdot3$.

\paragraph{Continuous Aspect-Aware Positional Embeddings.}
Both the encoder and decoder use CAPE. Two learned tables, $PE_y,PE_x\in\mathbb{R}^{G\times D}$ with $G=32$, define row and column embeddings on a shared reference grid over $[0,1]^2$. For an input patch grid of height $H$ and width $W$, we crop the tables to
\begin{equation}
\begin{aligned}
H_{\mathrm{crop}} &= \operatorname{round}\!\left(G\frac{H}{\max(H,W)}\right),\\
W_{\mathrm{crop}} &= \operatorname{round}\!\left(G\frac{W}{\max(H,W)}\right).
\end{aligned}
\label{eq:supp_cape_crop}
\end{equation}
We independently resize the cropped row and column tables to $H$ and $W$ entries using one-dimensional linear interpolation. Patch $(i,j)$ receives their sum:
\begin{equation}
PE(i,j)=PE_{y,\mathrm{interp}}(i)+PE_{x,\mathrm{interp}}(j).
\label{eq:supp_cape_embedding}
\end{equation}
Cropping before interpolation preserves the aspect ratio represented by the shared coordinates.

\paragraph{Text conditioning.}
A frozen T5-XL produces text embeddings of width 2048 for the encoder and decoder.
The input follows the template \texttt{``A \{resolution\} crop of an image of \{text\}.''} and is padded to $T=128$ or $T=256$ positions.
The class-name experiments keep the text content fixed when changing $T$.
The decoder receives fresh text embeddings alongside its visual query sequence.
\methodname{}-Caption uses dense image captions in place of class names, with the same Base backbone, $T=256$, linear allocation, and joint training setup.
We generate these captions using Gemini 3.5 Flash-Lite (\texttt{gemini-3.5-flash-lite}) \cite{gemini35flashlite} with the prompt: ``Write a detailed 75-word caption for this image. Describe the main subjects, background, colors, visual elements, and composition in detail.''

\subsection{Tokenizer Training}
\label{sec:appendix_patchgan}

\paragraph{Optimization and training schedule.}
We train the tokenizer for 270 epochs, alternating batches across the four geometries. The autoencoder and discriminator both use Adam with the optimization settings in Table~\ref{tab:appendix_hyperparams}.

\paragraph{Reconstruction and perceptual losses.}
For input $x$ and reconstruction $\hat{x}$, the tokenizer objective combines pixel, perceptual, and adversarial losses:
\begin{equation}
\begin{aligned}
\mathcal{L}_{\mathrm{tok}}={}&\|x-\hat{x}\|_1
+\lambda_{\mathrm{perc}}\mathcal{L}_{\mathrm{LPIPS}}(x,\hat{x})\\
&+\lambda_{\mathrm{adv}}\mathcal{L}_{\mathrm{adv}}(\hat{x}).
\end{aligned}
\label{eq:supp_tokenizer_loss}
\end{equation}
We use VGG-based LPIPS with $\lambda_{\mathrm{perc}}=0.1$. The adversarial term is the non-saturating GAN loss described below.

\paragraph{Discriminator.}
A fully convolutional PatchGAN processes the RGB image through four downsampling layers and a scoring head. All convolutions use padding one. Each downsampling layer is followed by LeakyReLU with slope 0.2; the discriminator also uses spectral normalization. Its architecture is
\begin{center}
\small
\setlength{\tabcolsep}{4pt}
\begin{tabular}{@{}lccc@{}}
\toprule
Layer & Channels & Kernel & Stride \\
\midrule
1 & $3\rightarrow128$ & $4\times4$ & 2 \\
2 & $128\rightarrow256$ & $4\times4$ & 2 \\
3 & $256\rightarrow512$ & $4\times4$ & 2 \\
4 & $512\rightarrow1024$ & $4\times4$ & 2 \\
Head & $1024\rightarrow1$ & $3\times3$ & 1 \\
\bottomrule
\end{tabular}
\end{center}
The output contains one score per location on a grid at one-sixteenth of the image height and width.

\paragraph{Adversarial training.}
The discriminator is disabled for the first 80,000 steps (approximately 16 epochs). \mbox{After this warmup}, its logistic loss with R1 regularization is
\begin{equation}
\begin{aligned}
\mathcal{L}_{\mathrm{D,R1}}={}&-\mathbb{E}_{x}[\log\sigma(D(x))]\\
&-\mathbb{E}_{\hat{x}}[\log(1-\sigma(D(\hat{x})))]\\
&+\frac{\gamma}{2}\mathbb{E}_{x}[\|\nabla_xD(x)\|_2^2],
\end{aligned}
\label{eq:supp_discriminator_loss}
\end{equation}
where $D$ is the discriminator, $\sigma$ is the sigmoid function, and $\gamma=10$. We also apply LeCAM regularization with weight $10^{-4}$. The tokenizer's adversarial weight is adapted using the gradient norms at its final decoder layer $G_\ell$:
\begin{equation}
\lambda_{\mathrm{adv}}=w_{\mathrm{adv}}\operatorname{clip}\!\left(
\frac{\|\nabla_{G_\ell}\mathcal{L}_1\|_2}
{\|\nabla_{G_\ell}\mathcal{L}_{\mathrm{adv}}\|_2+\epsilon},0,\tau\right),
\label{eq:supp_adaptive_weight}
\end{equation}
with $\epsilon=10^{-4}$, $\tau=1.5$, and $w_{\mathrm{adv}}=0.1$.

\paragraph{Tokenizer exponential moving average.}
We track an exponential moving average (EMA) of the autoencoder parameters:
\begin{equation}
\theta_{\mathrm{EMA}}^{(t)}=
\beta_t\theta_{\mathrm{EMA}}^{(t-1)}+(1-\beta_t)\theta^{(t)}.
\label{eq:supp_ema}
\end{equation}
The tokenizer uses a step-dependent decay,
\begin{equation}
\begin{aligned}
\beta_t&=\min\!\left(0.999,1-\frac{10}{10+t_{\mathrm{eff}}}\right),\\
t_{\mathrm{eff}}&=\max(0,t-80{,}000).
\end{aligned}
\label{eq:supp_tokenizer_ema_decay}
\end{equation}
Thus, the decay increases toward 0.999 after adversarial training begins.

\subsection{DiT-XL Training}
\label{sec:appendix_dit}

\paragraph{Latent preparation.}
We train a separate DiT-XL on the visual latents from each Base tokenizer with $T=256$. Before generator training, the latent channels are standardized as
\begin{equation}
\tilde{\mathbf{Z}}=\frac{\mathbf{Z}-\boldsymbol{\mu}}{\boldsymbol{\sigma}},
\label{eq:supp_standardization}
\end{equation}
where $\boldsymbol{\mu},\boldsymbol{\sigma}\in\mathbb{R}^{8}$ are computed from 10,000 validation images for each tokenizer. The statistics are broadcast across the visual token sequence.

\paragraph{Architecture and conditioning.}
DiT-XL has 28 transformer blocks, hidden width $D=1152$, 16 attention heads with head dimension 72, and MLP width 4608. Each eight-dimensional latent is treated as one input token. AdaLN-Zero modulates the blocks using timestep and semantic conditioning embeddings. All reported runs use sinusoidal positional embeddings. Gradient checkpointing is enabled in all 28 blocks.

\paragraph{Diffusion objective and optimization.}
The generator uses $v$-prediction. For standardized clean latents $z_0$ and Gaussian noise $\epsilon$, the noisy input and target are
\begin{equation}
z_t=\alpha_tz_0+\sigma_t\epsilon,
\qquad v_t=\alpha_t\epsilon-\sigma_tz_0.
\label{eq:supp_diffusion_target}
\end{equation}
We use 1,000 diffusion training timesteps with a scaled-linear noise schedule, $\beta\in[10^{-4},0.02]$. The schedule enforces \mbox{zero terminal SNR}. Conditioning is dropped with probability 0.10 for classifier-free guidance.

DiT-XL is trained for 350 epochs (437,850 steps) with AdamW using the settings in Table~\ref{tab:appendix_hyperparams}. Generator EMA follows Equation~\ref{eq:supp_ema} with constant decay $\beta_t=0.999$.

\subsection{Sampling and Evaluation}
\label{sec:supp_sampling_evaluation}

\paragraph{Sampling.}
We use deterministic DDIM sampling with 50 or 250 denoising steps and evaluate guidance scales from 1.0 to 4.0. Quantitative evaluation and qualitative sampling use the EMA checkpoints.

\paragraph{Evaluation protocol.}
Following the reconstruction evaluation protocol of \citet{textok}, we report rFID, rIS, SSIM, PSNR, and LPIPS on 50,000 images from the ImageNet-1K training set.
Validation images are used separately to estimate latent normalization statistics.
For class-conditional generation, we generate 50,000 images with 250-step DDIM sampling and compute gFID and gIS using the OpenAI ADM evaluation suite~\citep{adm}.

\paragraph{Comparisons.}
Table~\ref{tab:reconstruction_full} reports full reconstruction metrics, while Tables~\ref{tab:generation_256} and~\ref{tab:generation_512} report reconstruction and generation at the two square resolutions, including fixed allocation at $512\times512$. SDVAE and \methodname{} variants are evaluated in our setup; competitor scores are drawn from published results, as detailed in the table captions.
\par

\section{Broader Impact}
\label{sec:supp_broader_impact}

\methodname{} improves the computational efficiency of diffusion-based image generation through controlled latent token allocation. Our experiments use ImageNet-1K, a well-established benchmark for image recognition and class-conditional generation. The resulting insights support the development of more computationally accessible generative models. Applications beyond this benchmark should assess biases inherited from training images and automatically generated captions, particularly when generated content depicts people or demographic groups. Evaluation should account for the intended use, affected communities, and differences between training and deployment data, and inform safeguards appropriate to the application.

\onecolumn
\begingroup
\raggedbottom
\section{Additional Quantitative Results}
\label{sec:supp_quantitative}

Table~\ref{tab:reconstruction_full} reports full reconstruction metrics. Tables~\ref{tab:generation_256} and~\ref{tab:generation_512} compare reconstruction and generation at $256\times256$ and $512\times512$, respectively, grouping prior methods by model family.

\begin{table}[H]
\centering
\small
\setlength{\tabcolsep}{3pt}
\setlength{\aboverulesep}{1pt}
\setlength{\belowrulesep}{1pt}
\renewcommand{\arraystretch}{0.97}
\caption{\textbf{Full reconstruction results on ImageNet-1K at two resolutions.}
Each \methodname{} configuration uses \textbf{a single tokenizer trained jointly across all four geometries}, with the Base backbone and $T=256$.
TiTok and TexTok scores are from their respective papers; SDVAE and \methodname{} are evaluated in our setup.}
\label{tab:reconstruction_full}
\begin{tabularx}{\linewidth}{@{}>{\raggedright\arraybackslash}p{0.30\linewidth}*{7}{>{\centering\arraybackslash}X}@{}}
\toprule
Method & \shortstack{Tokenizer\\(M)} & $K$ & rFID$\downarrow$ & rIS$\uparrow$ & SSIM$\uparrow$ & PSNR$\uparrow$ & LPIPS$\downarrow$ \\
\midrule
\multicolumn{8}{c}{\textbf{ImageNet-1K $256\times256$}} \\
\midrule
\hspace{0.6em}TiTok (Large)~\citep{titok} & 644 & 32 & 2.2100 & 195.50 & -- & -- & -- \\
\hspace{0.6em}TiTok (Base)~\citep{titok} & 202 & 64 & 1.7000 & 195.20 & -- & -- & -- \\
\hspace{0.6em}SDVAE~\citep{ldm} & 84 & 256 & \textbf{0.6426} & 182.33 & \textbf{0.8623} & \textbf{30.94} & \textbf{0.0498} \\
\hspace{0.6em}TexTok-256~\citep{textok} & 176 & 256 & 0.6900 & 192.60 & 0.6454 & 24.38 & 0.0998 \\
\midrule
\rowcolor{black!6}
\multicolumn{8}{l}{\emph{Ours}} \\
\rowcolor{black!6}
\hspace{0.6em}\textbf{\methodname} ($\rho_{\text{fixed}}$) & 176 & 256 & 1.0177 & 163.52 & 0.5764 & 22.81 & 0.1403 \\
\rowcolor{black!6}
\hspace{0.6em}\textbf{\methodname} ($\rho_{\text{sqrt}}$) & 176 & 256 & 1.0859 & 164.34 & 0.6026 & 23.76 & 0.1284 \\
\rowcolor{black!6}
\hspace{0.6em}\textbf{\methodname} ($\rho_{\text{linear}}$) & 176 & 256 & 1.0150 & 164.56 & 0.5874 & 23.23 & 0.1348 \\
\rowcolor{black!6}
\hspace{0.6em}\textbf{\methodname{}-Caption} ($\rho_{\text{linear}}$) & 176 & 256 & 1.5945 & \textbf{216.01} & 0.6295 & 23.43 & 0.1382 \\
\midrule
\multicolumn{8}{c}{\textbf{ImageNet-1K $512\times512$}} \\
\midrule
\hspace{0.6em}TiTok (Large)~\citep{titok} & 644 & 64 & 1.7700 & -- & -- & -- & -- \\
\hspace{0.6em}TiTok (Base)~\citep{titok} & 202 & 128 & 1.5200 & -- & -- & -- & -- \\
\hspace{0.6em}SDVAE~\citep{ldm} & 84 & 1024 & \textbf{0.2255} & 210.45 & \textbf{0.9094} & \textbf{34.19} & \textbf{0.0502} \\
\hspace{0.6em}TexTok-256~\citep{textok} & 176 & 256 & 0.7300 & 192.00 & 0.6682 & 24.45 & 0.1875 \\
\midrule
\rowcolor{black!6}
\multicolumn{8}{l}{\emph{Ours}} \\
\rowcolor{black!6}
\hspace{0.6em}\textbf{\methodname} ($\rho_{\text{fixed}}$) & 176 & 256 & 0.7595 & 189.15 & 0.6030 & 22.79 & 0.2098 \\
\rowcolor{black!6}
\hspace{0.6em}\textbf{\methodname} ($\rho_{\text{sqrt}}$) & 176 & 512 & 0.5123 & 197.26 & 0.6485 & 25.08 & 0.1545 \\
\rowcolor{black!6}
\hspace{0.6em}\textbf{\methodname} ($\rho_{\text{linear}}$) & 176 & 1024 & 0.4963 & 197.90 & 0.6542 & 25.20 & 0.1510 \\
\rowcolor{black!6}
\hspace{0.6em}\textbf{\methodname{}-Caption} ($\rho_{\text{linear}}$) & 176 & 1024 & 2.9391 & \textbf{229.66} & 0.6302 & 24.06 & 0.1694 \\
\bottomrule
\end{tabularx}
\end{table}

\begin{table}[H]
\centering
\small
\setlength{\tabcolsep}{3pt}
\setlength{\aboverulesep}{1pt}
\setlength{\belowrulesep}{1pt}
\renewcommand{\arraystretch}{1.03}
\caption{\textbf{Reconstruction and class-conditional generation on ImageNet-1K at $256\times256$.}
Each \methodname{} configuration uses \textbf{a single tokenizer trained jointly across all four geometries}, with the Base backbone and $T=256$.
Published generation scores follow TexTok~\citep{textok} (Table~2); TiTok gIS is from its original paper.
Reconstruction scores follow TexTok (Table~1) and the comparisons in TiTok~\citep{titok}. SDVAE and \methodname{} are evaluated in our setup with DiT-XL. Dashes indicate unavailable or inapplicable values.
$^{*}$Before generator patchification. $^{\dagger}$Finest-scale token grid; VAR also generates coarser grids.}
\label{tab:generation_256}
\begin{tabularx}{\linewidth}{@{}>{\raggedright\arraybackslash}p{0.32\linewidth}*{7}{>{\centering\arraybackslash}X}@{}}
\toprule
 & \multicolumn{2}{c}{Parameters (M)} & & \multicolumn{2}{c}{Reconstruction} & \multicolumn{2}{c}{Generation} \\
\cmidrule(lr){2-3}\cmidrule(lr){5-6}\cmidrule(l){7-8}
Method & Generator & Tokenizer & $K$ & rFID$\downarrow$ & rIS$\uparrow$ & gFID$\downarrow$ & gIS$\uparrow$ \\
\midrule
\multicolumn{8}{l}{\emph{GANs}} \\
\hspace{0.6em}StyleGAN-XL~\citep{styleganxl} & 168 & -- & -- & -- & -- & 2.300 & 265.10 \\
\midrule
\multicolumn{8}{l}{\emph{Pixel diffusion}} \\
\hspace{0.6em}ADM-U~\citep{adm} & 731 & -- & -- & -- & -- & 3.940 & 215.80 \\
\hspace{0.6em}simple diffusion~\citep{simplediff} & 2000 & -- & -- & -- & -- & 2.440 & 256.30 \\
\hspace{0.6em}VDM++~\citep{vdmpp} & 2000 & -- & -- & -- & -- & 2.120 & 267.70 \\
\midrule
\multicolumn{8}{l}{\emph{Masked image modeling}} \\
\hspace{0.6em}MaskGIT~\citep{maskgit} & 227 & 66 & 256 & 2.2800 & -- & 6.180 & 182.10 \\
\hspace{0.6em}RCG~\citep{rcg} & 512 & 66 & 256 & -- & -- & 2.250 & 300.70 \\
\hspace{0.6em}TiTok-L-32~\citep{titok} & 177 & 644 & 32 & 2.2100 & 195.50 & 2.770 & 199.80 \\
\hspace{0.6em}TiTok-B-64~\citep{titok} & 177 & 202 & 64 & 1.7000 & 195.20 & 2.480 & 214.70 \\
\hspace{0.6em}TiTok-S-128~\citep{titok} & 287 & 72 & 128 & 1.7100 & -- & 1.970 & 281.80 \\
\hspace{0.6em}MAGVIT-v2~\citep{magvitv2} & 307 & 116 & 256 & $\sim$0.9 & -- & 1.780 & 319.40 \\
\hspace{0.6em}MaskBit~\citep{maskbit} & 305 & 54 & 256 & -- & -- & 1.520 & \textbf{328.60} \\
\midrule
\multicolumn{8}{l}{\emph{Autoregressive}} \\
\hspace{0.6em}VQGAN~\citep{vqgan} & 1400 & 23 & 256 & 7.9400 & -- & 15.780 & 78.30 \\
\hspace{0.6em}ViT-VQGAN~\citep{vitvqgan} & 1700 & 64 & 1024 & 1.2800 & -- & 4.170 & 175.10 \\
\hspace{0.6em}LlamaGen-3B~\citep{llamagen} & 3100 & 72 & 576 & -- & -- & 2.180 & 263.30 \\
\hspace{0.6em}VAR-d30~\citep{var} & 2000 & 109 & 256$^{\dagger}$ & -- & -- & 1.920 & 323.10 \\
\hspace{0.6em}MAR-H~\citep{mar} & 943 & 66 & 256 & -- & -- & 1.550 & 303.70 \\
\midrule
\multicolumn{8}{l}{\emph{Latent diffusion}} \\
\hspace{0.6em}LDM-4~\citep{ldm} & 400 & 55 & 4096 & \textbf{0.2700} & -- & 3.600 & 247.70 \\
\hspace{0.6em}U-ViT-H~\citep{uvit} & 501 & 84 & 1024$^{*}$ & 0.6200 & -- & 2.290 & 263.90 \\
\hspace{0.6em}DiT-XL/2~\citep{dit} & 675 & 84 & 1024$^{*}$ & 0.6200 & -- & 2.270 & 278.20 \\
\hspace{0.6em}DiffiT~\citep{diffit} & -- & -- & -- & -- & -- & 1.730 & 276.50 \\
\hspace{0.6em}MDTv2-XL/2~\citep{mdtv2} & 676 & 84 & 1024$^{*}$ & -- & -- & 1.580 & 314.70 \\
\hspace{0.6em}REPA + SiT-XL/2~\citep{repa} & 675 & 84 & 1024$^{*}$ & -- & -- & 1.800 & 284.00 \\
\hspace{0.6em}SDVAE + DiT-XL~\citep{ldm,dit} & 675 & 84 & 256 & 0.6426 & 182.33 & 2.589 & 227.11 \\
\hspace{0.6em}TexTok-32 + DiT-XL~\citep{textok} & 675 & 176 & 32 & 2.4000 & 156.20 & 2.750 & 294.60 \\
\hspace{0.6em}TexTok-64 + DiT-XL~\citep{textok} & 675 & 176 & 64 & 1.5300 & 169.80 & 2.060 & 290.00 \\
\hspace{0.6em}TexTok-128 + DiT-XL~\citep{textok} & 675 & 176 & 128 & 1.0400 & 183.30 & 1.660 & 294.40 \\
\hspace{0.6em}TexTok-256 + DiT-XL~\citep{textok} & 675 & 176 & 256 & 0.6900 & 192.60 & \textbf{1.460} & 303.10 \\
\midrule
\rowcolor{black!6}
\multicolumn{8}{@{}l@{}}{\hspace{3pt}\emph{Ours}} \\
\rowcolor{black!6}
\hspace{0.6em}\textbf{\methodname} ($\rho_{\text{sqrt}}$) & 675 & 176 & 256 & 1.0859 & 164.34 & 2.724 & 254.30 \\
\rowcolor{black!6}
\hspace{0.6em}\textbf{\methodname} ($\rho_{\text{linear}}$) & 675 & 176 & 256 & 1.0150 & 164.56 & 2.330 & 265.11 \\
\rowcolor{black!6}
\hspace{0.6em}\textbf{\methodname{}-Caption} ($\rho_{\text{linear}}$) & 675 & 176 & 256 & 1.5945 & \textbf{216.01} & 3.726 & 226.94 \\
\bottomrule
\end{tabularx}
\end{table}

\begin{table}[H]
\centering
\small
\setlength{\tabcolsep}{3pt}
\setlength{\aboverulesep}{1pt}
\setlength{\belowrulesep}{1pt}
\renewcommand{\arraystretch}{1.03}
\caption{\textbf{Reconstruction and class-conditional generation on ImageNet-1K at $512\times512$.}
Each \methodname{} configuration uses \textbf{a single tokenizer trained jointly across all four geometries}, with the Base backbone and $T=256$.
Published generation scores follow TexTok~\citep{textok} (Table~2); TiTok gIS and REPA result follow their corresponding papers~\citep{titok,repa}. SDVAE and \methodname{} are evaluated in our setup with DiT-XL.
Dashes indicate unavailable or inapplicable values.
$^{*}$Before generator patchification. $^{\dagger}$Finest-scale token grid; VAR also generates coarser grids.}
\label{tab:generation_512}
\begin{tabularx}{\linewidth}{@{}>{\raggedright\arraybackslash}p{0.32\linewidth}*{7}{>{\centering\arraybackslash}X}@{}}
\toprule
 & \multicolumn{2}{c}{Parameters (M)} & & \multicolumn{2}{c}{Reconstruction} & \multicolumn{2}{c}{Generation} \\
\cmidrule(lr){2-3}\cmidrule(lr){5-6}\cmidrule(l){7-8}
Method & Generator & Tokenizer & $K$ & rFID$\downarrow$ & rIS$\uparrow$ & gFID$\downarrow$ & gIS$\uparrow$ \\
\midrule
\multicolumn{8}{l}{\emph{GANs}} \\
\hspace{0.6em}StyleGAN-XL~\citep{styleganxl} & 168 & -- & -- & -- & -- & 2.410 & 267.80 \\
\midrule
\multicolumn{8}{l}{\emph{Pixel diffusion}} \\
\hspace{0.6em}ADM-U~\citep{adm} & 731 & -- & -- & -- & -- & 3.850 & 221.70 \\
\hspace{0.6em}simple diffusion~\citep{simplediff} & 2000 & -- & -- & -- & -- & 3.020 & 248.70 \\
\hspace{0.6em}VDM++~\citep{vdmpp} & 2000 & -- & -- & -- & -- & 2.650 & 278.10 \\
\midrule
\multicolumn{8}{l}{\emph{Masked image modeling}} \\
\hspace{0.6em}MaskGIT~\citep{maskgit} & 227 & 66 & 1024 & 1.9700 & -- & 7.320 & 156.00 \\
\hspace{0.6em}TiTok-L-64~\citep{titok} & 177 & 644 & 64 & 1.7700 & -- & 2.740 & 221.10 \\
\hspace{0.6em}TiTok-B-128~\citep{titok} & 177 & 202 & 128 & 1.5200 & -- & 2.130 & 261.20 \\
\hspace{0.6em}MAGVIT-v2~\citep{magvitv2} & 307 & 116 & 256 & 1.2200 & -- & 1.910 & \textbf{324.30} \\
\midrule
\multicolumn{8}{l}{\emph{Autoregressive}} \\
\hspace{0.6em}VAR-d36-s~\citep{var} & 2400 & 109 & 1024$^{\dagger}$ & -- & -- & 2.630 & 303.20 \\
\hspace{0.6em}MAR-L~\citep{mar} & 481 & 66 & 1024 & -- & -- & 1.730 & 279.90 \\
\midrule
\multicolumn{8}{l}{\emph{Latent diffusion}} \\
\hspace{0.6em}U-ViT-H~\citep{uvit} & 501 & 84 & 4096$^{*}$ & \textbf{0.1900} & -- & 4.050 & 263.80 \\
\hspace{0.6em}DiT-XL/2~\citep{dit} & 675 & 84 & 4096$^{*}$ & \textbf{0.1900} & -- & 3.040 & 240.80 \\
\hspace{0.6em}DiffiT~\citep{diffit} & 562 & 84 & 4096$^{*}$ & -- & -- & 2.670 & 252.10 \\
\hspace{0.6em}REPA + SiT-XL/2~\citep{repa} & 675 & 84 & 4096$^{*}$ & -- & -- & 2.080 & 274.60 \\
\hspace{0.6em}EDM2-XXL~\citep{edm2} & 1500 & 84 & 4096 & -- & -- & 1.810 & -- \\
\hspace{0.6em}SDVAE + DiT-XL~\citep{ldm,dit} & 675 & 84 & 1024 & 0.2255 & 210.45 & 3.791 & 236.66 \\
\hspace{0.6em}TexTok-32 + DiT-XL~\citep{textok} & 675 & 176 & 32 & 2.3300 & 161.50 & 2.740 & 303.20 \\
\hspace{0.6em}TexTok-64 + DiT-XL~\citep{textok} & 675 & 176 & 64 & 1.5200 & 171.70 & 1.990 & 301.90 \\
\hspace{0.6em}TexTok-128 + DiT-XL~\citep{textok} & 675 & 176 & 128 & 0.9700 & 185.50 & 1.800 & 305.40 \\
\hspace{0.6em}TexTok-256 + DiT-XL~\citep{textok} & 675 & 176 & 256 & 0.7300 & 192.00 & \textbf{1.620} & 313.80 \\
\midrule
\rowcolor{black!6}
\multicolumn{8}{@{}l@{}}{\hspace{3pt}\emph{Ours}} \\
\rowcolor{black!6}
\hspace{0.6em}\textbf{\methodname} ($\rho_{\text{fixed}}$) & 675 & 176 & 256 & 0.7595 & 189.15 & 1.721 & 318.67 \\
\rowcolor{black!6}
\hspace{0.6em}\textbf{\methodname} ($\rho_{\text{sqrt}}$) & 675 & 176 & 512 & 0.5123 & 197.26 & 1.733 & 269.07 \\
\rowcolor{black!6}
\hspace{0.6em}\textbf{\methodname} ($\rho_{\text{linear}}$) & 675 & 176 & 1024 & 0.4963 & 197.90 & 1.843 & 270.21 \\
\rowcolor{black!6}
\hspace{0.6em}\textbf{\methodname{}-Caption} ($\rho_{\text{linear}}$) & 675 & 176 & 1024 & 2.9391 & \textbf{229.66} & 4.520 & 223.41 \\
\bottomrule
\end{tabularx}
\end{table}

\endgroup
\section{Computational Cost}
\label{sec:appendix_flops}

To evaluate the operational efficiency of \methodname{}, Table~\ref{tab:appendix_tokenizer_flops} and Table~\ref{tab:appendix_dit_flops} provide comprehensive FLOP breakdowns across all spatial resolutions ($256\times 256$, $256\times 512$, $512\times 512$) and token scaling policies (Linear, Square-Root, and Fixed) for both Stage~1 Visual Tokenizer (Encoder + Decoder) and Stage~2 Latent Diffusion Transformer (DiT-XL). 

\begin{table*}[ht]
\centering
\small
\caption{\textbf{Stage~1: Multi-resolution visual tokenizer FLOPs (encoder and decoder).}
FLOP breakdowns for the symmetric ViT-Base encoder and decoder across image geometries and allocation rules.
The patch count is $N_{\text{patches}}=H_{\text{pix}}W_{\text{pix}}/P^2$, with $P=16$.
The listed sequence length $S=N_{\text{patches}}+N_{\text{latents}}$ counts only visual positions; reported FLOPs also include the $T$ text-token positions participating in encoder and decoder self-attention.}
\label{tab:appendix_tokenizer_flops}
\resizebox{\linewidth}{!}{
\begin{tabular}{lccccccccc}
\toprule
\textbf{Resolution} & \textbf{Pixel Count} & \textbf{Scaling Policy} & \textbf{$N_{\text{patches}}$} & \textbf{$N_{\text{latents}}$} & \textbf{Seq Len ($S$)} & \textbf{Linear/MLP [GFLOPs]} & \textbf{Attention [GFLOPs]} & \textbf{Total Compute [GFLOPs]} & \textbf{\% Compute vs.\ Linear} \\
\midrule
\multirow{3}{*}{$256\times 256$} & \multirow{3}{*}{$65{,}536$} 
& Linear & 256 & 256 & 512 & 173.94 & 19.33 & 193.3 & $0.0\%$ \\
& & Sqrt   & 256 & 256 & 512 & 173.94 & 19.33 & 193.3 & $0.0\%$ \\
& & Fixed  & 256 & 256 & 512 & 173.94 & 19.33 & 193.3 & $0.0\%$ \\
\midrule
\multirow{3}{*}{\shortstack[l]{$256\times 512$ \\ (or $512\times 256$)}} & \multirow{3}{*}{$131{,}072$}
& Linear & 512 & 512 & 1024 & 347.89 & 77.31 & 425.2 & $0.0\%$ \\
& & Sqrt   & 512 & 362 & 874  & 296.93 & 56.32 & 353.3 & $-16.9\%$ \\
& & Fixed  & 512 & 256 & 768  & 260.92 & 43.49 & 304.4 & $-28.4\%$ \\
\midrule
\multirow{3}{*}{$512\times 512$} & \multirow{3}{*}{$262{,}144$}
& Linear & 1024 & 1024 & 2048 & 695.78 & 309.24 & 1005.0 & $0.0\%$ \\
& & Sqrt   & 1024 & 512  & 1536 & 521.84 & 173.95 & 695.8  & $-30.8\%$ \\
& & Fixed  & 1024 & 256  & 1280 & 434.87 & 120.80 & 555.7  & $-44.7\%$ \\
\bottomrule
\end{tabular}
}
\end{table*}

\begin{table*}[ht]
\centering
\small
\caption{\textbf{Stage 2: Latent Diffusion Transformer (DiT-XL) FLOPs per Denoising Step.} FLOP scaling per diffusion step as a function of latent token sequence length $S_{\text{DiT}} = N_{\text{latents}}$. The sub-linear Square-Root policy delivers a \textbf{2.14$\times$ ratio of linear to square-root FLOPs} and \textbf{53.2\% total compute reduction} at $512\times 512$ compared to linear patch allocation.}
\label{tab:appendix_dit_flops}
\resizebox{\linewidth}{!}{
\begin{tabular}{lcccccccc}
\toprule
\textbf{Resolution} & \textbf{Pixel Count} & \textbf{Scaling Policy} & \textbf{$N_{\text{latents}}$ ($S_{\text{DiT}}$)} & \textbf{Linear/MLP [GFLOPs]} & \textbf{Attention [GFLOPs]} & \textbf{Total Compute [GFLOPs]} & \textbf{Compute Reduction} & \textbf{Linear / Rule FLOPs} \\
\midrule
\multirow{3}{*}{$256\times 256$} & \multirow{3}{*}{$65{,}536$}
& Linear & 256 & 228.30 & 8.46 & 236.8 & $0.0\%$ & $1.00\times$ \\
& & Sqrt   & 256 & 228.30 & 8.46 & 236.8 & $0.0\%$ & $1.00\times$ \\
& & Fixed  & 256 & 228.30 & 8.46 & 236.8 & $0.0\%$ & $1.00\times$ \\
\midrule
\multirow{3}{*}{\shortstack[l]{$256\times 512$ \\ (or $512\times 256$)}} & \multirow{3}{*}{$131{,}072$}
& Linear & 512 & 456.61 & 33.82 & 490.4 & $0.0\%$ & $1.00\times$ \\
& & Sqrt   & 362 & 322.84 & 16.91 & 339.8 & $-30.7\%$ & $1.44\times$ \\
& & Fixed  & 256 & 228.30 & 8.46  & 236.8 & $-51.7\%$ & $2.07\times$ \\
\midrule
\multirow{3}{*}{$512\times 512$} & \multirow{3}{*}{$262{,}144$}
& Linear & 1024 & 913.22 & 135.29 & 1048.5 & $0.0\%$ & $1.00\times$ \\
& & Sqrt   & 512  & 456.61 & 33.82  & 490.4  & $-53.2\%$ & $2.14\times$ \\
& & Fixed  & 256  & 228.30 & 8.46   & 236.8  & $-77.4\%$ & $4.43\times$ \\
\bottomrule
\end{tabular}
}
\end{table*}

\newpage

\section{Additional Qualitative Results}
\label{sec:supp_qualitative}
\subsection{Image Reconstruction}
\label{sec:supp_reconstruction}

We provide additional reconstruction examples for all three allocation rules across the four training geometries. Each pair shows the input on the left and its reconstruction on the right.

\begin{figure*}[!htbp]
\centering\small
\textbf{Fixed allocation ($\rho_{\mathrm{fixed}}$)}\par\vspace{5pt}
\setlength{\tabcolsep}{0pt}
\renewcommand{\arraystretch}{1}
\begin{tabular}{@{}c@{\hspace{2pt}}c@{\hspace{10pt}}c@{\hspace{2pt}}c@{}}
\multicolumn{2}{c}{$256\times256$, $K=256$} & \multicolumn{2}{c}{$512\times512$, $K=256$} \\[2pt]
Input & Reconstruction & Input & Reconstruction \\[3pt]
\includegraphics[width=90pt]{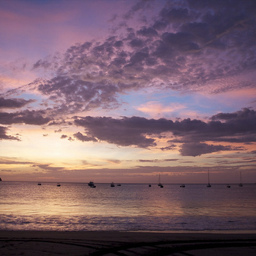} & \includegraphics[width=90pt]{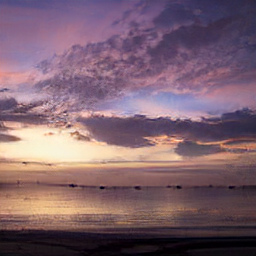} & \includegraphics[width=90pt]{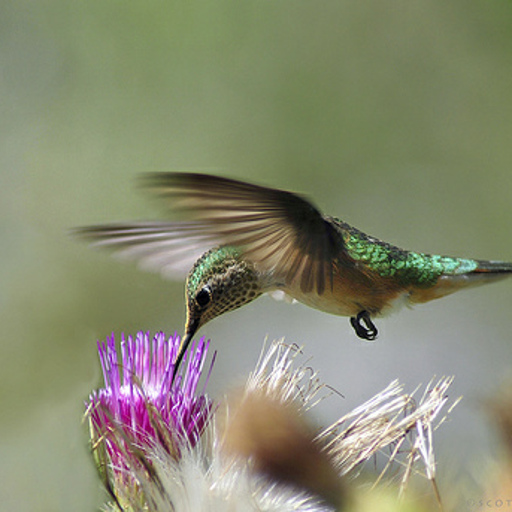} & \includegraphics[width=90pt]{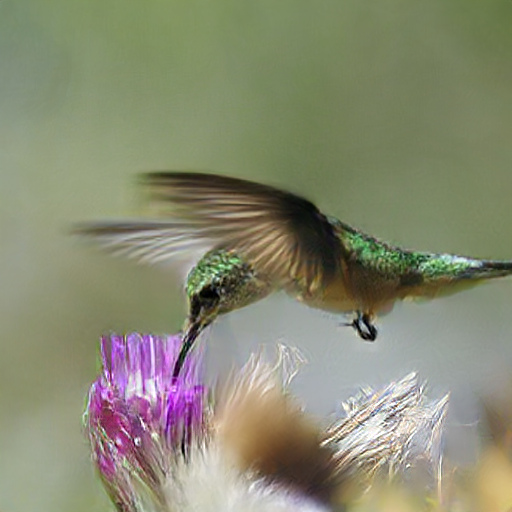} \\[3pt]
\includegraphics[width=90pt]{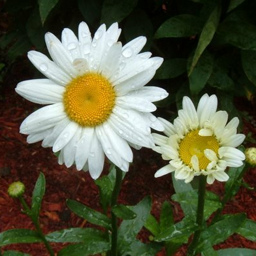} & \includegraphics[width=90pt]{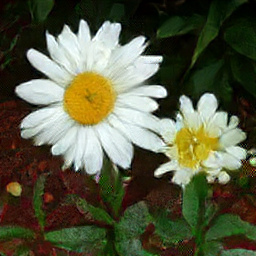} & \includegraphics[width=90pt]{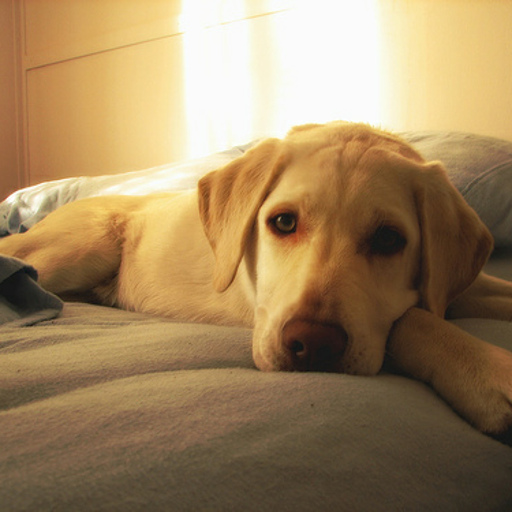} & \includegraphics[width=90pt]{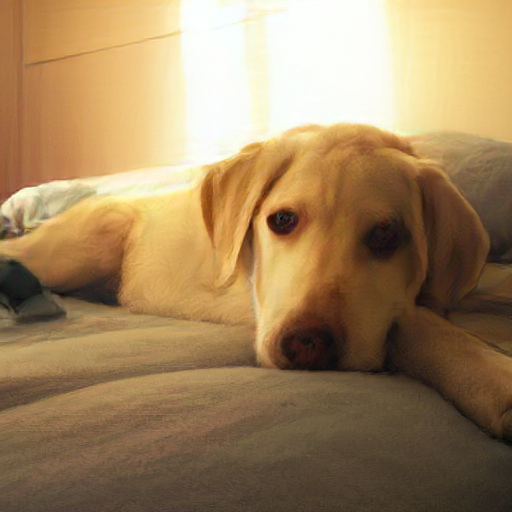} \\[3pt]
\includegraphics[width=90pt]{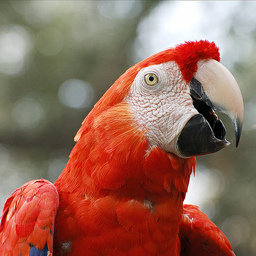} & \includegraphics[width=90pt]{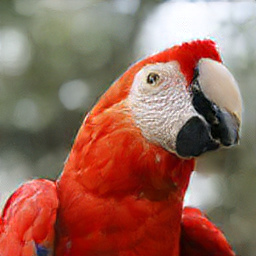} & \includegraphics[width=90pt]{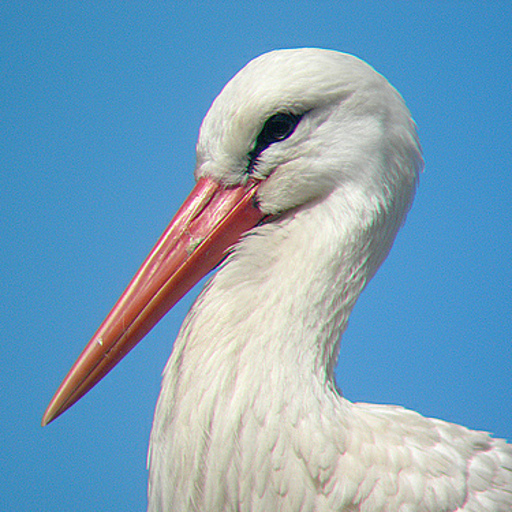} & \includegraphics[width=90pt]{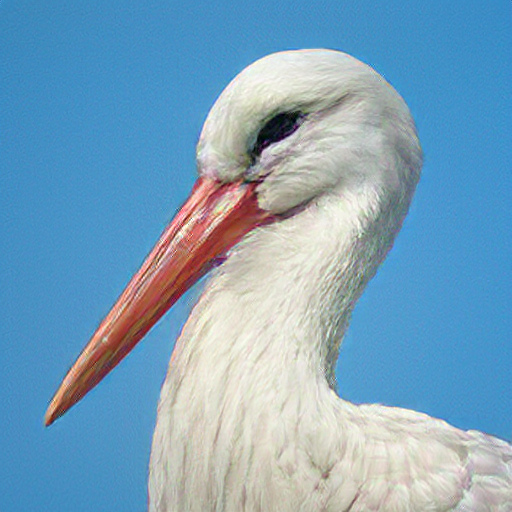} \\[3pt]
\includegraphics[width=90pt]{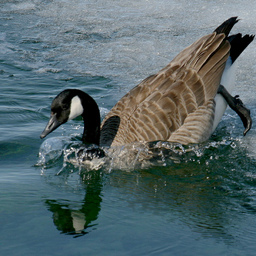} & \includegraphics[width=90pt]{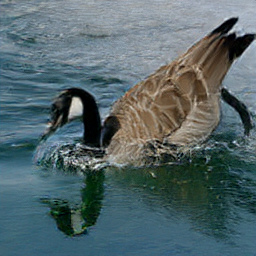} & \includegraphics[width=90pt]{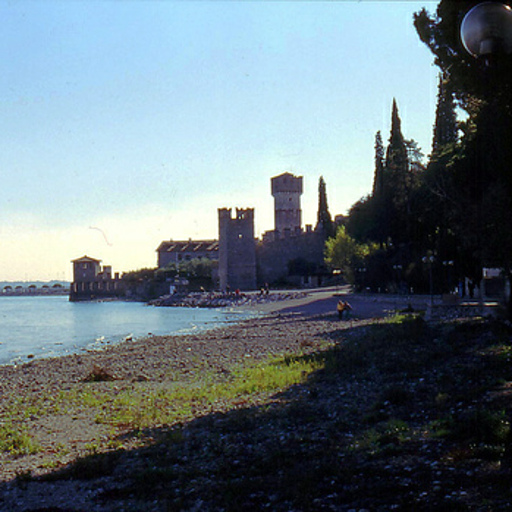} & \includegraphics[width=90pt]{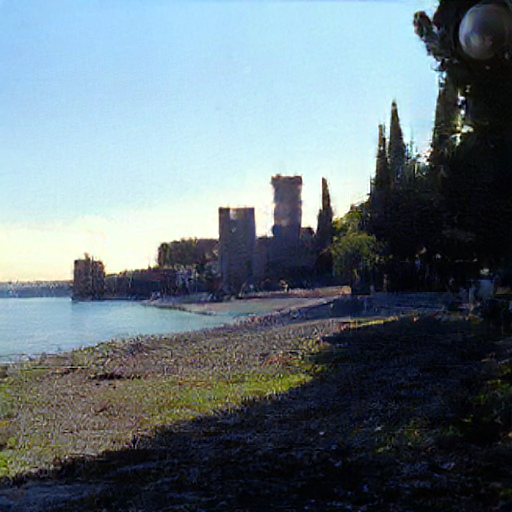} \\[3pt]
\includegraphics[width=90pt]{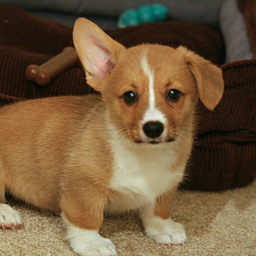} & \includegraphics[width=90pt]{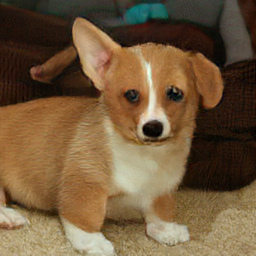} & \includegraphics[width=90pt]{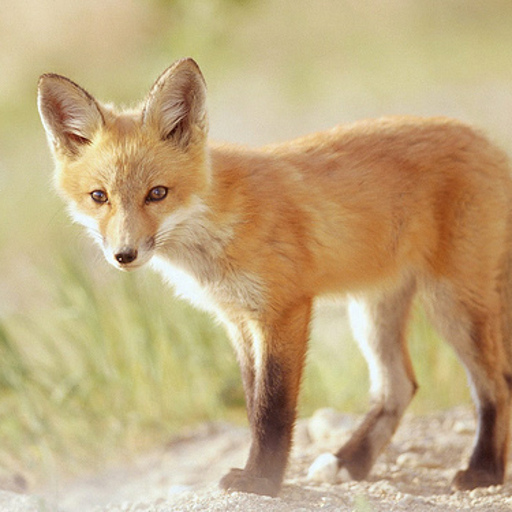} & \includegraphics[width=90pt]{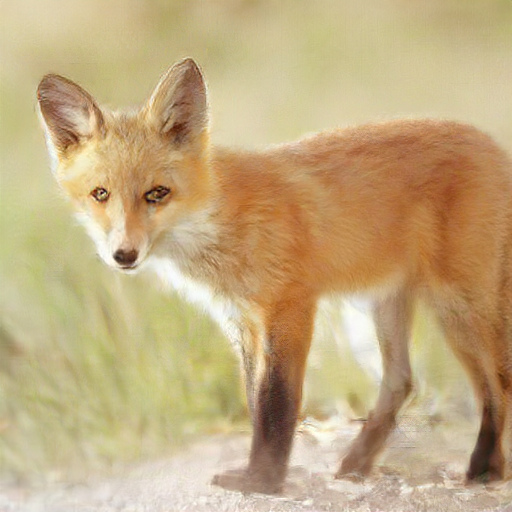} \\[3pt]
\end{tabular}
\caption{\textbf{Additional square-image reconstructions under fixed allocation.} A single tokenizer handles both resolutions as part of joint training across all four geometries. Each pair shows the input (left) and its reconstruction (right). The visual budget $K$ is shown above each column group.}
\label{fig:supp_reconstruction_fixed_1}
\end{figure*}

\begin{figure*}[!htbp]
\centering\small
\textbf{Fixed allocation ($\rho_{\mathrm{fixed}}$)}\par\vspace{5pt}
\setlength{\tabcolsep}{0pt}
\renewcommand{\arraystretch}{1}
\begin{tabular}{@{}c@{\hspace{2pt}}c@{\hspace{10pt}}c@{\hspace{2pt}}c@{}}
\multicolumn{4}{c}{$256\times512$, $K=256$} \\[2pt]
Input & Reconstruction & Input & Reconstruction \\[3pt]
\includegraphics[width=90pt]{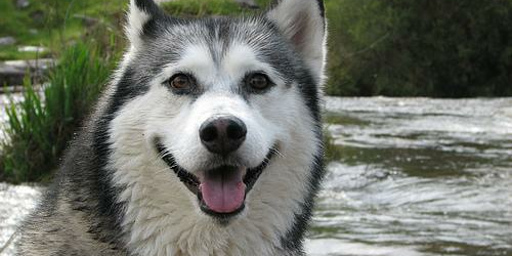} & \includegraphics[width=90pt]{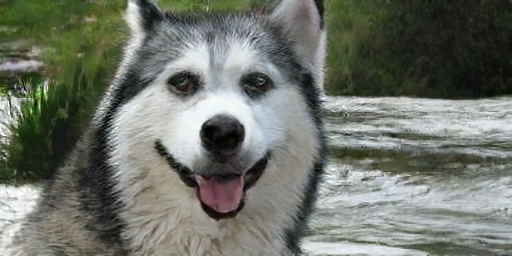} & \includegraphics[width=90pt]{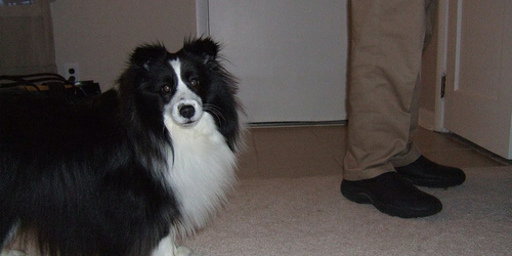} & \includegraphics[width=90pt]{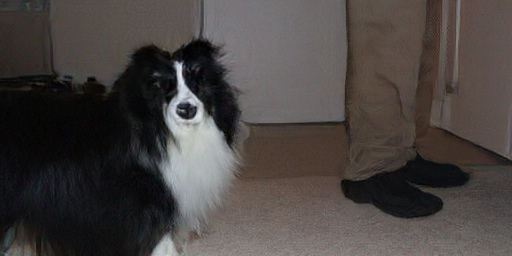} \\[3pt]
\includegraphics[width=90pt]{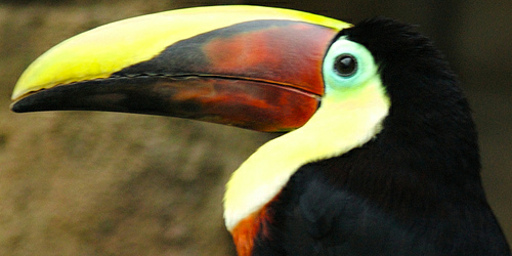} & \includegraphics[width=90pt]{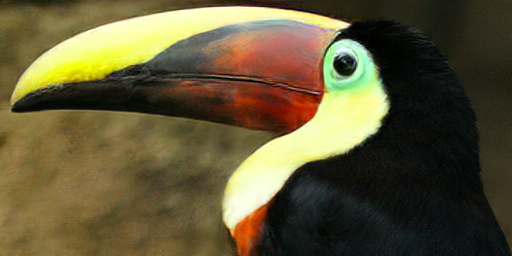} & \includegraphics[width=90pt]{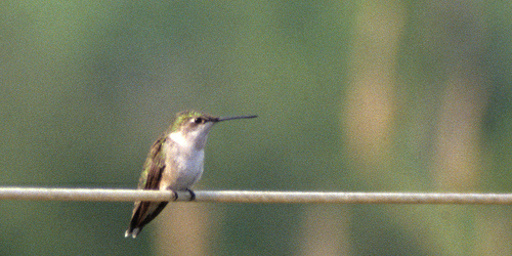} & \includegraphics[width=90pt]{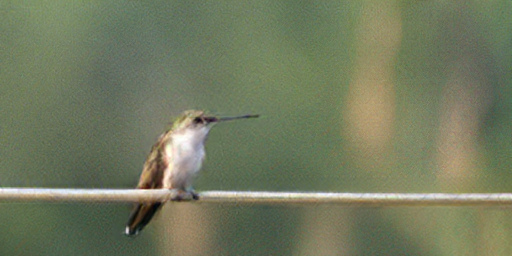} \\[3pt]
\noalign{\vskip 5pt}
\multicolumn{4}{c}{$512\times256$, $K=256$} \\[2pt]
Input & Reconstruction & Input & Reconstruction \\[3pt]
\includegraphics[width=90pt]{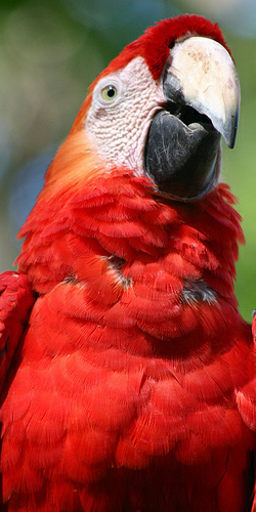} & \includegraphics[width=90pt]{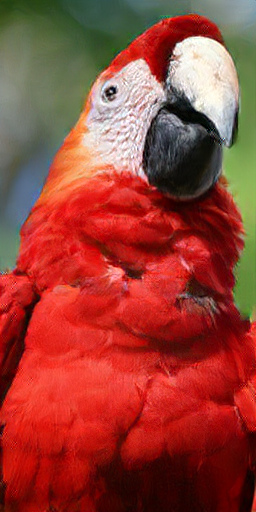} & \includegraphics[width=90pt]{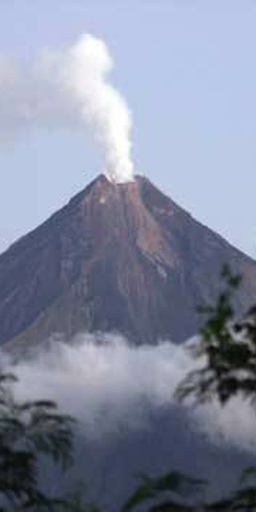} & \includegraphics[width=90pt]{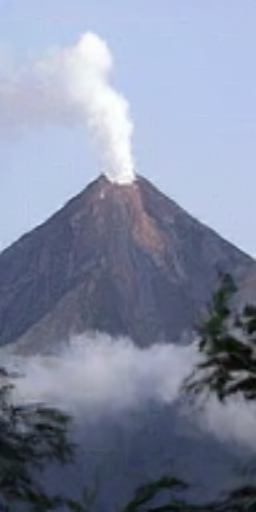} \\[3pt]
\includegraphics[width=90pt]{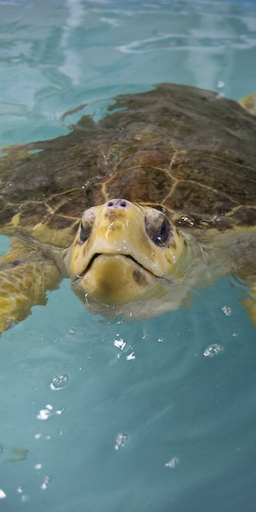} & \includegraphics[width=90pt]{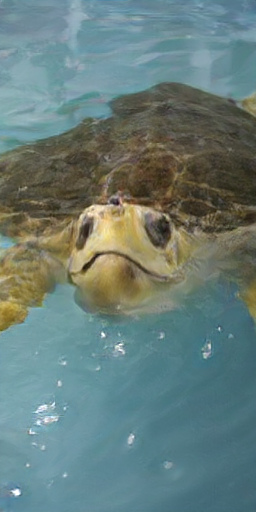} & \includegraphics[width=90pt]{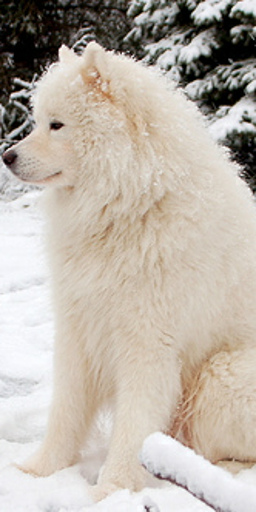} & \includegraphics[width=90pt]{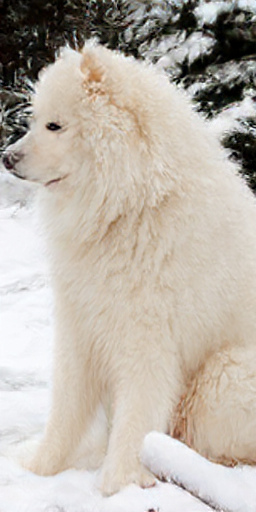} \\[3pt]
\end{tabular}
\caption{\textbf{Additional rectangular-image reconstructions under fixed allocation.} A single tokenizer handles both orientations as part of joint training across all four geometries. Each pair shows the input (left) and its reconstruction (right), with the original aspect ratio preserved. The visual budget $K$ is shown above each group.}
\label{fig:supp_reconstruction_fixed_2}
\end{figure*}

\begin{figure*}[!htbp]
\centering\small
\textbf{Square-root allocation ($\rho_{\mathrm{sqrt}}$)}\par\vspace{5pt}
\setlength{\tabcolsep}{0pt}
\renewcommand{\arraystretch}{1}
\begin{tabular}{@{}c@{\hspace{2pt}}c@{\hspace{10pt}}c@{\hspace{2pt}}c@{}}
\multicolumn{2}{c}{$256\times256$, $K=256$} & \multicolumn{2}{c}{$512\times512$, $K=512$} \\[2pt]
Input & Reconstruction & Input & Reconstruction \\[3pt]
\includegraphics[width=90pt]{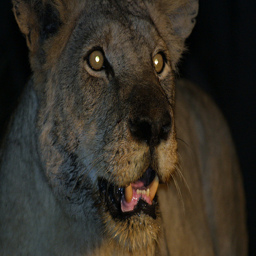} & \includegraphics[width=90pt]{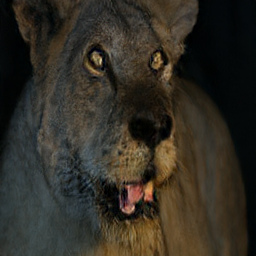} & \includegraphics[width=90pt]{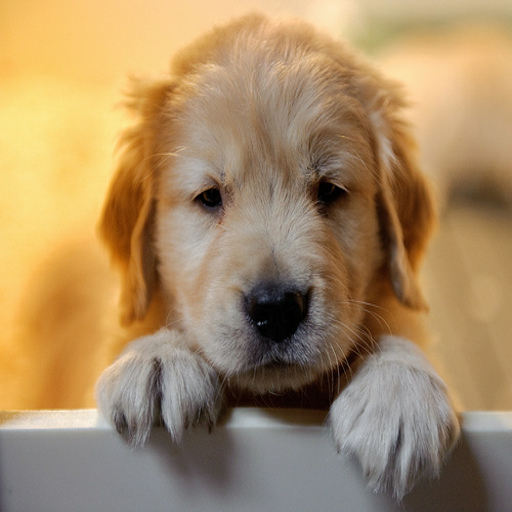} & \includegraphics[width=90pt]{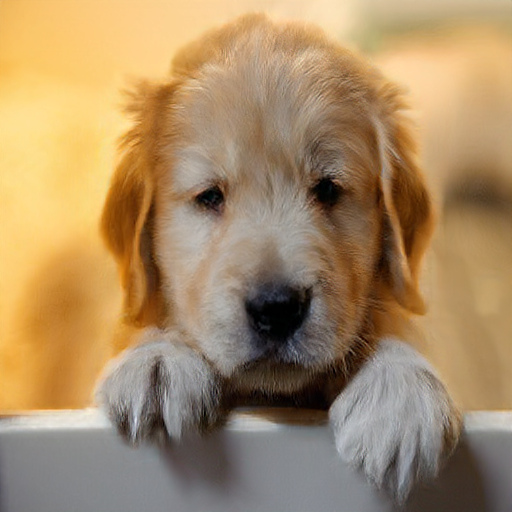} \\[3pt]
\includegraphics[width=90pt]{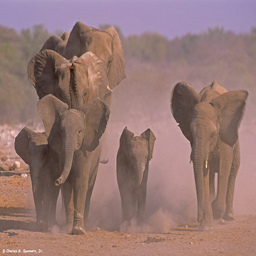} & \includegraphics[width=90pt]{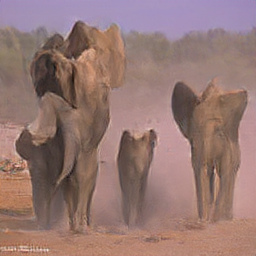} & \includegraphics[width=90pt]{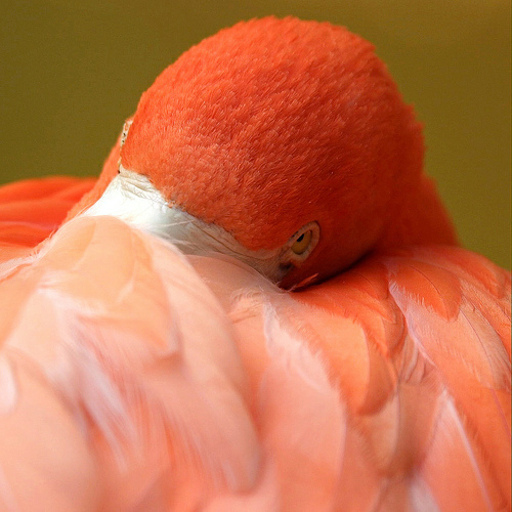} & \includegraphics[width=90pt]{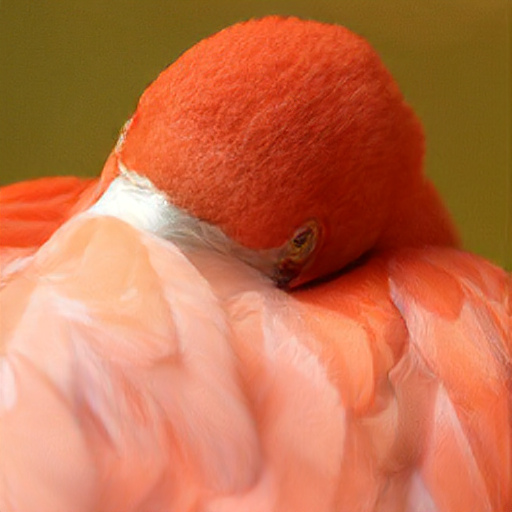} \\[3pt]
\includegraphics[width=90pt]{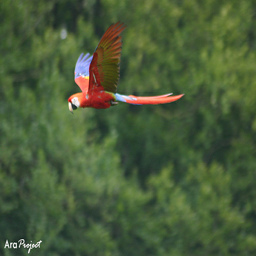} & \includegraphics[width=90pt]{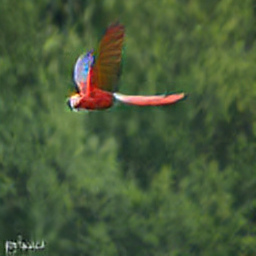} & \includegraphics[width=90pt]{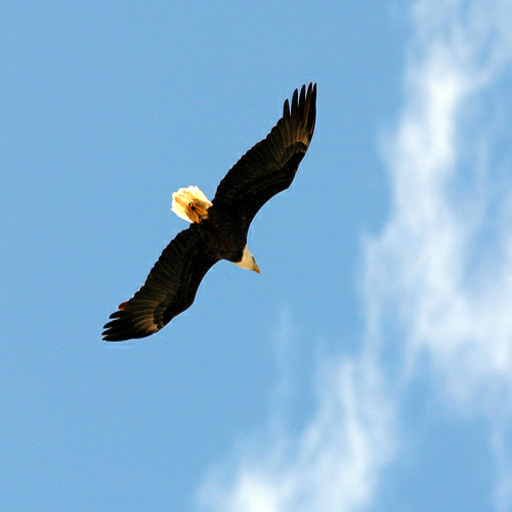} & \includegraphics[width=90pt]{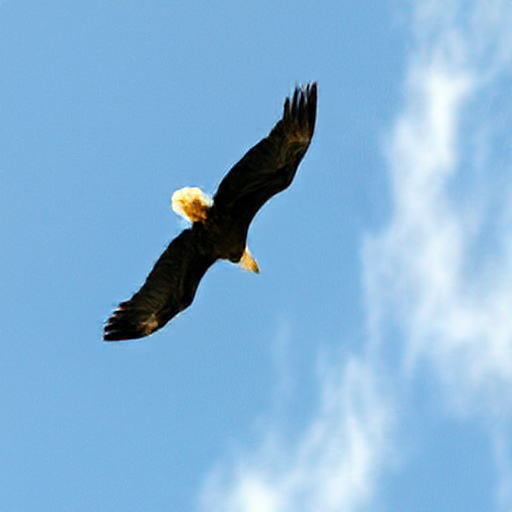} \\[3pt]
\includegraphics[width=90pt]{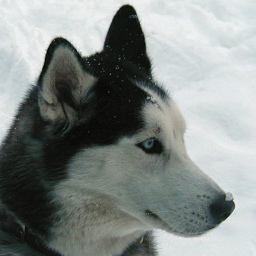} & \includegraphics[width=90pt]{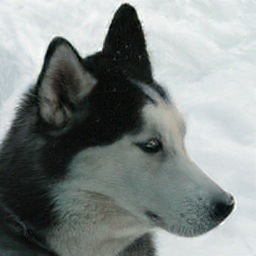} & \includegraphics[width=90pt]{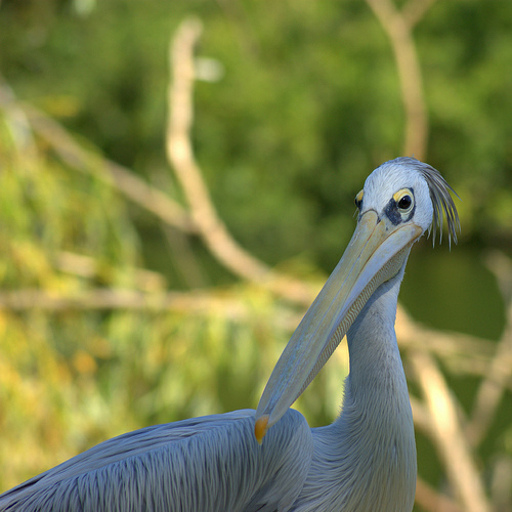} & \includegraphics[width=90pt]{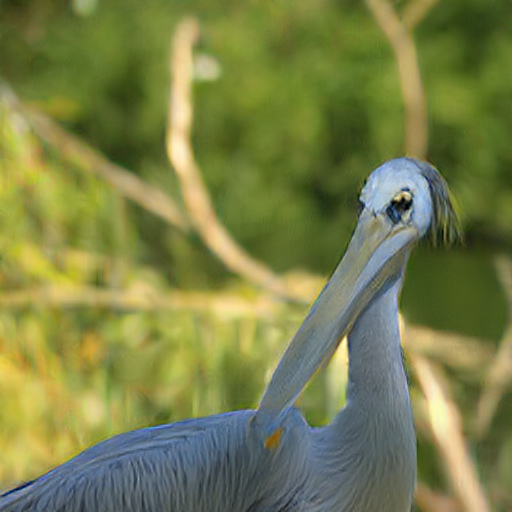} \\[3pt]
\end{tabular}
\caption{\textbf{Additional square-image reconstructions under square-root allocation.} A single tokenizer handles both resolutions as part of joint training across all four geometries. Each pair shows the input (left) and its reconstruction (right). The visual budget $K$ is shown above each column group.}
\label{fig:supp_reconstruction_sqrt_1}
\end{figure*}

\begin{figure*}[!htbp]
\centering\small
\textbf{Square-root allocation ($\rho_{\mathrm{sqrt}}$)}\par\vspace{5pt}
\setlength{\tabcolsep}{0pt}
\renewcommand{\arraystretch}{1}
\begin{tabular}{@{}c@{\hspace{2pt}}c@{\hspace{10pt}}c@{\hspace{2pt}}c@{}}
\multicolumn{4}{c}{$256\times512$, $K=362$} \\[2pt]
Input & Reconstruction & Input & Reconstruction \\[3pt]
\includegraphics[width=90pt]{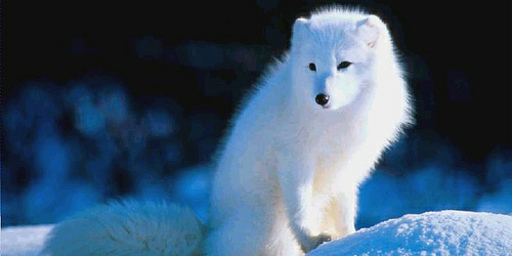} & \includegraphics[width=90pt]{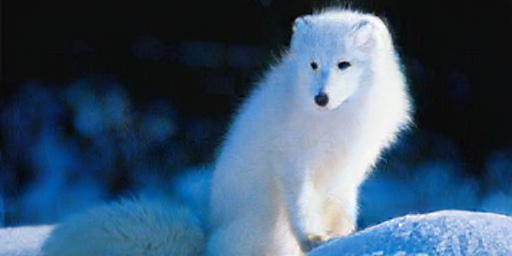} & \includegraphics[width=90pt]{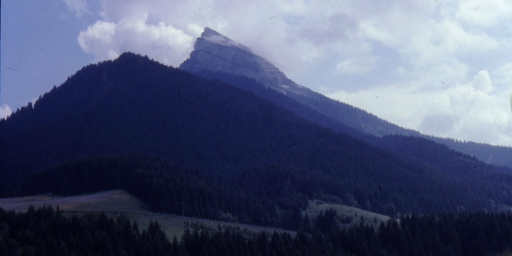} & \includegraphics[width=90pt]{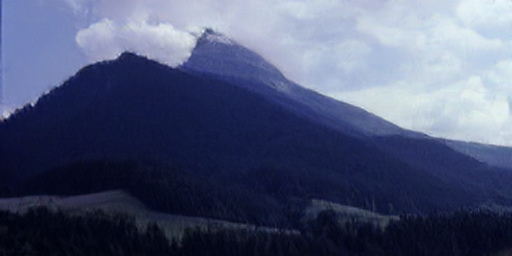} \\[3pt]
\includegraphics[width=90pt]{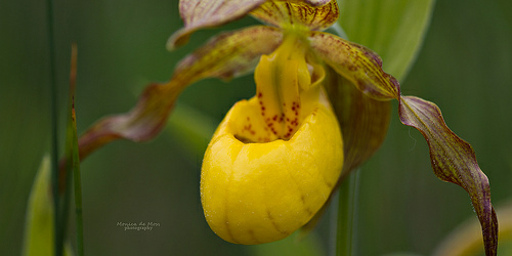} & \includegraphics[width=90pt]{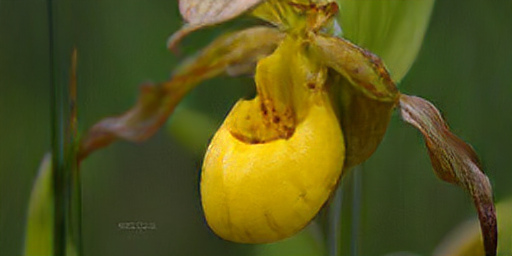} & \includegraphics[width=90pt]{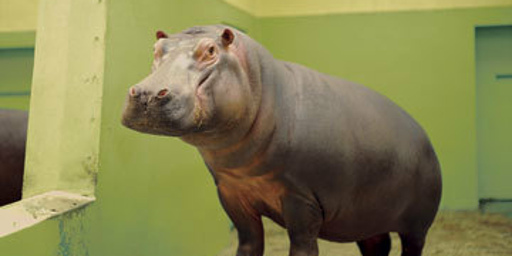} & \includegraphics[width=90pt]{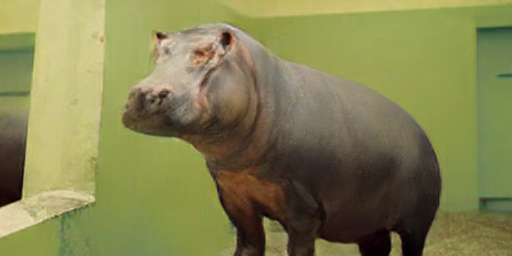} \\[3pt]
\noalign{\vskip 5pt}
\multicolumn{4}{c}{$512\times256$, $K=362$} \\[2pt]
Input & Reconstruction & Input & Reconstruction \\[3pt]
\includegraphics[width=90pt]{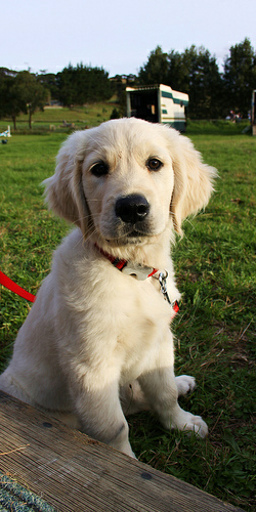} & \includegraphics[width=90pt]{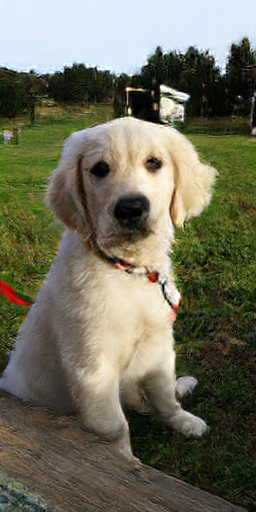} & \includegraphics[width=90pt]{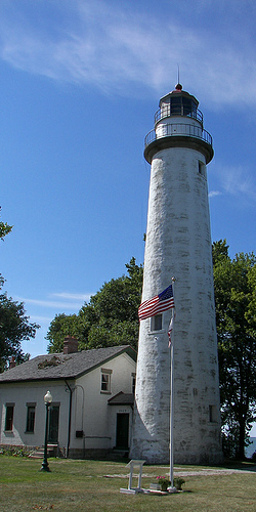} & \includegraphics[width=90pt]{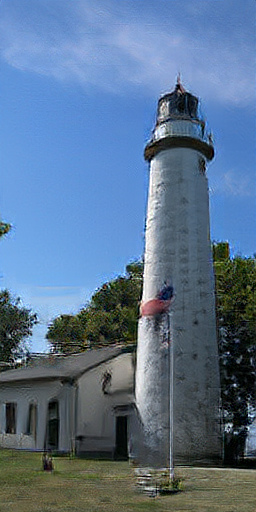} \\[3pt]
\includegraphics[width=90pt]{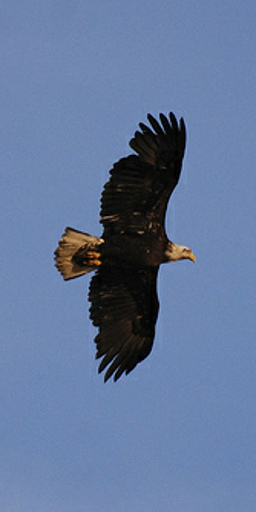} & \includegraphics[width=90pt]{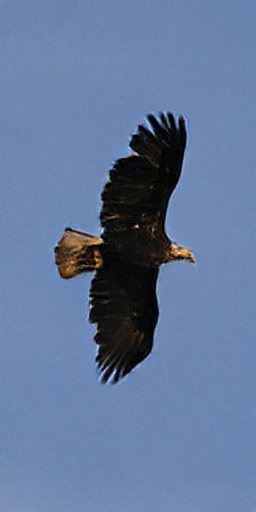} & \includegraphics[width=90pt]{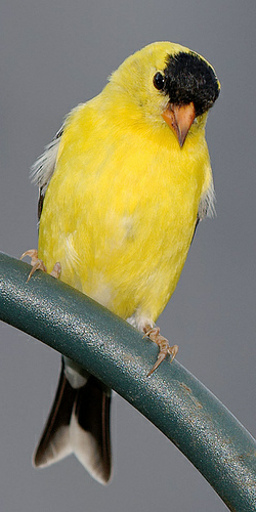} & \includegraphics[width=90pt]{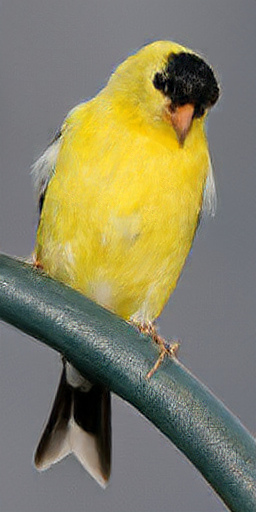} \\[3pt]
\end{tabular}
\caption{\textbf{Additional rectangular-image reconstructions under square-root allocation.} A single tokenizer handles both orientations as part of joint training across all four geometries. Each pair shows the input (left) and its reconstruction (right), with the original aspect ratio preserved. The visual budget $K$ is shown above each group.}
\label{fig:supp_reconstruction_sqrt_2}
\end{figure*}

\begin{figure*}[!htbp]
\centering\small
\textbf{Linear allocation ($\rho_{\mathrm{linear}}$)}\par\vspace{5pt}
\setlength{\tabcolsep}{0pt}
\renewcommand{\arraystretch}{1}
\begin{tabular}{@{}c@{\hspace{2pt}}c@{\hspace{10pt}}c@{\hspace{2pt}}c@{}}
\multicolumn{2}{c}{$256\times256$, $K=256$} & \multicolumn{2}{c}{$512\times512$, $K=1024$} \\[2pt]
Input & Reconstruction & Input & Reconstruction \\[3pt]
\includegraphics[width=90pt]{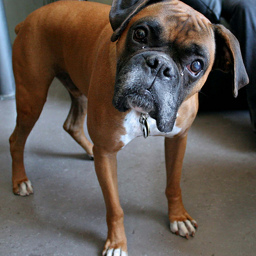} & \includegraphics[width=90pt]{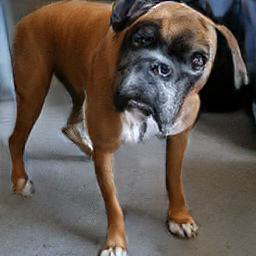} & \includegraphics[width=90pt]{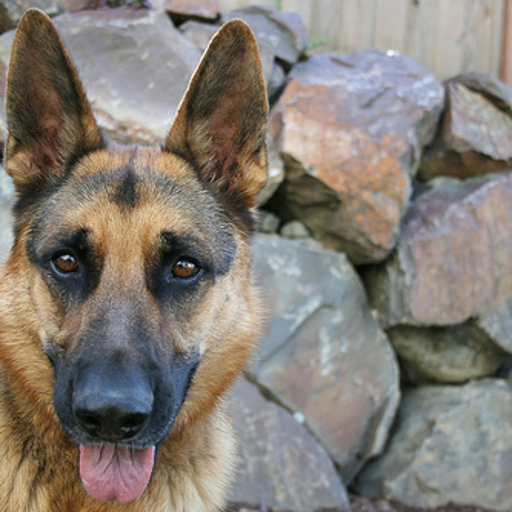} & \includegraphics[width=90pt]{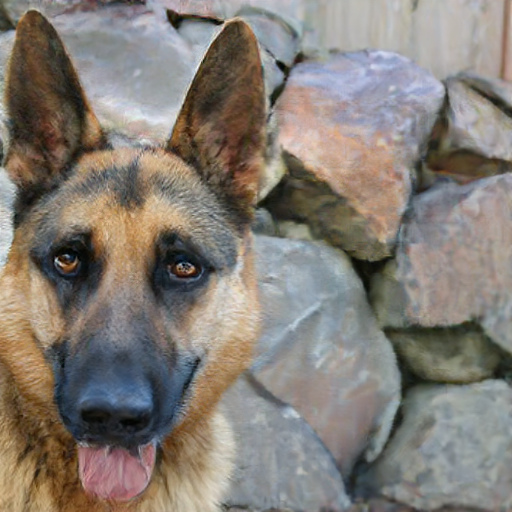} \\[3pt]
\includegraphics[width=90pt]{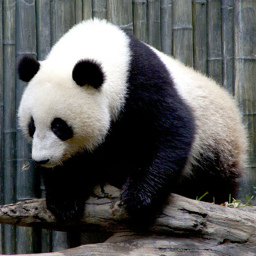} & \includegraphics[width=90pt]{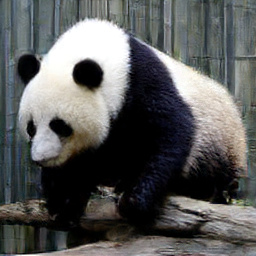} & \includegraphics[width=90pt]{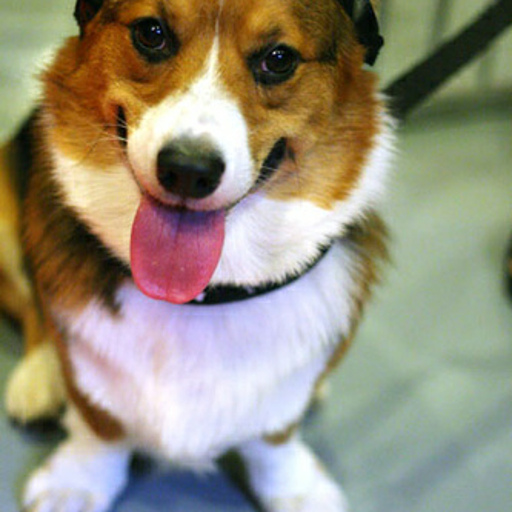} & \includegraphics[width=90pt]{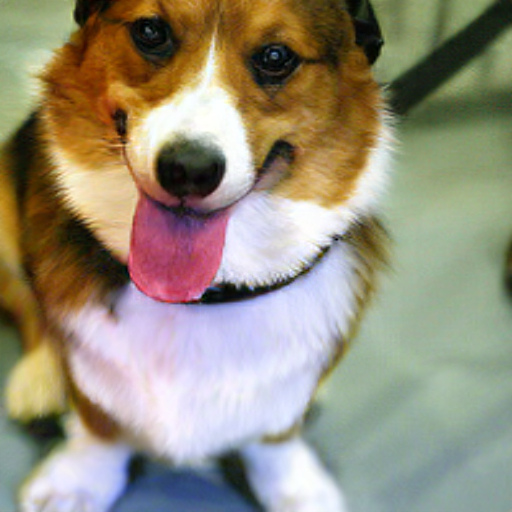} \\[3pt]
\includegraphics[width=90pt]{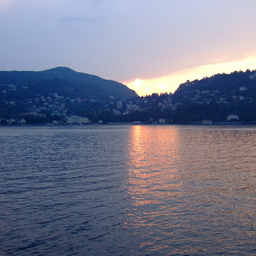} & \includegraphics[width=90pt]{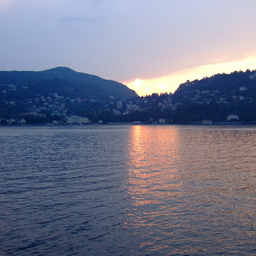} & \includegraphics[width=90pt]{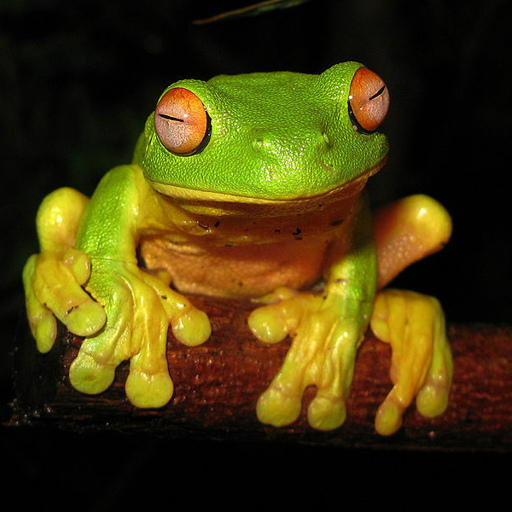} & \includegraphics[width=90pt]{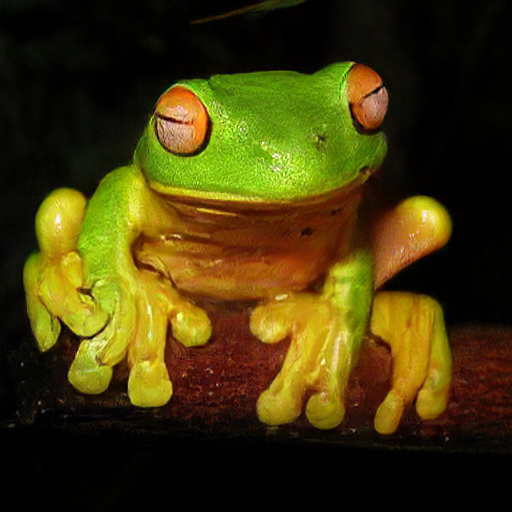} \\[3pt]
\includegraphics[width=90pt]{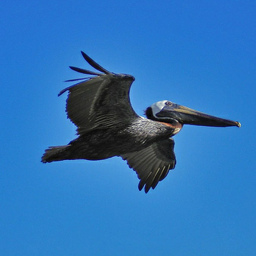} & \includegraphics[width=90pt]{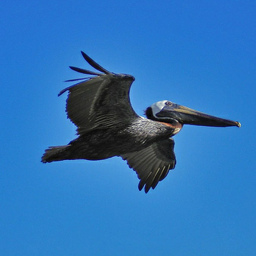} & \includegraphics[width=90pt]{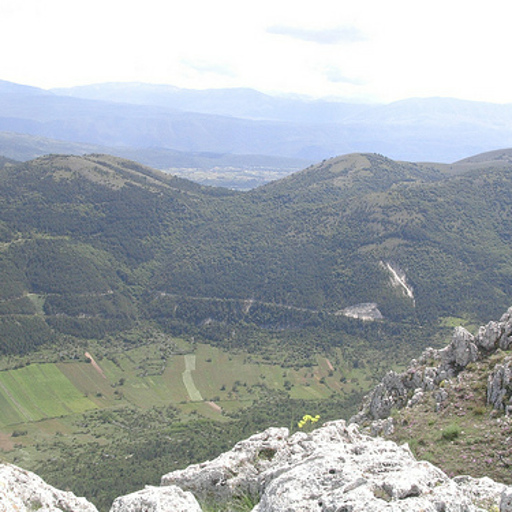} & \includegraphics[width=90pt]{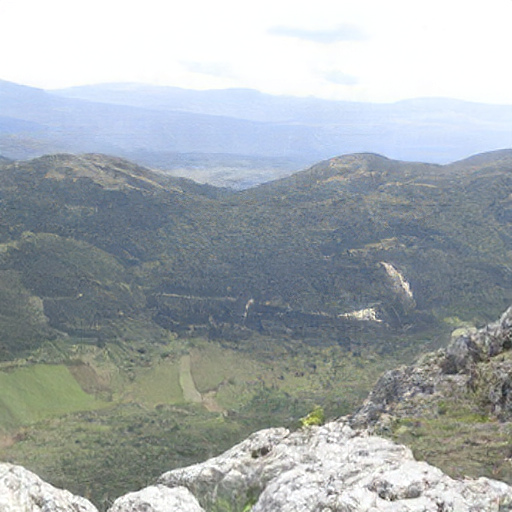} \\[3pt]
\end{tabular}
\caption{\textbf{Additional square-image reconstructions under linear allocation.} A single tokenizer handles both resolutions as part of joint training across all four geometries. Each pair shows the input (left) and its reconstruction (right). The visual budget $K$ is shown above each column group.}
\label{fig:supp_reconstruction_linear_1}
\end{figure*}

\begin{figure*}[!htbp]
\centering\small
\textbf{Linear allocation ($\rho_{\mathrm{linear}}$)}\par\vspace{5pt}
\setlength{\tabcolsep}{0pt}
\renewcommand{\arraystretch}{1}
\begin{tabular}{@{}c@{\hspace{2pt}}c@{\hspace{10pt}}c@{\hspace{2pt}}c@{}}
\multicolumn{4}{c}{$256\times512$, $K=512$} \\[2pt]
Input & Reconstruction & Input & Reconstruction \\[3pt]
\includegraphics[width=90pt]{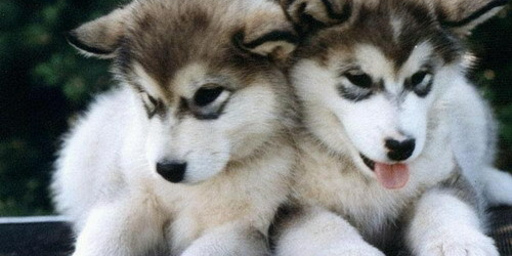} & \includegraphics[width=90pt]{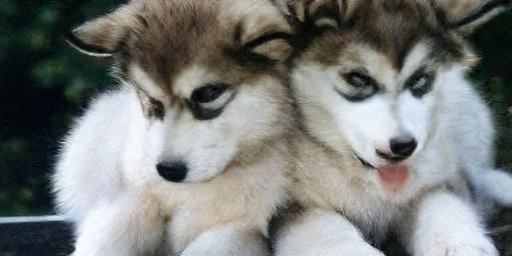} & \includegraphics[width=90pt]{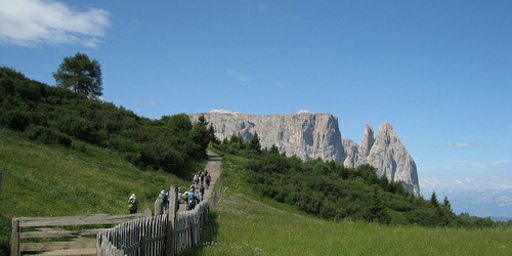} & \includegraphics[width=90pt]{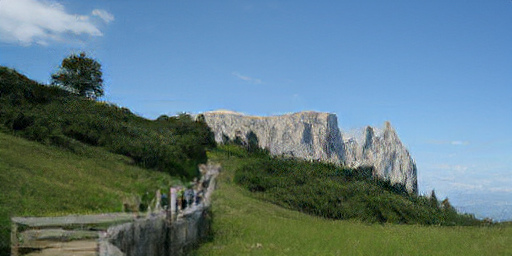} \\[3pt]
\includegraphics[width=90pt]{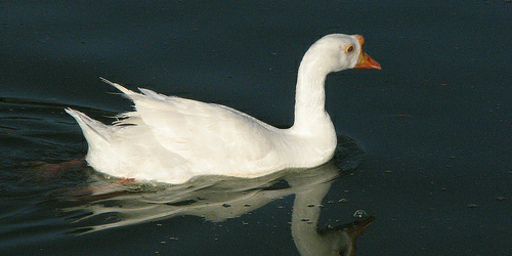} & \includegraphics[width=90pt]{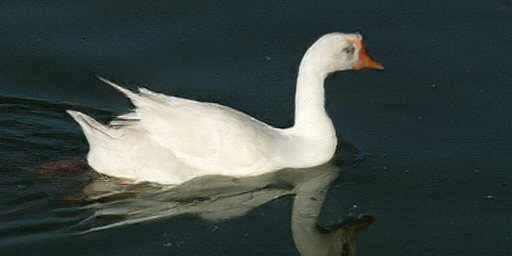} & \includegraphics[width=90pt]{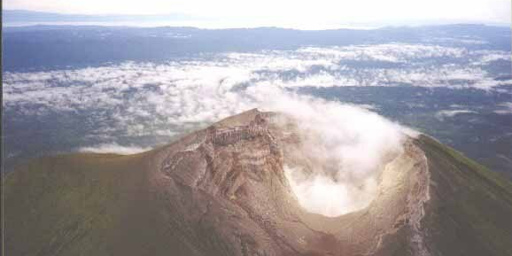} & \includegraphics[width=90pt]{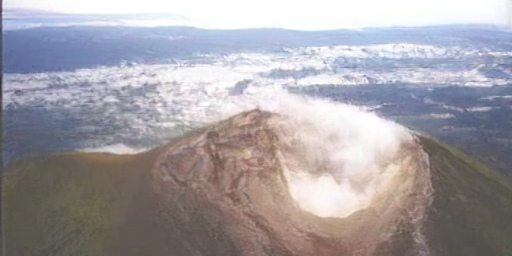} \\[3pt]
\noalign{\vskip 5pt}
\multicolumn{4}{c}{$512\times256$, $K=512$} \\[2pt]
Input & Reconstruction & Input & Reconstruction \\[3pt]
\includegraphics[width=90pt]{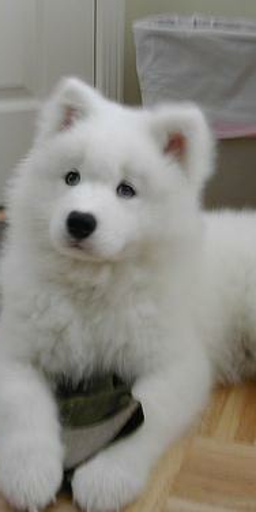} & \includegraphics[width=90pt]{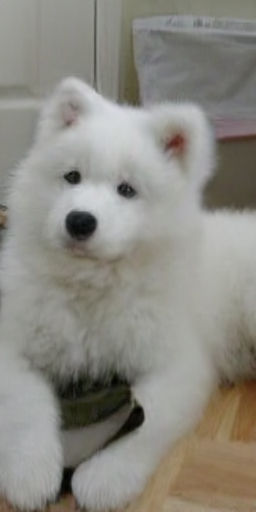} & \includegraphics[width=90pt]{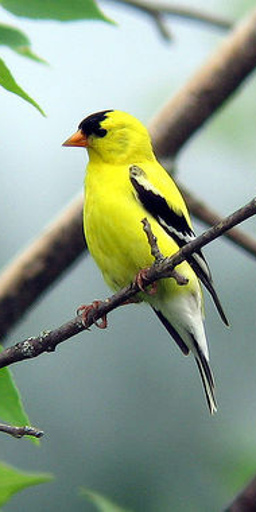} & \includegraphics[width=90pt]{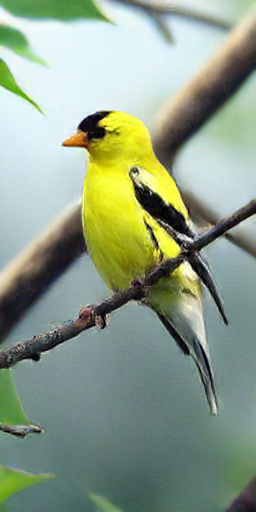} \\[3pt]
\includegraphics[width=90pt]{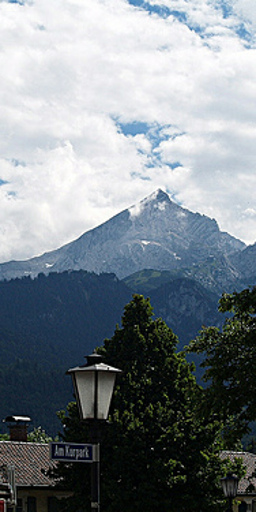} & \includegraphics[width=90pt]{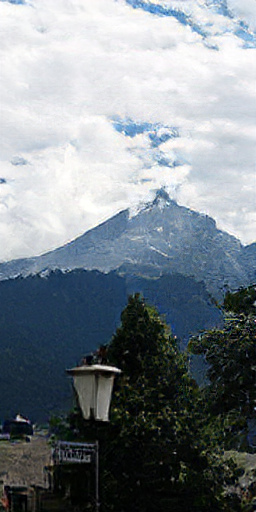} & \includegraphics[width=90pt]{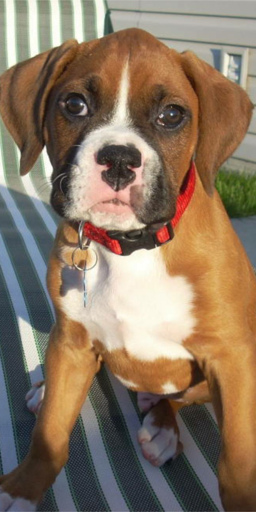} & \includegraphics[width=90pt]{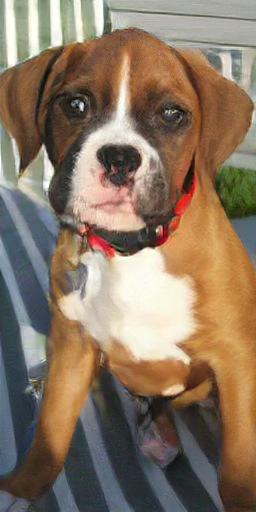} \\[3pt]
\end{tabular}
\caption{\textbf{Additional rectangular-image reconstructions under linear allocation.} A single tokenizer handles both orientations as part of joint training across all four geometries. Each pair shows the input (left) and its reconstruction (right), with the original aspect ratio preserved. The visual budget $K$ is shown above each group.}
\label{fig:supp_reconstruction_linear_2}
\end{figure*}

\subsection{Class-Conditional Generation}
\label{sec:supp_generation_samples}

We compare additional $512\times512$ samples from DiT-XL trained on SDVAE, \methodname{}-Caption, and \methodname{} under linear and square-root allocation. Each column shows generation samples for the given ImageNet class. \methodname{}-Caption uses dense image captions during tokenizer training.

\newlength{\suppGenImageSize}

\begin{figure*}[!htbp]
\centering
\small
\setlength{\tabcolsep}{0pt}
\renewcommand{\arraystretch}{1}
\setlength{\suppGenImageSize}{\dimexpr(\linewidth-88pt)/7\relax}
\begin{tabular}{@{}>{\raggedright\arraybackslash}m{70pt}@{\hspace{6pt}}*{6}{>{\centering\arraybackslash}m{\suppGenImageSize}@{\hspace{2pt}}}>{\centering\arraybackslash}m{\suppGenImageSize}@{}}
\textbf{Tokenizer} & Lorikeet & Cabbage & Mushroom & Leopard & \shortstack[c]{Great white\\shark} & \shortstack[c]{White\\butterfly} & Promontory \\[4pt]
\shortstack[l]{\textbf{SDVAE}\\$K=1024$} & \includegraphics[width=\suppGenImageSize]{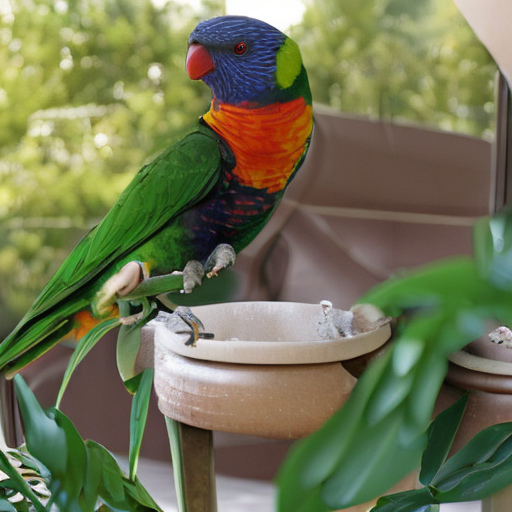} & \includegraphics[width=\suppGenImageSize]{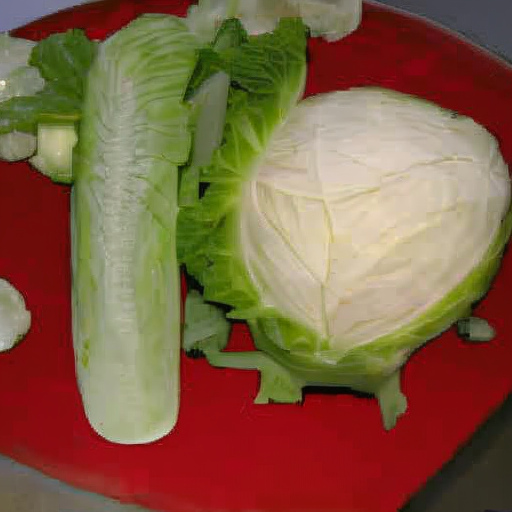} & \includegraphics[width=\suppGenImageSize]{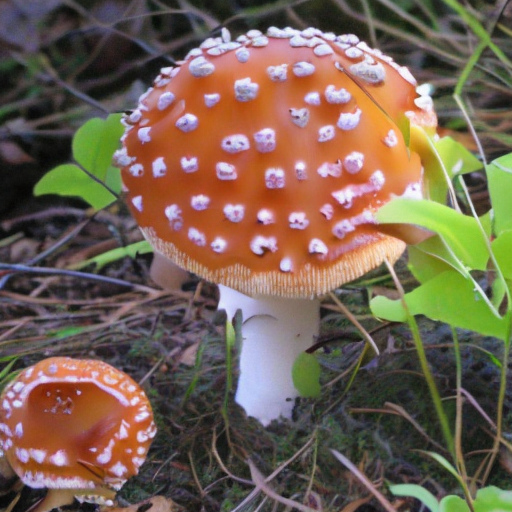} & \includegraphics[width=\suppGenImageSize]{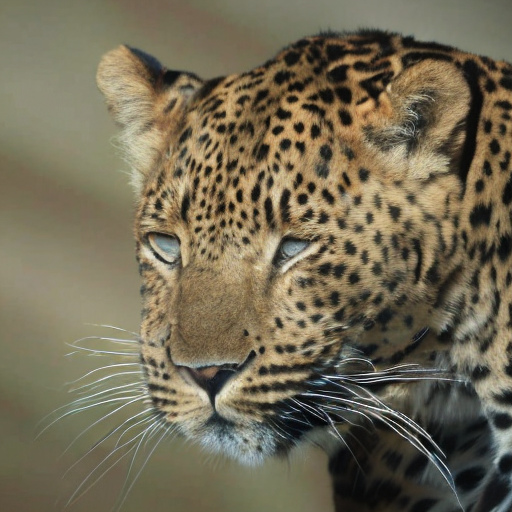} & \includegraphics[width=\suppGenImageSize]{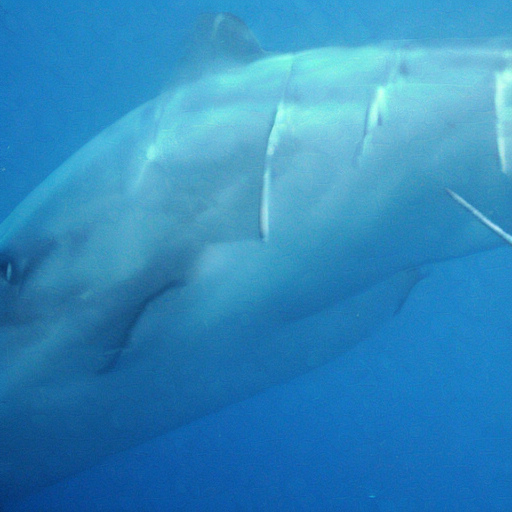} & \includegraphics[width=\suppGenImageSize]{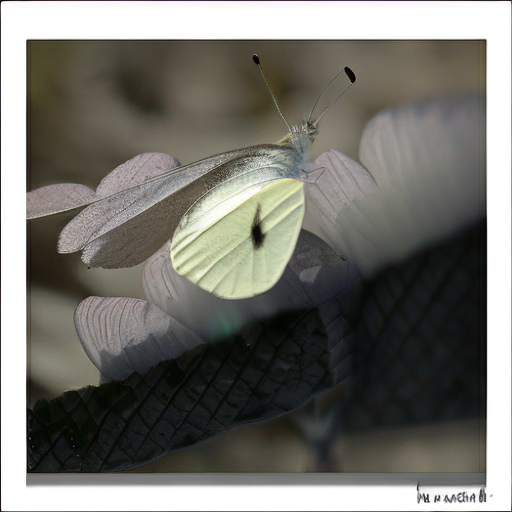} & \includegraphics[width=\suppGenImageSize]{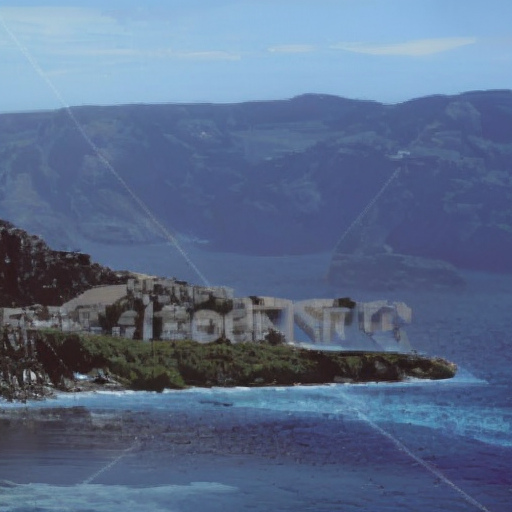} \\[3pt]
\shortstack[l]{{\footnotesize\textbf{\methodname{}-Caption}}\\$\rho_{\mathrm{linear}}$\\$K=1024$} & \includegraphics[width=\suppGenImageSize]{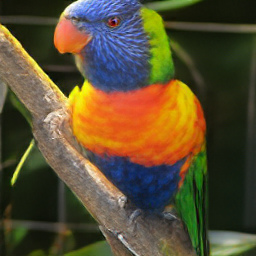} & \includegraphics[width=\suppGenImageSize]{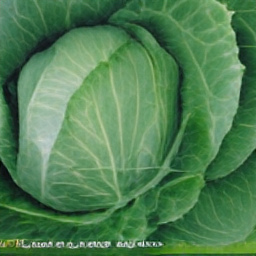} & \includegraphics[width=\suppGenImageSize]{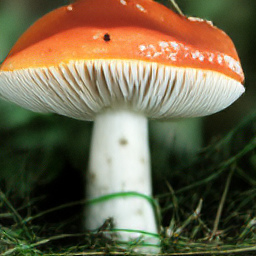} & \includegraphics[width=\suppGenImageSize]{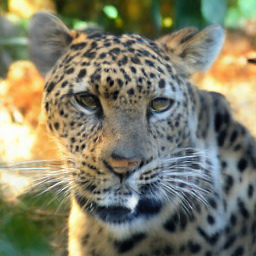} & \includegraphics[width=\suppGenImageSize]{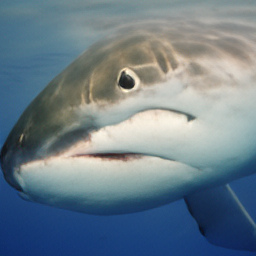} & \includegraphics[width=\suppGenImageSize]{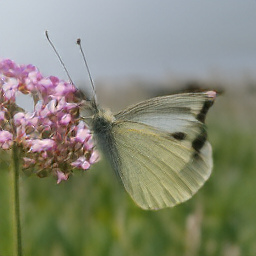} & \includegraphics[width=\suppGenImageSize]{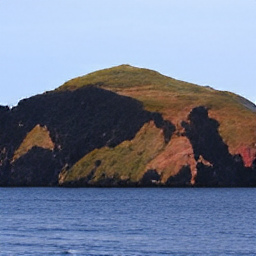} \\[3pt]
\shortstack[l]{\textbf{\methodname{}}\\$\rho_{\mathrm{linear}}$\\$K=1024$} & \includegraphics[width=\suppGenImageSize]{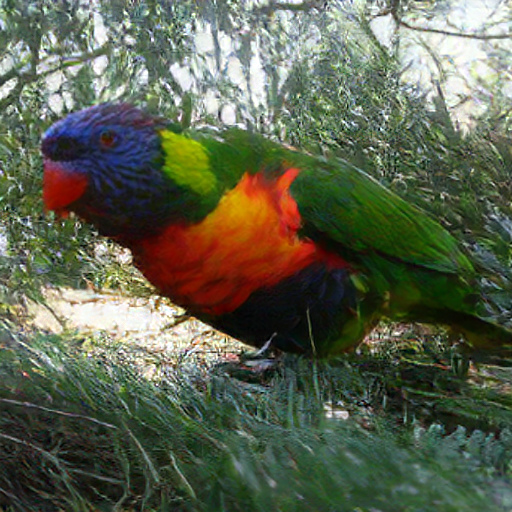} & \includegraphics[width=\suppGenImageSize]{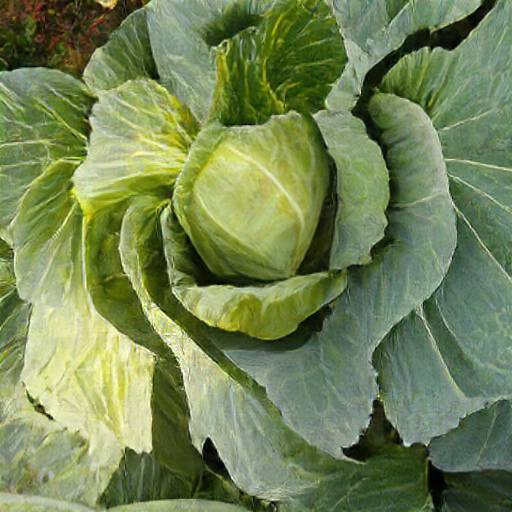} & \includegraphics[width=\suppGenImageSize]{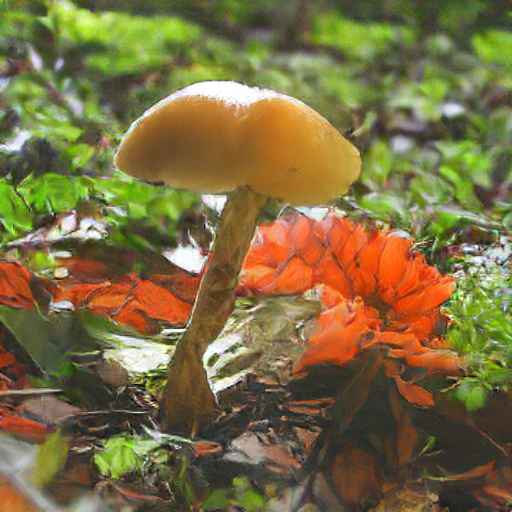} & \includegraphics[width=\suppGenImageSize]{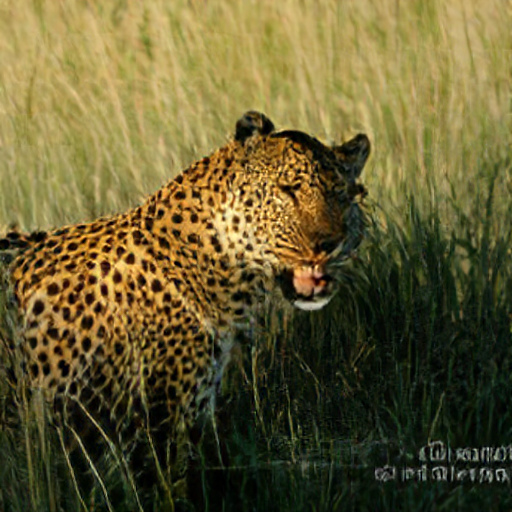} & \includegraphics[width=\suppGenImageSize]{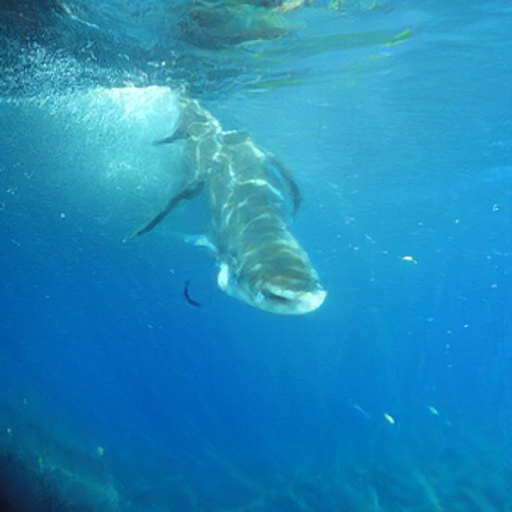} & \includegraphics[width=\suppGenImageSize]{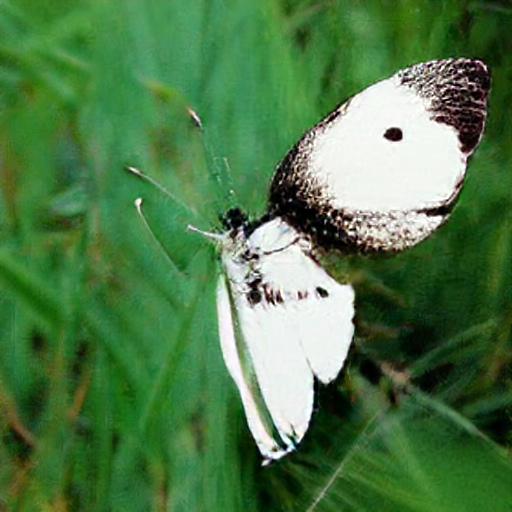} & \includegraphics[width=\suppGenImageSize]{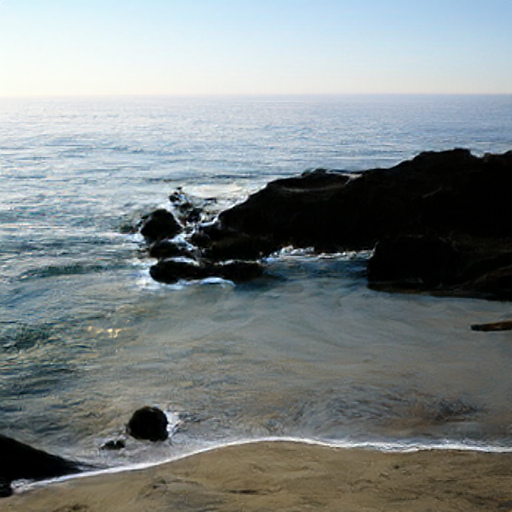} \\[3pt]
\shortstack[l]{\textbf{\methodname{}}\\$\rho_{\mathrm{sqrt}}$\\$K=512$} & \includegraphics[width=\suppGenImageSize]{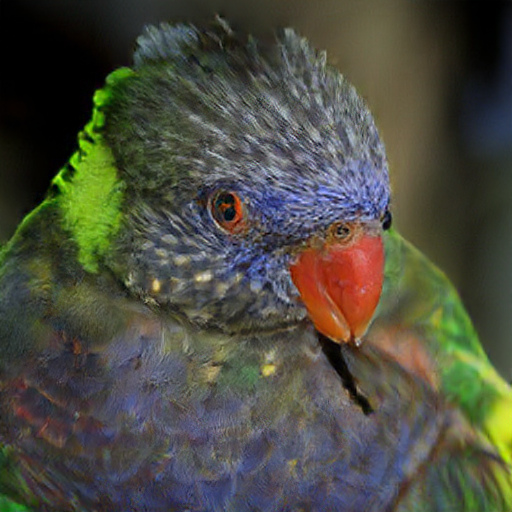} & \includegraphics[width=\suppGenImageSize]{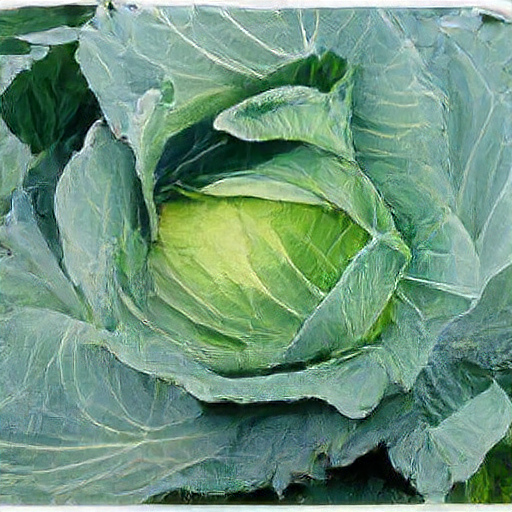} & \includegraphics[width=\suppGenImageSize]{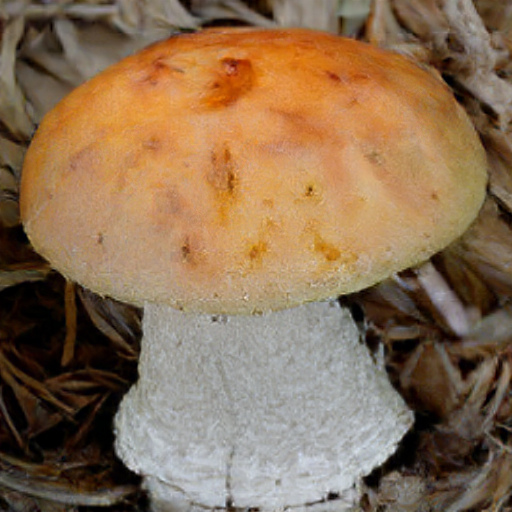} & \includegraphics[width=\suppGenImageSize]{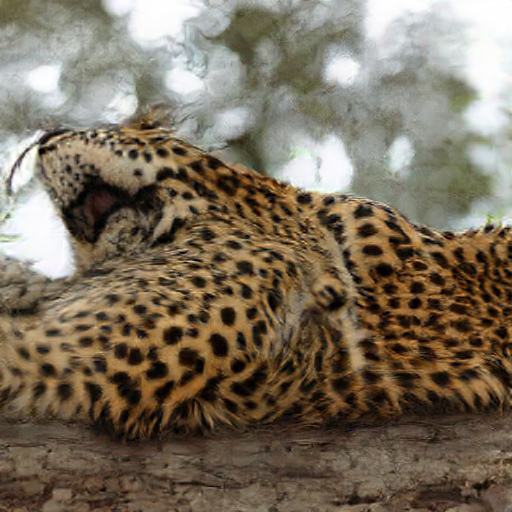} & \includegraphics[width=\suppGenImageSize]{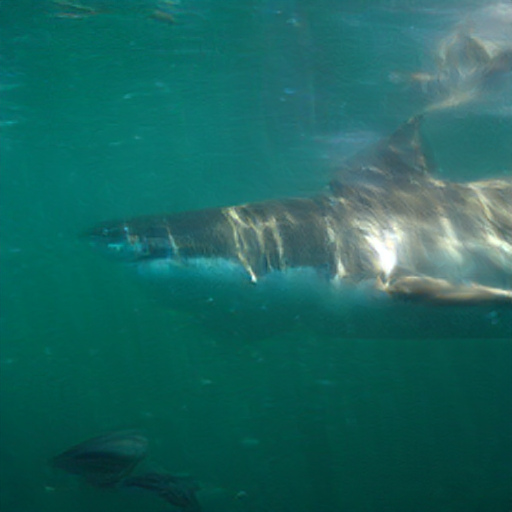} & \includegraphics[width=\suppGenImageSize]{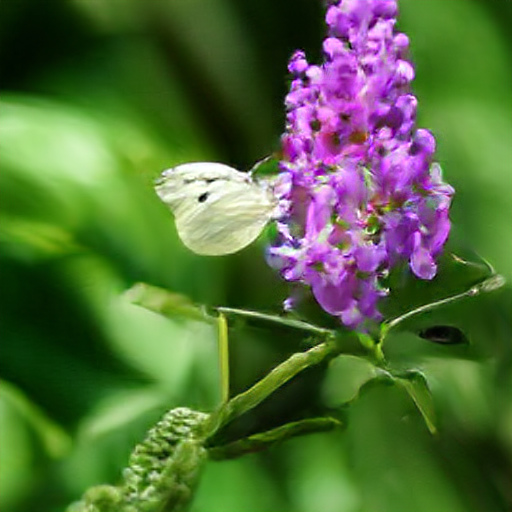} & \includegraphics[width=\suppGenImageSize]{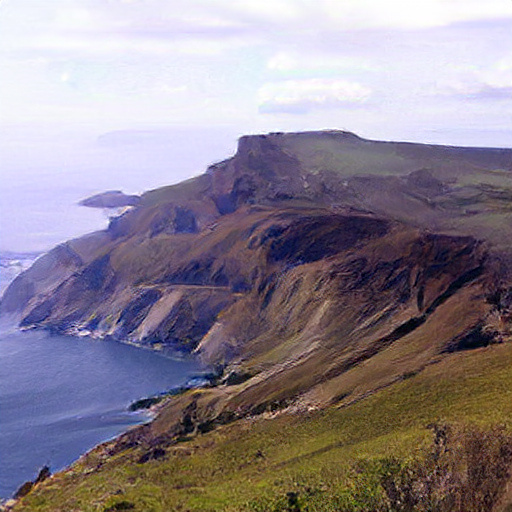} \\[3pt]
\end{tabular}
\caption{\textbf{Additional class-conditional generation samples at $512\times512$.} Each column compares one sample from each tokenizer for the same ImageNet class using DiT-XL. \methodname{}-Caption is our dense-caption tokenizer variant.}
\label{fig:supp_generation_1}
\end{figure*}

\begin{figure*}[!htbp]
\centering
\small
\setlength{\tabcolsep}{0pt}
\renewcommand{\arraystretch}{1}
\setlength{\suppGenImageSize}{\dimexpr(\linewidth-88pt)/7\relax}
\begin{tabular}{@{}>{\raggedright\arraybackslash}m{70pt}@{\hspace{6pt}}*{6}{>{\centering\arraybackslash}m{\suppGenImageSize}@{\hspace{2pt}}}>{\centering\arraybackslash}m{\suppGenImageSize}@{}}
\textbf{Tokenizer} & Coyote & \shortstack[c]{Great Dane} & Samoyed & Geyser & \shortstack[c]{Spotted\\salamander} & Mountain & Magpie \\[4pt]
\shortstack[l]{\textbf{SDVAE}\\$K=1024$} & \includegraphics[width=\suppGenImageSize]{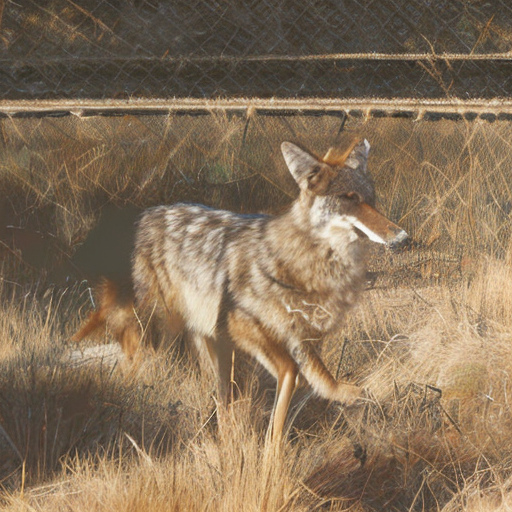} & \includegraphics[width=\suppGenImageSize]{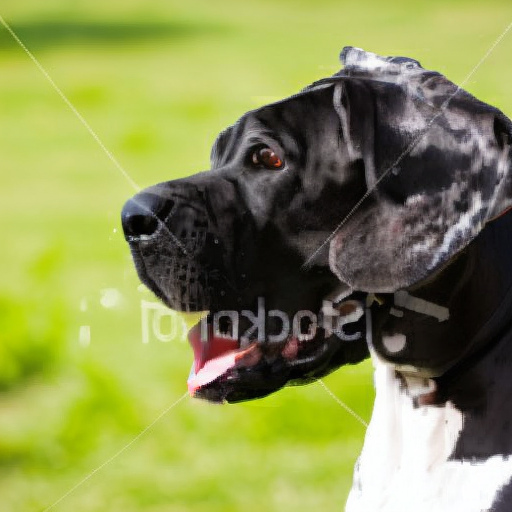} & \includegraphics[width=\suppGenImageSize]{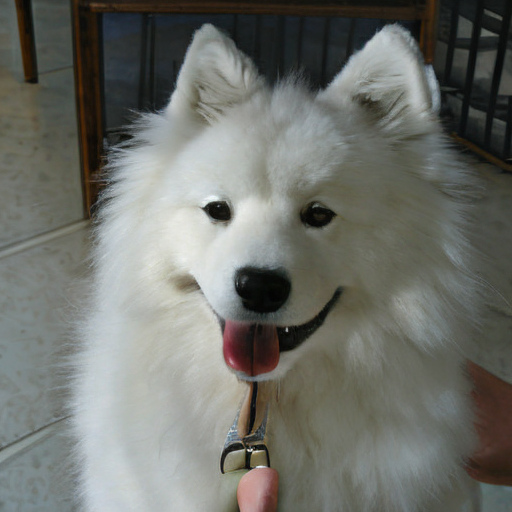} & \includegraphics[width=\suppGenImageSize]{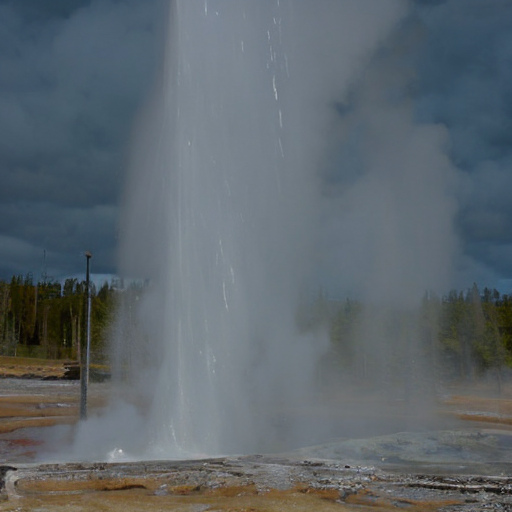} & \includegraphics[width=\suppGenImageSize]{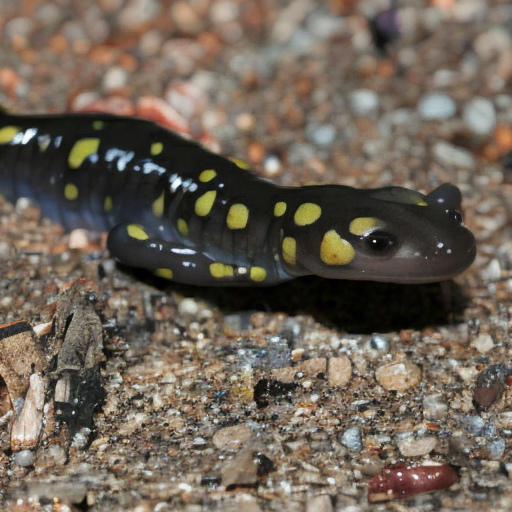} & \includegraphics[width=\suppGenImageSize]{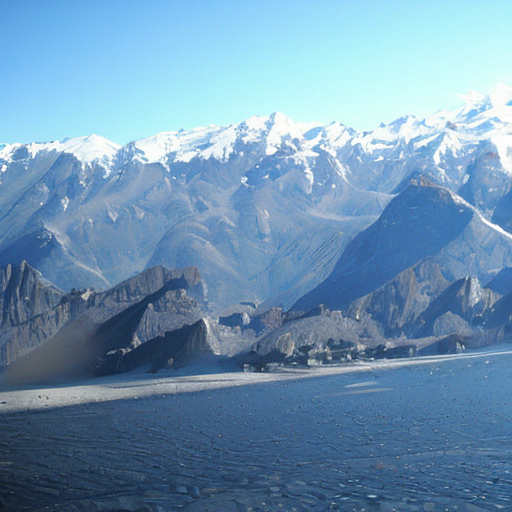} & \includegraphics[width=\suppGenImageSize]{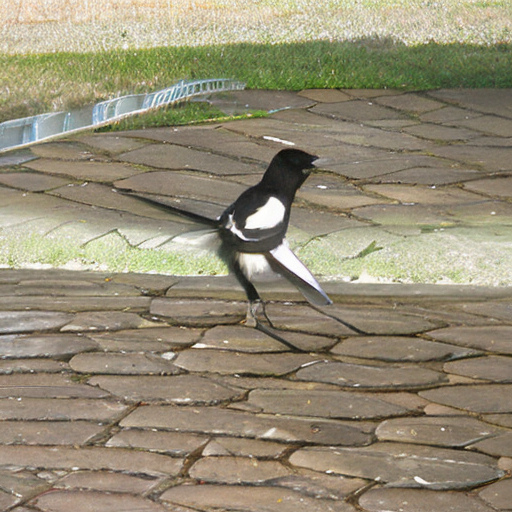} \\[3pt]
\shortstack[l]{{\footnotesize\textbf{\methodname{}-Caption}}\\$\rho_{\mathrm{linear}}$\\$K=1024$} & \includegraphics[width=\suppGenImageSize]{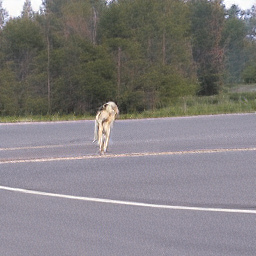} & \includegraphics[width=\suppGenImageSize]{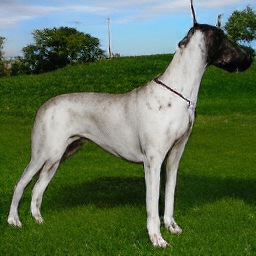} & \includegraphics[width=\suppGenImageSize]{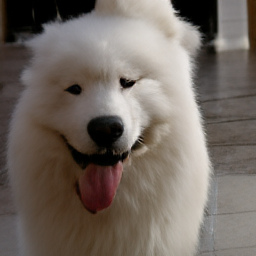} & \includegraphics[width=\suppGenImageSize]{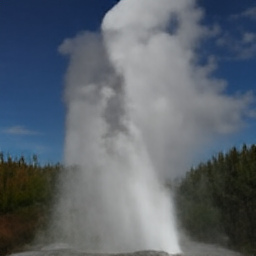} & \includegraphics[width=\suppGenImageSize]{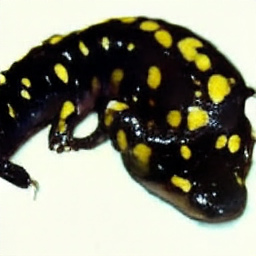} & \includegraphics[width=\suppGenImageSize]{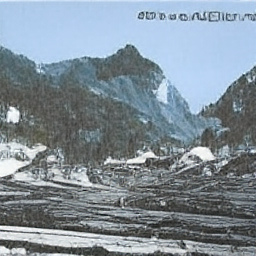} & \includegraphics[width=\suppGenImageSize]{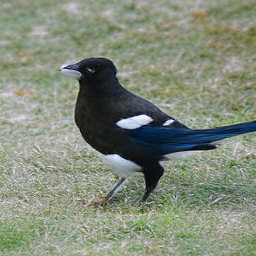} \\[3pt]
\shortstack[l]{\textbf{\methodname{}}\\$\rho_{\mathrm{linear}}$\\$K=1024$} & \includegraphics[width=\suppGenImageSize]{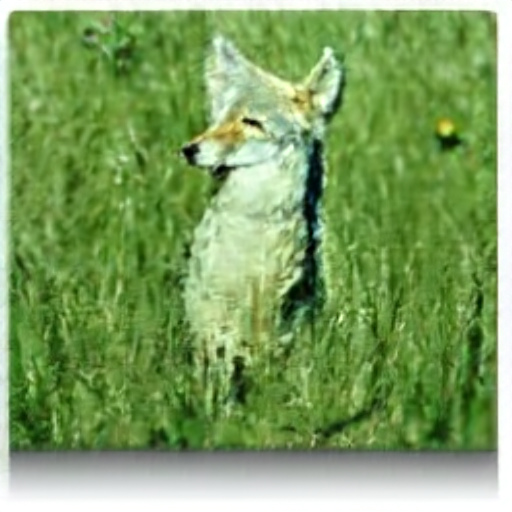} & \includegraphics[width=\suppGenImageSize]{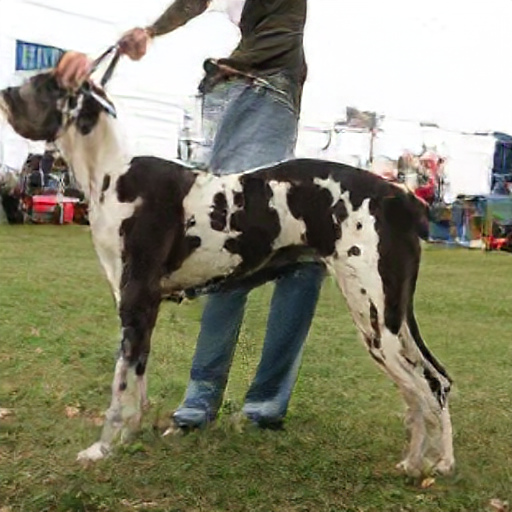} & \includegraphics[width=\suppGenImageSize]{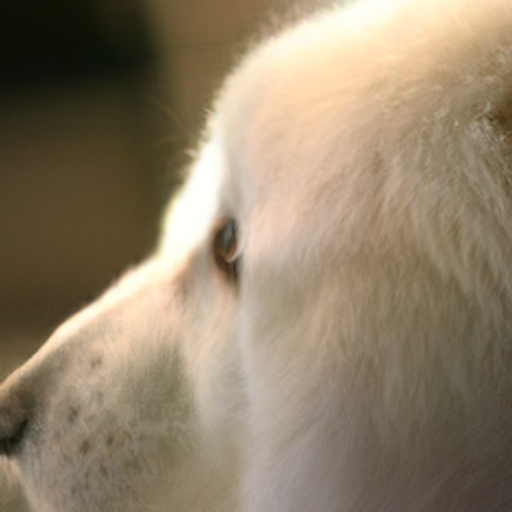} & \includegraphics[width=\suppGenImageSize]{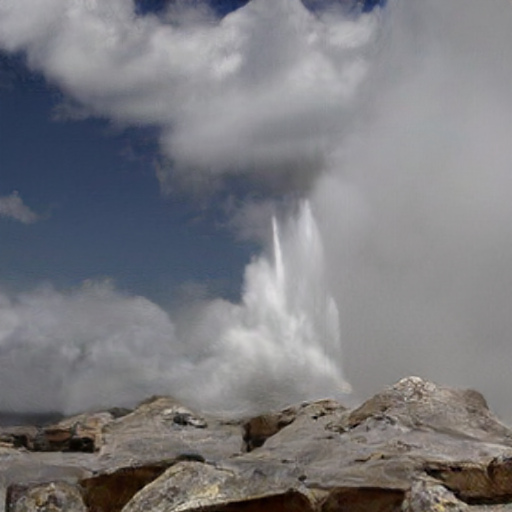} & \includegraphics[width=\suppGenImageSize]{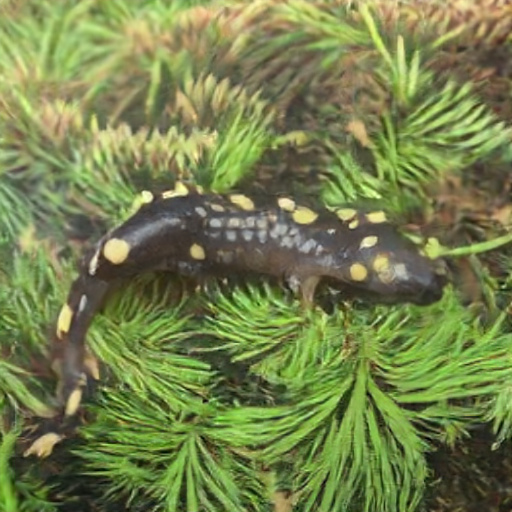} & \includegraphics[width=\suppGenImageSize]{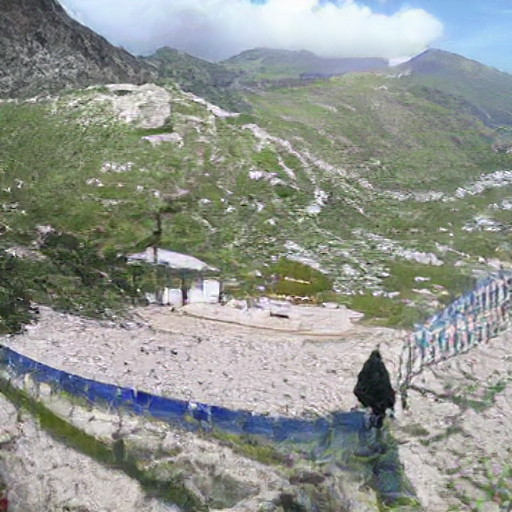} & \includegraphics[width=\suppGenImageSize]{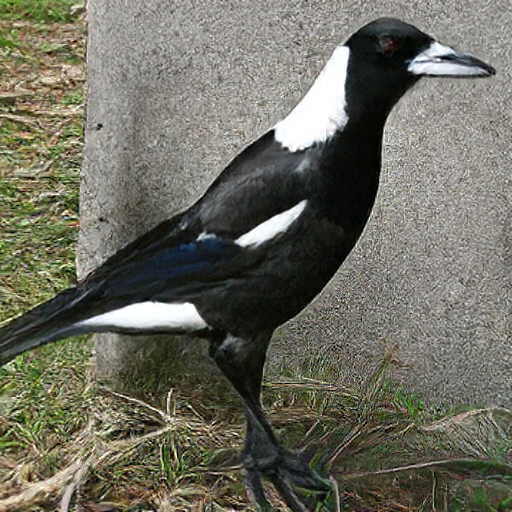} \\[3pt]
\shortstack[l]{\textbf{\methodname{}}\\$\rho_{\mathrm{sqrt}}$\\$K=512$} & \includegraphics[width=\suppGenImageSize]{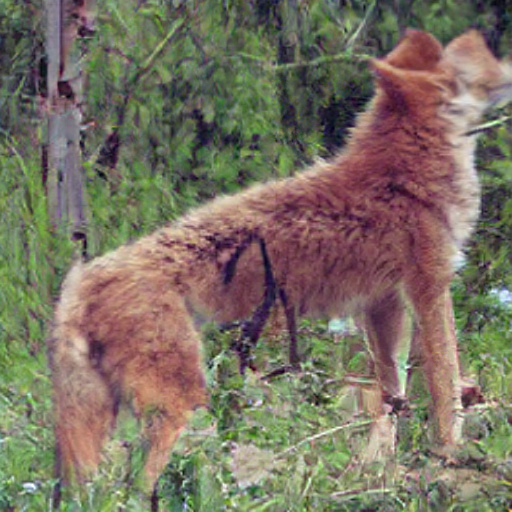} & \includegraphics[width=\suppGenImageSize]{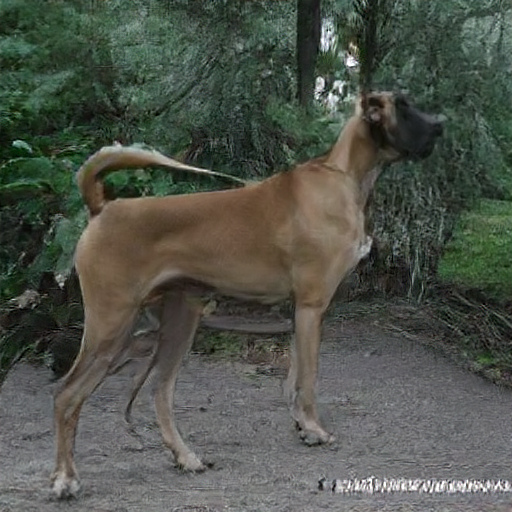} & \includegraphics[width=\suppGenImageSize]{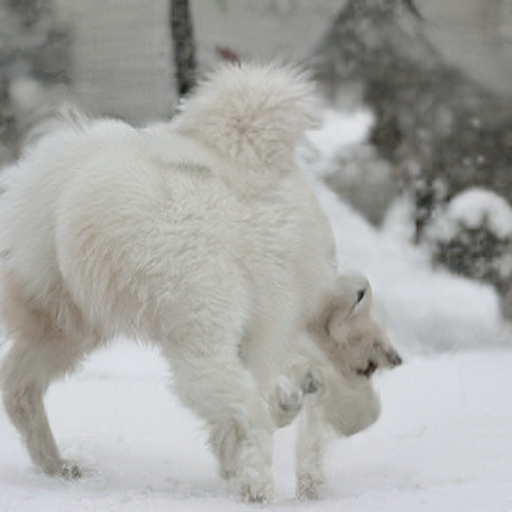} & \includegraphics[width=\suppGenImageSize]{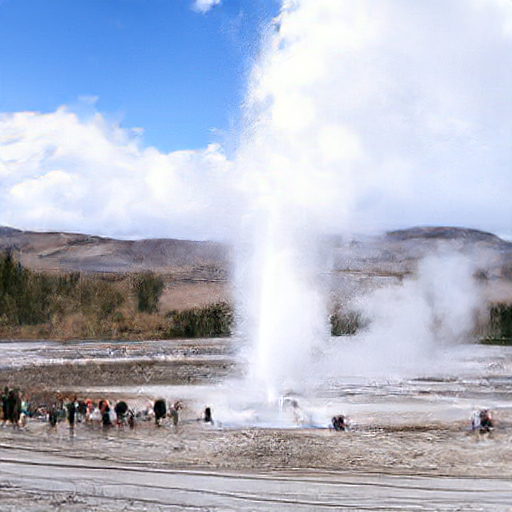} & \includegraphics[width=\suppGenImageSize]{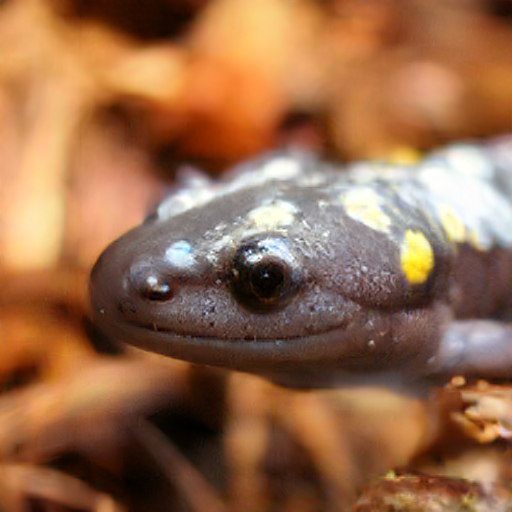} & \includegraphics[width=\suppGenImageSize]{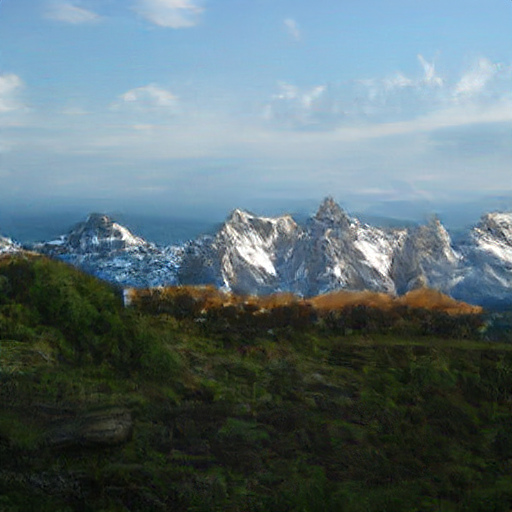} & \includegraphics[width=\suppGenImageSize]{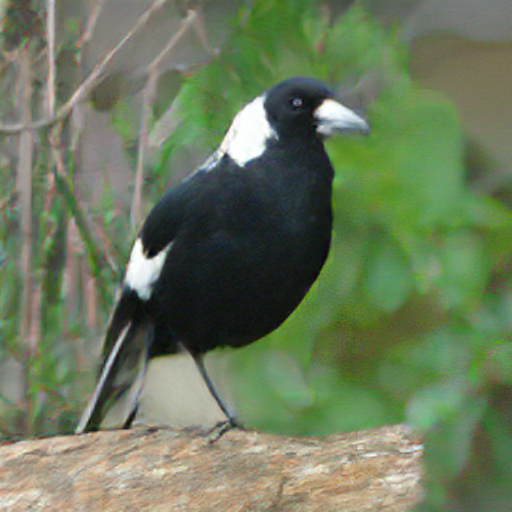} \\[3pt]
\end{tabular}
\caption{\textbf{Additional class-conditional generation samples at $512\times512$.} Each column compares one sample from each tokenizer for the same ImageNet class using DiT-XL.  \methodname{}-Caption is our dense-caption tokenizer variant.}
\label{fig:supp_generation_2}
\end{figure*}

\begin{figure*}[!htbp]
\centering
\small
\setlength{\tabcolsep}{0pt}
\renewcommand{\arraystretch}{1}
\setlength{\suppGenImageSize}{\dimexpr(\linewidth-88pt)/7\relax}
\begin{tabular}{@{}>{\raggedright\arraybackslash}m{70pt}@{\hspace{6pt}}*{6}{>{\centering\arraybackslash}m{\suppGenImageSize}@{\hspace{2pt}}}>{\centering\arraybackslash}m{\suppGenImageSize}@{}}
\textbf{Tokenizer} & Leopard & \shortstack[c]{White\\butterfly} & Coyote & \shortstack[c]{Great Dane} & \shortstack[c]{Spotted\\salamander} & Mountain & Magpie \\[4pt]
\shortstack[l]{\textbf{SDVAE}\\$K=1024$} & \includegraphics[width=\suppGenImageSize]{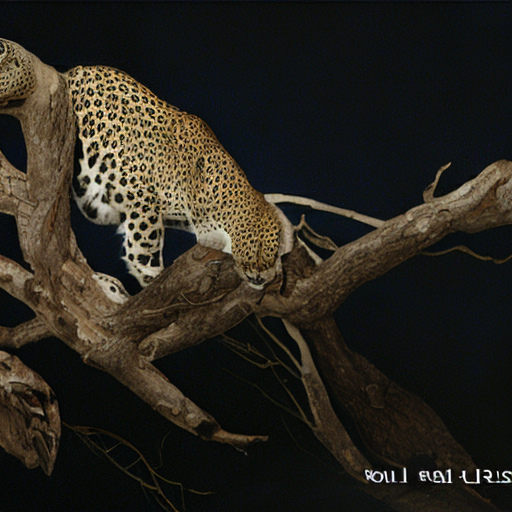} & \includegraphics[width=\suppGenImageSize]{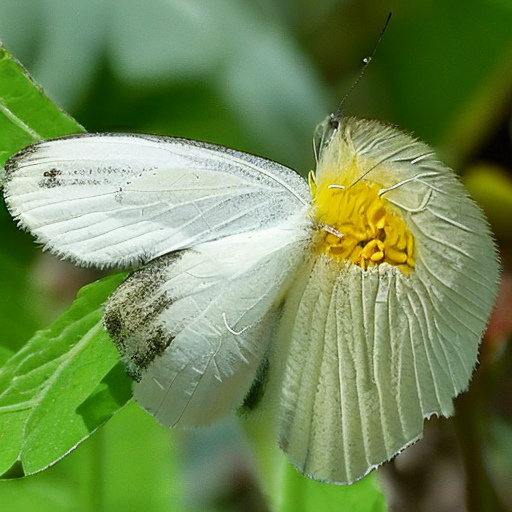} & \includegraphics[width=\suppGenImageSize]{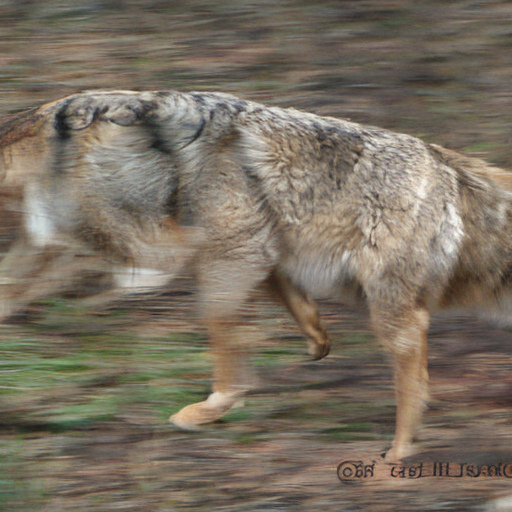} & \includegraphics[width=\suppGenImageSize]{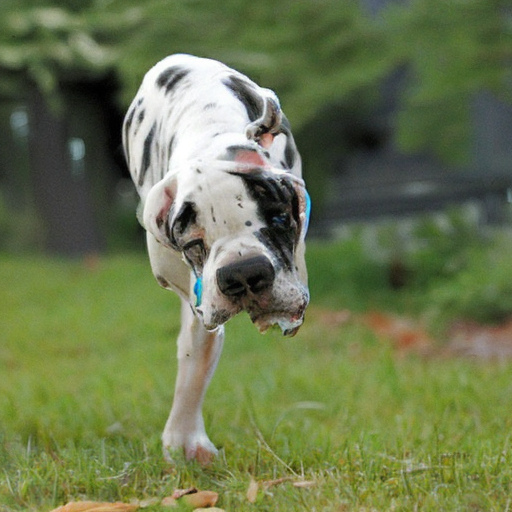} & \includegraphics[width=\suppGenImageSize]{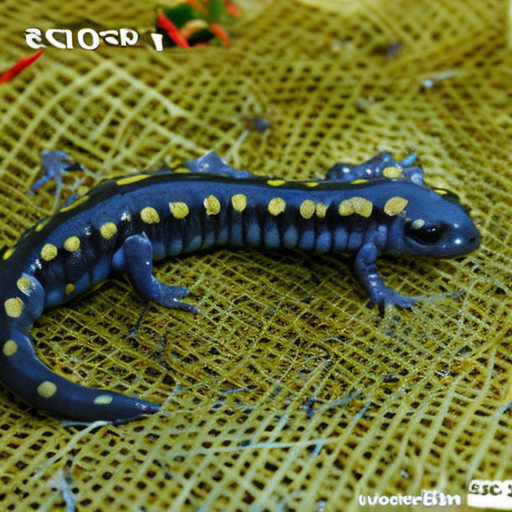} & \includegraphics[width=\suppGenImageSize]{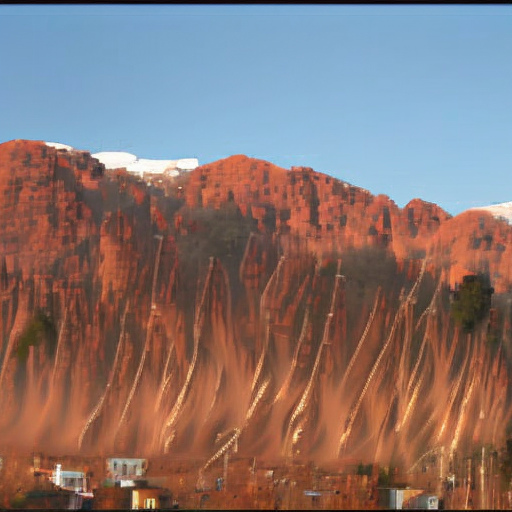} & \includegraphics[width=\suppGenImageSize]{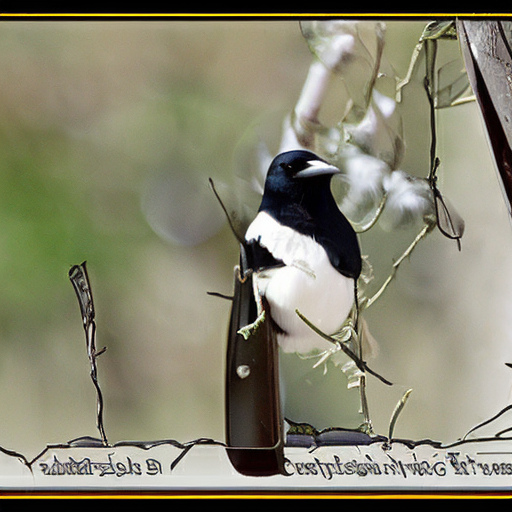} \\[3pt]
\shortstack[l]{{\footnotesize\textbf{\methodname{}-Caption}}\\$\rho_{\mathrm{linear}}$\\$K=1024$} & \includegraphics[width=\suppGenImageSize]{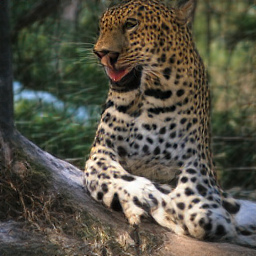} & \includegraphics[width=\suppGenImageSize]{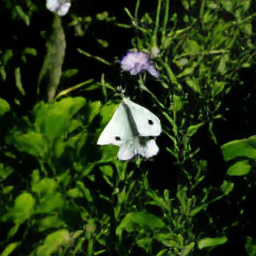} & \includegraphics[width=\suppGenImageSize]{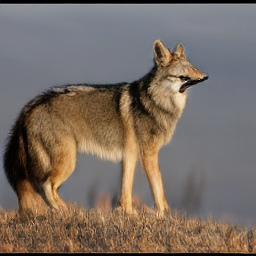} & \includegraphics[width=\suppGenImageSize]{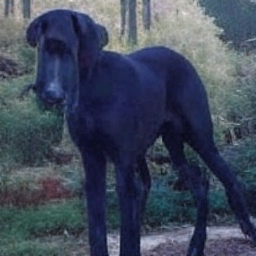} & \includegraphics[width=\suppGenImageSize]{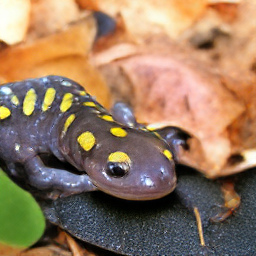} & \includegraphics[width=\suppGenImageSize]{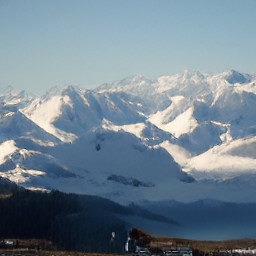} & \includegraphics[width=\suppGenImageSize]{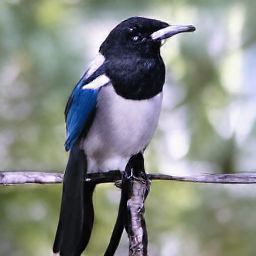} \\[3pt]
\shortstack[l]{\textbf{\methodname{}}\\$\rho_{\mathrm{linear}}$\\$K=1024$} & \includegraphics[width=\suppGenImageSize]{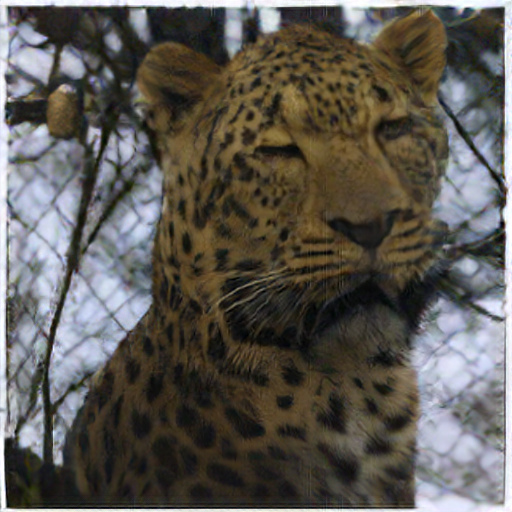} & \includegraphics[width=\suppGenImageSize]{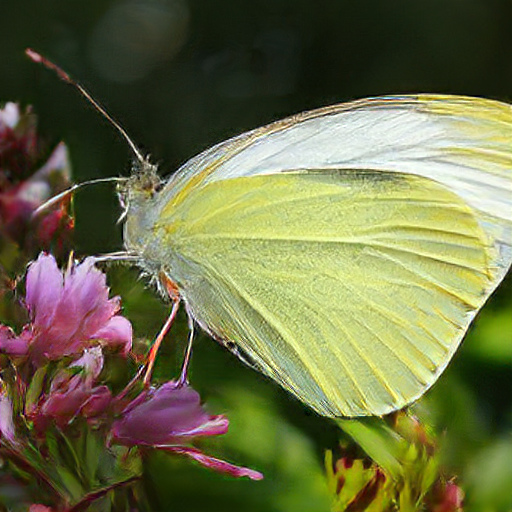} & \includegraphics[width=\suppGenImageSize]{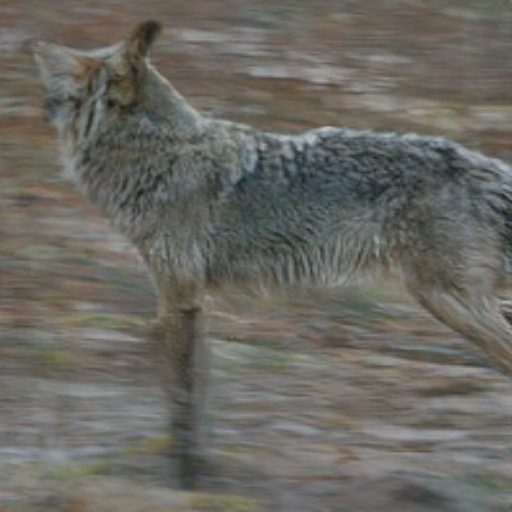} & \includegraphics[width=\suppGenImageSize]{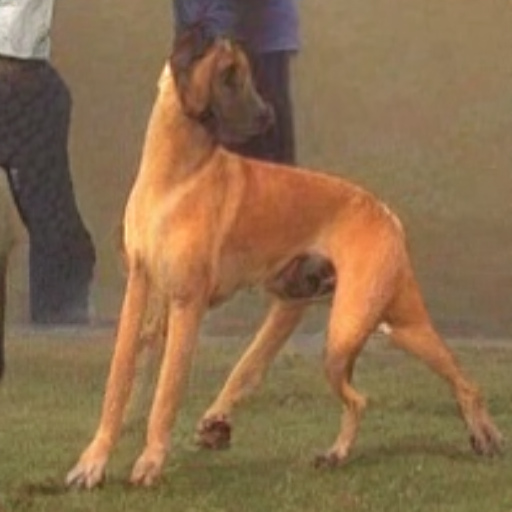} & \includegraphics[width=\suppGenImageSize]{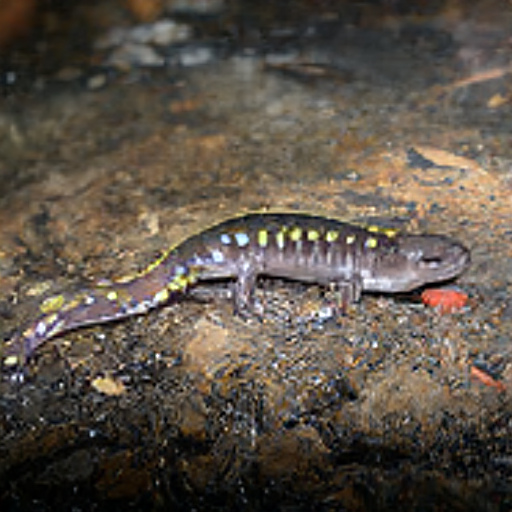} & \includegraphics[width=\suppGenImageSize]{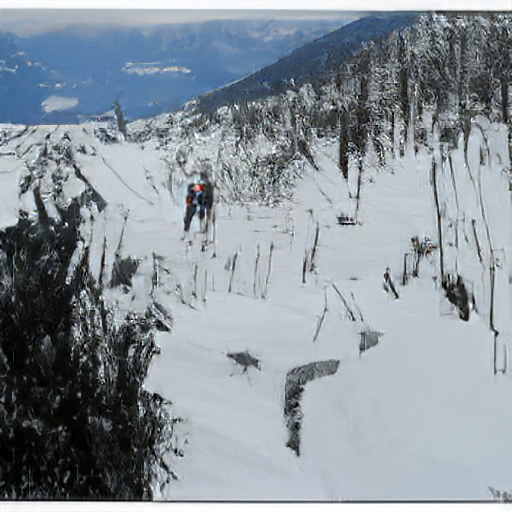} & \includegraphics[width=\suppGenImageSize]{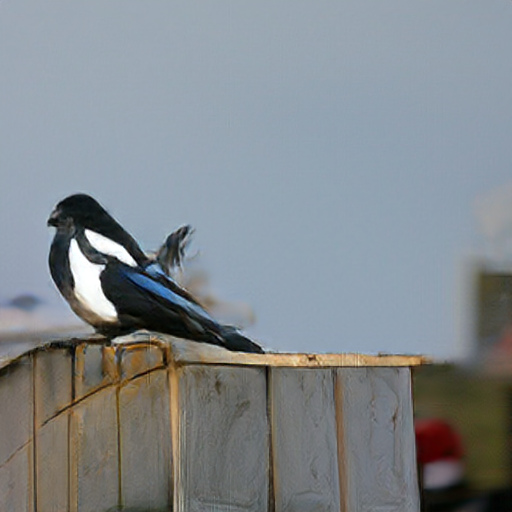} \\[3pt]
\shortstack[l]{\textbf{\methodname{}}\\$\rho_{\mathrm{sqrt}}$\\$K=512$} & \includegraphics[width=\suppGenImageSize]{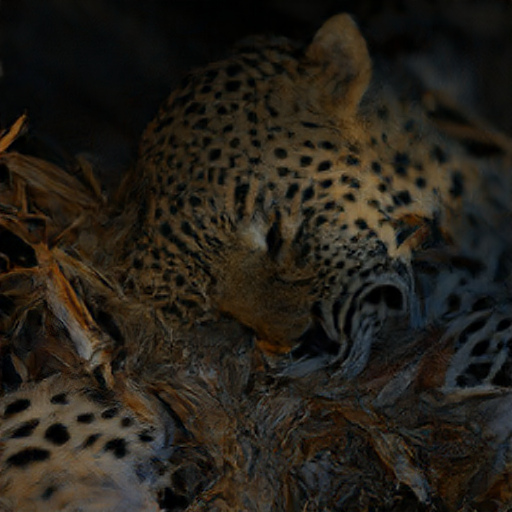} & \includegraphics[width=\suppGenImageSize]{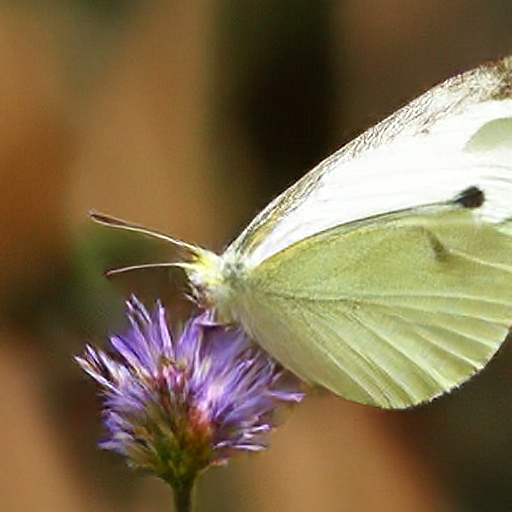} & \includegraphics[width=\suppGenImageSize]{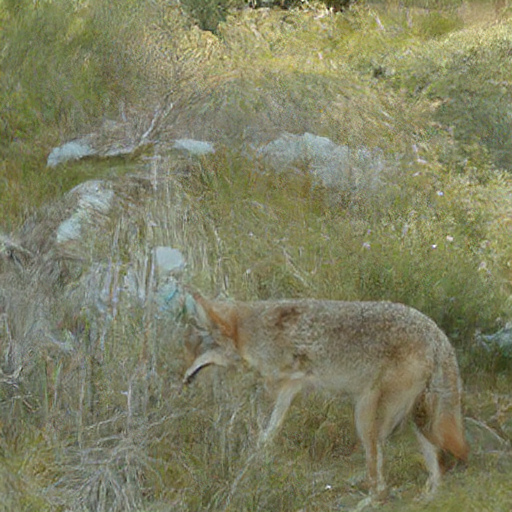} & \includegraphics[width=\suppGenImageSize]{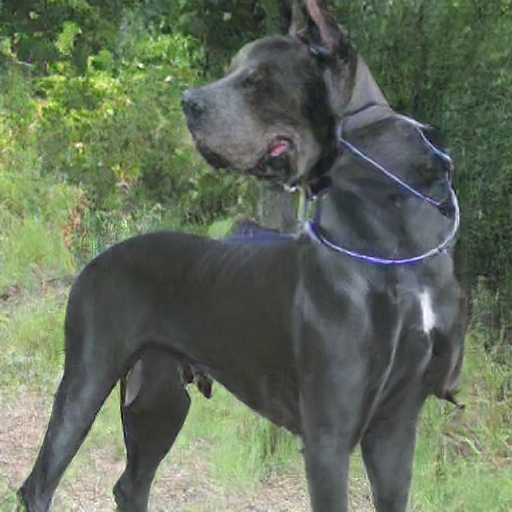} & \includegraphics[width=\suppGenImageSize]{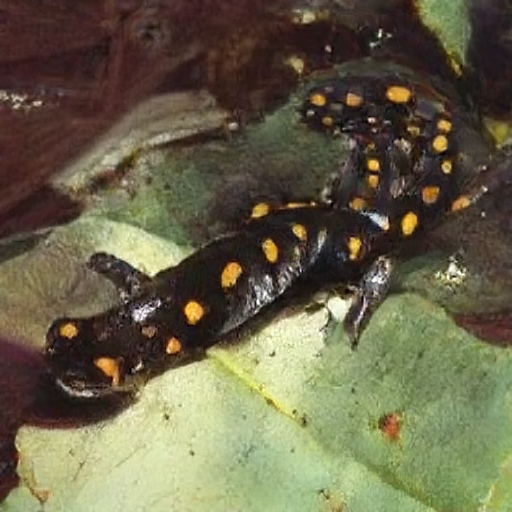} & \includegraphics[width=\suppGenImageSize]{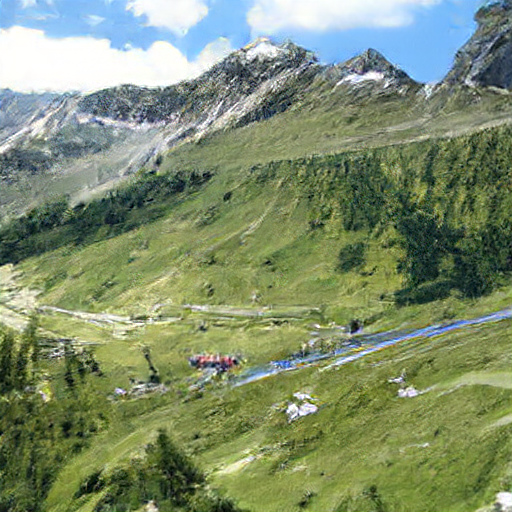} & \includegraphics[width=\suppGenImageSize]{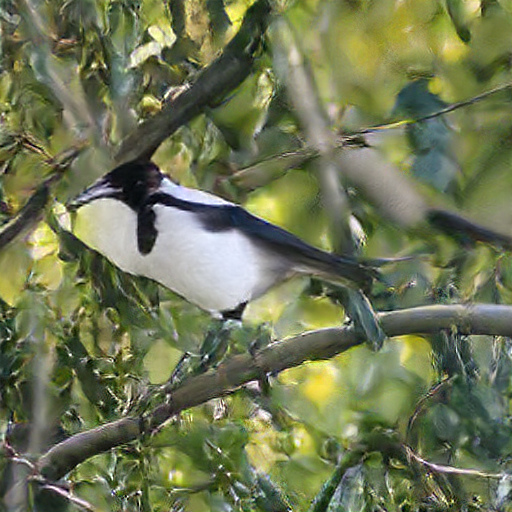} \\[3pt]
\end{tabular}
\caption{\textbf{Additional class-conditional generation samples at $512\times512$.} Each column compares one sample from each tokenizer for the same ImageNet class using DiT-XL. \methodname{}-Caption is our dense-caption tokenizer variant.}
\label{fig:supp_generation_3}
\end{figure*}

\twocolumn
\newpage

\end{document}